\documentclass[11pt]{article}
\usepackage[T1]{fontenc}
\usepackage{times}
\usepackage[margin=1in]{geometry}
\usepackage{amsmath,amssymb,amsthm,mathtools}
\usepackage{booktabs,array,enumitem}
\usepackage{tikz}
\usepackage[round]{natbib}
\usepackage{xcolor}
\usepackage[colorlinks=true,linkcolor=blue!50!black,citecolor=blue!50!black,urlcolor=blue!50!black]{hyperref}
\newcommand{\R}{\mathbb R}
\newcommand{\E}{\mathbb E}
\newcommand{\Prob}{\mathbb P}
\newcommand{\Reg}{\mathrm{Reg}}
\newcommand{\ind}{\mathbf 1}
\newcommand{\kl}{\mathrm{kl}}
\newcommand{\KL}{\mathrm{KL}}
\newcommand{\Lap}{\mathrm{Lap}}
\newcommand{\eps}{\varepsilon}

\providecommand{\BlackBox}{\rule{1.5ex}{1.5ex}}
\newtheorem{theorem}{Theorem}
\newtheorem{lemma}[theorem]{Lemma}
\newtheorem{proposition}[theorem]{Proposition}

\theoremstyle{definition}
\newtheorem{definition}[theorem]{Definition}

\title{The Price of Joint Differential Privacy in Bandits}
\author{Chi Quan Luu\\ \normalsize University of Wollongong}
\date{December 2026}
\hypersetup{pdftitle={The Price of Joint Differential Privacy in Bandits},pdfauthor={Chi Quan Luu}}

\begin{document}
\maketitle
\begin{abstract}%
In a bandit problem with one new person per round, joint differential privacy (JDP) protects each person's data against all the others, who do not see that person's arm. Trace privacy is stronger: it protects the same data even if a log of all arms is visible. For $K\ge2$ arms, $T\ge K$ people, $0<\eps\le1$ and $0<\delta\le1/(100T)$, we show that the minimax regret under $(\eps,\delta)$-JDP is, up to logarithms of $K$, $T$ and $1/\delta$,
\[
 \min\bigl\{T,\ (KT)^{1/2}+1/\varepsilon+\min\{K^{1/3}T^{2/3},\ K^{1/2}\,(T/\varepsilon)^{1/3}\}\bigr\}.
\]
Up to these logarithms, privacy adds at most $K^{1/2}/\eps$ to the nonprivate rate $(KT)^{1/2}$, against $K/\eps$ for visible arms. Under pure JDP ($\delta=0$) privacy can still add a term of order $K/\eps$, but hidden arms help at short horizons: for $T=K^2$ and $\eps=1/K$ the rate is $K^{5/3}$, against $K^2$ for visible arms. The two guarantees have the same rate for $T\ge K/\eps^2$ and for constant $\eps$. The gain comes from exploration that the others do not see: for them, the effect of one person's reward is an average over arms, and this averaging amplifies privacy.

For fixed $K$ and privacy levels $0<\eps_T\le1$, pure JDP permits the optimal nonprivate coefficient of $\log T$ on every fixed i.i.d.\ instance with rewards in $[0,1]$ if and only if $\eps_T\log T\to\infty$. The gap between JDP and trace privacy also refutes a lemma that Vietri et al.\ use to derive lower bounds for private reinforcement learning. For every number of states and steps, their regret and PAC lower bounds fail on finite runs with many actions and small $\eps$, if the constants are uniform in both. Hiding one action at a time gives a pure JDP sample bound whose privacy term is logarithmic in the action count. We also treat fixed-sample identification of a good arm, private contexts, and linear bandits with fixed arms of rank $d$, where $(\eps,\delta)$-JDP with $0<\delta<1$ adds at most $d^{1/2}/\eps$ up to logarithms of $K$, $T$ and $1/\delta$.
\end{abstract}

\section{Introduction}
A bandit algorithm that interacts with people learns from their reactions. Suppose a patient receives treatment $a_t$ in round $t$ and the reward is its effect on that patient. Later treatment choices can depend on that effect and reveal it. Differential privacy limits this leak: the distribution of what an observer sees may change only slightly when the rewards of one person change. Two versions are in use. Under \emph{trace privacy} the observer sees the arms of all people \citep{thakurta2013,azize2022}. Under \emph{joint differential privacy} (JDP) the observer sees the arms of everybody \emph{except} the person whose rewards change \citep{kearns2014,vietri2020}. JDP fits services in which people see only their own arm, just as patients know only their own treatment. If the arms are published, for example in an experiment log, trace privacy applies. We ask how much regret a learner can save when each person's own arm stays hidden from the others.

\paragraph{Main result.} There are $K$ arms and $T$ people, and all rewards lie in $[0,1]$. For $T\ge K\ge2$, $0<\eps\le1$ and $0<\delta\le1/(100T)$, the smallest worst-case expected regret of an $(\eps,\delta)$-JDP learner is, up to logarithms of $K$, $T$ and $1/\delta$,
\begin{equation}\label{eq:rate}
 \min\Bigl\{T,\ \sqrt{KT}+\frac1\eps+\min\bigl\{K^{1/3}T^{2/3},\ \sqrt K\,(T/\eps)^{1/3}\bigr\}\Bigr\}.
\end{equation}
Theorem~\ref{thm:main} gives the exact statement. Without privacy the rate is $\sqrt{KT}$. Up to the same logarithms, privacy adds at most $\sqrt K/\eps$ to it, and for $T\ge1/\eps^2$ the rate is again $\sqrt{KT}$. If the arms are visible, privacy adds $K/\eps$: the rate is then $\min\{T,\sqrt{KT}+K/\eps\}$, by the lower bound of Theorem~\ref{thm:trace} and the upper bound of \citet{sajed2019}. The two rates agree for $T\ge K/\eps^2$ and for constant $\eps$, so hidden arms improve the minimax rate only for smaller $\eps$ and shorter horizons.

Under \emph{pure} JDP ($\delta=0$), the second entry of the inner minimum in \eqref{eq:rate} becomes $(K^2T/\eps)^{1/3}$, and privacy can still add a term of order $K/\eps$ (Appendix~\ref{app:upper}). Even then hidden arms help at short horizons: for $T=K^2$ and $\eps=1/K$ the rate is $K^{5/3}$, against $K^2=T$ with visible arms. Theorem~\ref{thm:main-delta} joins the two cases: with $\sqrt K\,\min\{K,\log(16/\delta)\}^{1/6}$ (read as $K^{2/3}$ at $\delta=0$) in place of the factor $\sqrt K$, the rate \eqref{eq:rate} holds up to logarithms of $K$ and $T$ alone.

\paragraph{What was known.} If each person has a private context, the difference is known to matter: trace privacy can force linear regret, already for $\eps<\log 2$ and $\delta<1/4$ \citep[Claim 13]{shariff2018}. Without contexts, it seems harmless to let the others see which arm person~$t$ received. The learner chooses $a_t$ before observing that person's reward, so the arm alone reveals nothing about the person. Seen together with later choices, however, the arm can reveal information about the reward. For example, if the learner sums rewards by arm, knowing the arm tells the others which sum includes that reward. Regret upper bounds for trace-private $K$-armed bandits \citep{sajed2019,azize2022,azize2025} also hold under JDP. In private reinforcement learning, \citet[Lemma~9]{vietri2020} even infer from JDP that the first actions of episodes at a public initial state are trace-private, which for $\delta=0$ would rule out any gain in bandits. Proposition~\ref{prop:separation} disproves this lemma with two people and two arms. The error in the lemma's proof had been noticed before (Section~\ref{sec:onestep}).

\paragraph{The idea.} Suppose that $n$ people receive independent uniform arms and the learner adds up the rewards of each arm. The reward of a person enters one of $K$ sums, and the others do not see which one. For them, the effect of changing the rewards of this person is an average over the $K$ arms. This is privacy amplification by random allocation \citep{chua2024,feldman2025}, where the allocation is the exploration that the learner does anyway. This amplification helps in two ways. First, a learner that releases \emph{one} good arm by the exponential mechanism can use an exponent of order $\log(1+K\eps)$ instead of $\eps$ (Lemma~\ref{lem:selection}). Second, a learner that releases \emph{all} $K$ sums can use less Laplace noise for $\delta>0$ than for $\delta=0$, by a factor of at most $\sqrt K$, if $K$ exceeds $16\log(32KT^3/\delta)$ (Lemma~\ref{lem:vector}).

The learner also waits for privacy while it plays a good arm. Suppose that each person explores with probability $q$ and otherwise receives a public candidate arm. Then the signal is multiplied by $q$, but so is the exposure of each person at fixed noise. Once the expected number $nq$ of explorations suffices for statistical accuracy, the learner can ensure privacy with a number of extra people that does not depend on $q$. If the candidate is good, the extra regret is small. Balancing exploration, waiting and the final commitment gives the inner minimum in \eqref{eq:rate}.

\paragraph{Known and new steps.} The exponential and Laplace mechanisms, random allocation, successive elimination, fingerprinting, packing and, for reinforcement learning, ExpOracle \citep[arXiv v1]{misra2020} are known, and we credit each of them where we use it. Beyond the known gain from random allocation at $q=1$ (Section~\ref{sec:privacy}) we show how hiding the arm amplifies pure privacy for selecting one arm (Lemma~\ref{lem:selection}), use subsampling \citep{balle2018} for the pure release of all sums, and handle small $q$ even when one reward can change the likelihood of a single noisy sum by a large factor (Lemma~\ref{lem:vector}). We also combine elimination with a separate step for selecting the candidate. In the lower bounds for private exploration, we omit the pulls of the people whose rewards change (Section~\ref{sec:lower} and~Appendix~\ref{app:lower}).

\begin{table}[t]
\centering
\caption{Regret with visible and with hidden arms, for $T\ge K$ and $0<\eps\le1$. The minimax rates hold up to logarithms of $K$, $T$ and, for $\delta>0$, $1/\delta$. The last row is the coefficient of $\log T$ on a fixed i.i.d.\ instance, for fixed $K$ and $T\to\infty$. On the left it is a lower bound for fixed $\eps$, Bernoulli rewards with best mean below one and learners with subpolynomial regret on every instance. On the right one learner sequence attains it on all $[0,1]$ instances exactly when $\eps\log T\to\infty$.}\label{tab:summary}
\small
\begin{tabular}{@{}>{\raggedright\arraybackslash}p{.15\linewidth}
                    >{\raggedright\arraybackslash}p{.39\linewidth}
                    >{\raggedright\arraybackslash}p{.40\linewidth}@{}}
\toprule
 & arms visible (trace privacy) & own arm hidden (JDP)\\
\midrule
minimax, $0<\delta\le\frac1{100T}$ & $\min\{T,\sqrt{KT}+K/\eps\}$, Theorem~\ref{thm:trace} and \citet{sajed2019} & rate \eqref{eq:rate}, at most $\sqrt{KT}+\sqrt K/\eps$, Theorem~\ref{thm:main}\\\addlinespace
minimax, $\delta=0$ & the same & \eqref{eq:rate} with $\sqrt K$ replaced by $K^{2/3}$, at most $\sqrt{KT}+K/\eps$, Theorem~\ref{thm:main}\\\addlinespace
fixed instance, $\delta=0$, $T\to\infty$ & at least $1/\eps$ per suboptimal arm, from \citet[Theorem 5]{azize2025} & the optimal coefficient without privacy, Theorem~\ref{thm:asymptotic}\\
\bottomrule
\end{tabular}
\end{table}

\paragraph{Further results.} To our knowledge, the entries of Table~\ref{tab:summary} that cite only our theorems are new. Hidden arms also matter for private reinforcement learning, where the privacy terms of both lower bounds of \citet{vietri2020} rest on their Lemma~9. On finite runs, for all numbers of states and steps, neither bound holds with a constant that is uniform in $\eps$ and in the number of actions (Theorem~\ref{thm:refute}). Section~\ref{sec:extensions} treats identification of a good arm, private contexts and linear bandits.

\section{Model and the Two Guarantees}\label{sec:model}
\paragraph{Model.} There are $K\ge2$ arms and $T$ rounds, one for each person. Person $t$ has a row $r_t=(r_t(1),\dots,r_t(K))\allowbreak\in[0,1]^K$, the rewards of all arms for this person. In round $t$ the learner chooses $a_t$
from the past observations and its own randomness, and observes $r_t(a_t)$. It may release a final arm $\hat a$. For utility the rows are independent
with $\E r_t(a)=\mu_a$. Write $\mu^*=\max_a\mu_a$ for the best mean, $\Delta_a=\mu^*-\mu_a$ for the gap of arm $a$ and $N_a(T)=\sum_{t=1}^T\ind\{a_t=a\}$ for its number of pulls. We measure pseudo-regret $\E\Reg(T)=\sum_a\Delta_a\E N_a(T)$, where $\Reg(T)=\sum_t\Delta_{a_t}$. For privacy the rows are arbitrary.
\begin{definition}\label{def:jdp}
A learner is $(\eps,\delta)$-JDP if for every $t$, all row sequences $r,r'$ that differ only in row $t$, and all events $E$,
$\Prob_r((a_{-t},\hat a)\in E)\le e^\eps\,\Prob_{r'}((a_{-t},\hat a)\in E)+\delta$, where $a_{-t}=(a_s)_{s\ne t}$. It is $(\eps,\delta)$ trace-DP if
the same holds with $(a_1,\dots,a_T,\hat a)$ in place of $(a_{-t},\hat a)$. If $\delta=0$ we speak of pure privacy.
\end{definition}
Definition~\ref{def:jdp} compares fixed input sequences. The JDP guarantee of our learners without contexts also holds if the others choose their rows during the interaction, from what they have seen so far (Appendix~\ref{app:privacy}); we do not claim this for the learner with contexts. The others may all collude and compare what they received. The learner itself is trusted and sees the rewards, which would not be the case under local privacy.

Trace privacy implies JDP, because $(a_{-t},\hat a)$ is part of the full output. The converse is false, even without contexts.
\begin{proposition}\label{prop:separation}
For every $0<p<1$ there is a learner for $K=T=2$ that is $(\log\frac{1+p}{1-p},0)$-JDP and not $(\eps',0)$ trace-DP for any finite $\eps'$.
\end{proposition}
\begin{proof}
With probability $p$ choose $a_1=1$ and then $a_2=2$ with probability $r_1(1)$ and $a_2=1$ otherwise. With probability $1-p$ choose $a_1=2$ and $a_2$ uniformly.
For every row $r_1$, $\Prob(a_2=2)=(1-p)/2+p\,r_1(1)$ lies between $(1-p)/2$ and $(1+p)/2$, and so does $\Prob(a_2=1)$. The arm $a_1$ does not depend on
person $2$. But $\Prob(a_1=1,a_2=2)=p\,r_1(1)$ is $0$ for one row and positive for another.
\end{proof}

\section{Minimax Regret}\label{sec:results}
Let $R_{K,T}(\eps,\delta)$ be the smallest worst-case expected regret of an $(\eps,\delta)$-JDP learner that knows $K,T,\eps,\delta$. Write $\ell=\log(32KT^3)$ and, for $\delta>0$, $L=\log(32KT^3/\delta)$. The parameter $V$ stands for the price of estimating all arms privately; it will be $\sqrt K$ for $\delta>0$ and $K$ for $\delta=0$. For $V>0$ put
\[
 \Phi_V(T)=\min\Bigl\{T,\ \sqrt{KT}+\frac1\eps+\min\Bigl\{K^{1/3}T^{2/3},\ \Bigl(\frac{KVT}{\eps}\Bigr)^{1/3}\Bigr\}\Bigr\}.
\]
Thus $\Phi_{\sqrt K}(T)$ is the rate \eqref{eq:rate}.
\begin{theorem}[minimax regret]\label{thm:main}
Let $T\ge K\ge2$ and $0<\eps\le1$. For universal $c,C>0$ and $0<\delta\le1/(100T)$,
\begin{align*}
 c\,\Phi_{\sqrt K}(T)&\le R_{K,T}(\eps,\delta)
 \le C\ell^2\min\{\sqrt L\,\Phi_{\sqrt K}(T),\,\Phi_K(T)\},\\
 c\,\Phi_K(T)&\le R_{K,T}(\eps,0)\le C\ell^2\Phi_K(T).
\end{align*}
\end{theorem}
For $\delta>0$ our gain over the pure learner needs many arms. At a fixed exploration probability, the approximate calibration in Lemma~\ref{lem:vector} requires less noise than the pure calibration exactly when the learner releases more than $16L$ sums. In Theorem~\ref{thm:main}, the bound with $\sqrt L$ can be smaller than the pure bound only if $K>L^3$. For sufficiently small $\delta$, the pure learner gives the smaller upper bound. The upper and lower bounds can then still differ by a power of $K$; Appendix~\ref{app:delta} closes this gap up to logarithms of $K$ and $T$. At the cost of at most one extra logarithm, the learner does not need to know $T$ (Appendix~\ref{app:upper}).

\begin{figure}[!hb]
\centering
\begin{tikzpicture}[x=1.35cm,y=1.05cm,font=\footnotesize]
\draw[->] (4,3.85) -- (11.3,3.85) node[right] {$T$};
\draw[->] (4,3.85) -- (4,7.75) node[above] {regret};
\foreach \x/\l in {4/{$K$},5/{$\frac{\sqrt K}\eps$},6/{$\frac1{\eps^2}$},7/{$\frac K\eps$},10/{$\frac K{\eps^2}$}} {\draw (\x,3.85) -- (\x,3.77) node[below] {\l};}
\foreach \y/\l in {4/{$K$},5/{$\frac{\sqrt K}\eps$},7/{$\frac K\eps$}} {\draw (4,\y) -- (3.95,\y) node[left] {\l};}
\draw[dotted,thick] (4,4) -- (11,7.5);
\draw[dashed,thick] (4,4) -- (7,7) -- (10,7) -- (11,7.5);
\draw[thick,gray] (4,4) -- (7,6) -- (10,7) -- (11,7.5);
\draw[very thick] (4,4) -- (5,4.667) -- (6,5) -- (11,7.5);
\node[anchor=south] at (8.4,7.02) {visible arms};
\node[anchor=south,rotate=14.5,inner sep=2pt] at (7.8,6.27) {JDP, $\delta=0$};
\node[anchor=north west] at (7.3,5.55) {JDP, $\delta>0$};
\node[anchor=north west] at (5.05,4.5) {not private: $\sqrt{KT}$};
\end{tikzpicture}
\caption{Minimax regret against $T$, both axes logarithmic, for $K=10^4$ and $\eps=10^{-3}$. The curves show exponents only: constants and logarithms, including $\log(1/\delta)$ for $0<\delta\le1/(100T)$, are set to one, and sums are replaced by maxima. The JDP curves are $\Phi_K$ for $\delta=0$ and $\Phi_{\sqrt K}$ for $\delta>0$; the latter meets the rate without privacy at $T=1/\eps^2$. The visible-arm curve is $\min\{T,\sqrt{KT}+K/\eps\}$ (Table~\ref{tab:summary}). For $\delta=1/(100T)$ we have $16L<K<L^3$ at every $T$ shown. For $K$ sums at equal $q$, Lemma~\ref{lem:vector} uses less noise for $\delta>0$ than for $\delta=0$, but the pure upper bound in Theorem~\ref{thm:main} is smaller throughout.}\label{fig:phases}
\end{figure}
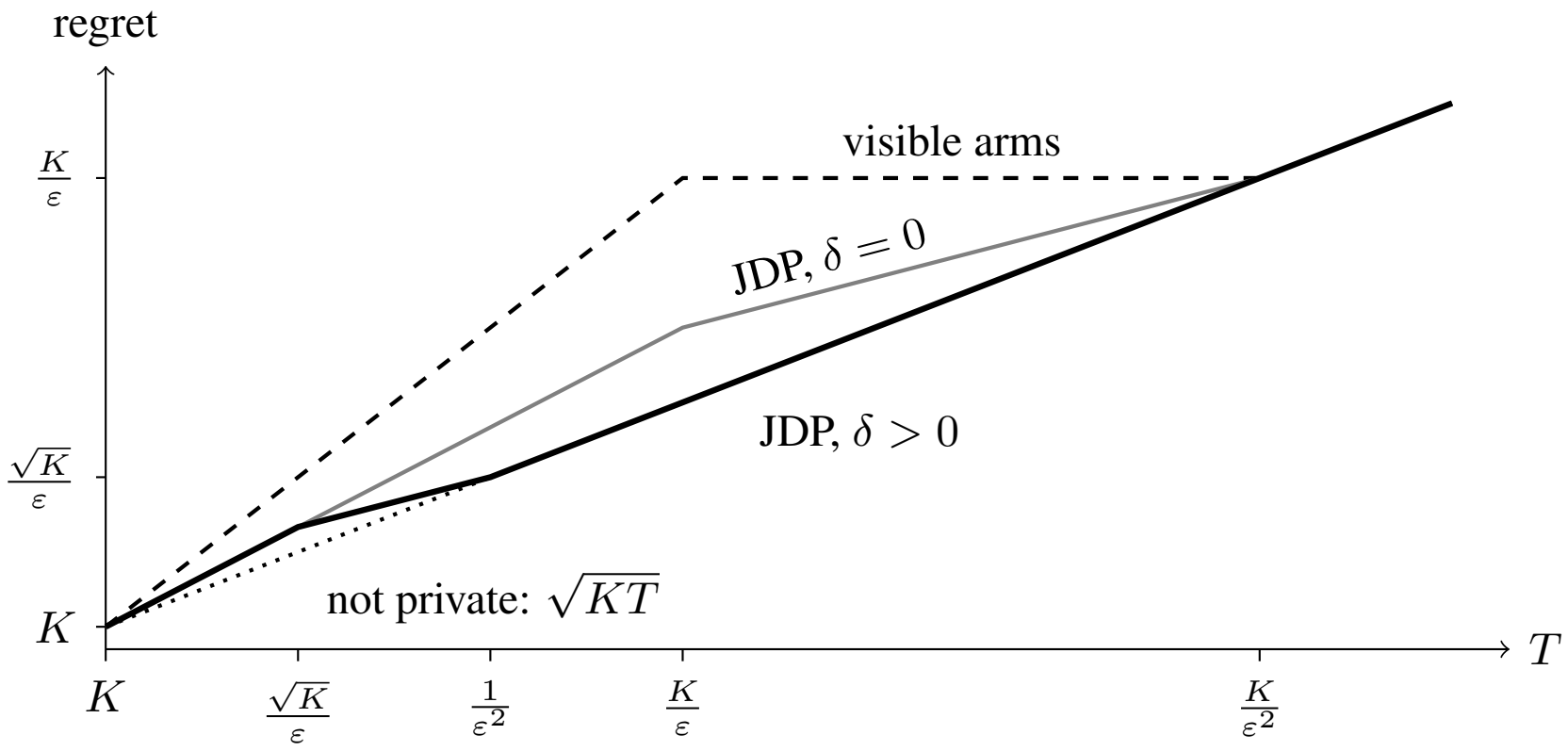

\paragraph{How the rate depends on the horizon.} Two arms already force regret $\Omega(\min\{T,1/\eps\})$. The inner minimum is the price of private exploration (Figure~\ref{fig:phases}). Its two terms cross at $T=V/\eps$, and the second is at most $\sqrt{KT}$ for $T\ge V^2/(K\eps^2)$ and at most $V/\eps$ otherwise. For $\Phi_{\sqrt K}$ these two horizons are $\sqrt K/\eps$ and $1/\eps^2$. If $\eps\ge1/\sqrt K$, every $T\ge K$ is at least $1/\eps^2$, and $\Phi_{\sqrt K}(T)$ is always of order $\sqrt{KT}$. For $\Phi_K$ they are $K/\eps$ and $K/\eps^2$. The order $K^{1/3}T^{2/3}$ in the inner minimum is also known without privacy: it is a lower bound on the worst-case regret of deterministic allocation rules for pay-per-click auctions that separate exploration from exploitation \citep[Theorem~4.1 of arXiv:0812.2291v7]{babaioff2014}.
\paragraph{Visible arms.} When the arms are visible, the privacy term is $K/\eps$ up to logarithms and the cap $T$, and this also holds for $0<\delta\le1/(100T)$.
\begin{theorem}\label{thm:trace}
Let $K\ge2$, $T\ge K$, $0<\eps\le1$ and $0\le\delta\le1/(100T)$. Every $(\eps,\delta)$ trace-DP learner has worst-case expected regret at least
$\frac1{128}\min\{T,\sqrt{KT}+K/\eps\}$.
\end{theorem}
The proof (Appendix~\ref{app:trace}) changes one person at a time and uses the fact that a change in the reward of arm $j$ matters only if $a_t=j$. This event is part of the protected output under trace privacy but not under joint privacy. For $\delta=0$ and Gaussian rewards with unbounded means, \citet[Theorem 2]{azize2022} prove a lower bound of order $\sqrt{KT}+K/\eps$; our proof is for bounded rewards. For $\delta=0$ and bounded rewards a concurrent preprint \citep[Theorem~3]{dewasurendra2026views} states a sharper rate (Appendix~\ref{app:related}). For $\delta>0$ see \citet[Theorem~4]{wang2024optimal} (Appendix~\ref{app:related}). The condition on $\delta$ cannot be dropped: for $K=2$, $\eps\le1/T$ and $T\delta\to\infty$ there is a $(0,\delta)$ trace-DP learner with regret $o(T)$ (Appendix~\ref{app:trace}).
\par

\section{Hiding Each Person's Exploration from the Others}\label{sec:privacy}
A \emph{batch} has $n$ people, a public set of $m$ active arms, a public candidate arm and a probability $q\in(0,1]$. Each person independently receives a uniform active arm
with probability $q$ and the candidate otherwise. Only explored rewards are used: $S_a$ is the sum of the rewards of the people who explored $a$. Put
$\tau=\tanh(\eps/2)$, so that $(1+\tau)/(1-\tau)=e^\eps$.

\paragraph{Releasing one arm.} The learner draws one arm $a$ with weight $e^{\lambda S_a}$, which favors large sums. A person who explores can affect only the sum for the arm they draw. The others do not see the draw, so from their perspective the effect is averaged over the $m$ active arms. This allows $\lambda$ to grow with $m$.
\begin{lemma}[selection]\label{lem:selection}
Draw $o$ with $\Prob(o)\propto e^{\lambda S_o}$, $\lambda=\log(1+m\tau/q)$. Then the arms of the others and $o$ are $(\eps,0)$-JDP.
\end{lemma}
\begin{proof}
Fix the exploration flags, arms and rows of the others and let $p$ be the law of $o$ without person $t$. If person $t$ explored $a$, the probability of $o$ is multiplied by
$(1+\ind\{a=o\}x_a)/(1+p_ax_a)$ with $x_a=e^{\lambda r_t(a)}-1\in[0,m\tau/q]$. This is in $[1,1+m\tau/q]$ for $a=o$ and in $[1-p_am\tau/q,1]$ for $a\ne o$. Averaging over $t$'s independent draw, including no exploration, gives a factor in $[1-\tau,1+\tau]$ for every row of $t$. Two such factors have a ratio of at most $e^\eps$.
\end{proof}
For $m=K$ and $q=1$ the exponent is of order $\log(1+K\eps)$ when $\eps\le1$ (example in Appendix~\ref{app:privacy}). Without the averaging it is of order $\eps$.

\paragraph{Releasing all sums.} To discard bad arms the learner needs all sums, so it adds Laplace noise to each. Under the law omitting person $t$, the likelihood ratio minus one averages independent centered terms. For $\delta>0$ we can bound its magnitude outside a rare event at order $1/\sqrt m$ times the uniform bound, up to logarithms. At $q=1$ random allocation is known to give such a gain asymptotically, for local loss at most one under approximate DP \citep[Sec.~4.2]{feldman2025}.
\begin{lemma}[all statistics]\label{lem:vector}
Release $S_a+Z_a$ for all active $a$, with independent Laplace noise of scale $b=1/\log(1+x)$. This is $(\eps,0)$-JDP for $x=\tau/q$, and if $0<\delta<1$ and $m\le K$ it is $(\eps,\delta)$-JDP for
$x=\tau\sqrt m/(4q\sqrt L)$.
\end{lemma}
As before, we condition on the others' rows and allocations and compare the output laws with and without person $t$. The density ratio is $1+\frac qm\sum_a(\psi_a-1)$, where $\psi_a$ is the ratio if person $t$ explored $a$. The $\psi_a$ are independent under the
reference law, have mean one and lie in $[(1+x)^{-1},1+x]$. So the ratio is in $[1-qx,1+qx]$ always, and by Hoeffding's inequality in $[1-\tau,1+\tau]$ with the second choice of $x$, except with
probability at most $2e^{-8L}$ under the reference law (Appendix~\ref{app:privacy}).

The second choice of $x$ is $\sqrt m/(4\sqrt L)$ times the first, so it needs less noise exactly when $m>16L$. The factor carries over to $1/b$ when both values of $x$ are small. For a pure release of all sums our calibration gains no factor in $m$ from hiding the arm, and the lower bound of Theorem~\ref{thm:main} shows that, up to logarithms, $V=K$ cannot be improved under pure JDP. As $q$ tends to zero at fixed $m,\eps,L$, both calibrations allow $b$ to tend to zero.

\paragraph{What must stay hidden.} In both lemmas the exact exploration counts stay hidden. If they were released under uniform exploration, the others could subtract their own allocations and recover the arm of person $t$, and the averaging would no longer apply (Appendix~\ref{app:asymptotic}). In private optimization with random allocation, the realized batch sizes likewise carry information about the batch of a sample \citep[Appendix~C]{vandijk2026}. Even without the counts, a released choice can sharply raise the posterior probability of one exploration arm.
Playing the candidate later can reveal which arm was selected. Given that choice, later plays depend only on the public history, other people's rows and fresh coins. The learner sets the parameters of each batch before its members arrive and discards the sums if the batch is incomplete. Since the learning batches are also disjoint, each person's privacy loss is at most that of a single batch (Appendix~\ref{app:privacy}).

\section{The Minimax Learner}\label{sec:upper}
The full schedule and the proofs are in Appendix~\ref{app:upper}.

\paragraph{The cost of one batch.} Let $V_m=\sqrt m$ for $\delta>0$ and $V_m=m$ for $\delta=0$. With high probability a full batch at scale $u$ selects an arm within $u$ of the best of $m$ active arms or estimates all active means to accuracy $u/4$. By Lemmas~\ref{lem:selection} and~\ref{lem:vector} and Bernstein's inequality these numbers of people suffice, up to logarithms:
\[
 \underbrace{\frac m{u^2}}_{\text{expected explorations}}\qquad\text{plus}\qquad
 \underbrace{\frac1{\eps u}}_{\text{extra people, selection}}\quad\text{or}\quad\underbrace{\frac{V_m}{\eps u}}_{\text{extra people, all sums}} .
\]
The learner uses exploration for statistical accuracy and increases the batch size for privacy. An exploration costs the gap of a random active arm. With the expected number of explorations fixed, each extra person adds only the candidate's gap to the expected regret. The learner therefore improves its candidate before it asks for many extra people.

\paragraph{The learner.} The learner works in three phases. It stops at $T$ and makes no update from an incomplete batch. The bounds on the gaps given below hold whenever all completed batches are accurate, and the event that one of them is not adds less than one to the expected regret.
\begin{enumerate}[leftmargin=*,itemsep=1pt,topsep=2pt]
\item \emph{Find a candidate.} Run selection batches at the scales $u=1,\frac12,\frac14,\dots$ down to a last scale $\rho\le1$. The arm selected in one batch is the candidate of the next one, where it has gap at most $2u$. The extra people thus cost $O(1/\eps)$ per scale up to logarithms. The last selection gives a candidate of gap at most $\rho$.
\item \emph{Eliminate arms.} Run two batches at each scale $u=\frac12,\frac14,\dots$ down to a last scale $z$. The first batch selects a new candidate at scale $\rho u$. The second estimates all active arms at scale $u$ and drops those that look worse than the best by more than $u/2$. The active arms have gaps at most $2u$, and the candidate has gap at most $2\rho u$.
\item \emph{Commit.} Play the last candidate, of gap at most $\rho z$, in all remaining rounds.
\end{enumerate}

\paragraph{The balance.} Summing over the scales bounds the expected regret, up to logarithms, by
\[
 \underbrace{\frac K{\rho^2z}}_{\text{exploration}}+\underbrace{\frac1\eps+\frac{\rho V}\eps}_{\text{waiting}}+\underbrace{T\rho z}_{\text{commitment}},
\]
where $V=V_K$ and the term $\rho V/\eps$ is absent if $z=1$. If $T\ge V^2/(K\eps^2)$, use $\rho=1$ and $z=\sqrt{K/T}$, which gives $\sqrt{KT}$. For the remaining horizons with $T\le V/\eps$, use $\rho=(K/T)^{1/3}$ and $z=1$, so there is no elimination. Exploration and commitment then cost $K^{1/3}T^{2/3}$ each. In the remaining case $z=V/(\eps T)$ and $\rho=(KT\eps^2/V^2)^{1/3}$ make exploration, the second waiting term and commitment equal to $(KVT/\eps)^{1/3}$.

\section{The Lower Bound}\label{sec:lower}
In the lower bounds of Theorem~\ref{thm:main}, the terms $\sqrt{KT}$ and $\min\{T,1/\eps\}$ follow by changing one arm and one row at a time (Appendix~\ref{sec:elementary}). For the exploration term we use fingerprinting \citep{bun2014,steinke2017}: low regret makes the pull counts depend on many arm means, so the counts must be correlated with the rewards of all people taken together, and privacy limits the share of each person. For $\delta>0$ the proof has four steps.

\paragraph{Step 1: choose the means.} One anchor arm has mean $1/2$. The other $M=K-1$ arms have independent random means $\mu_j$ in the interval $[\frac12-D,\frac12]$. Each $\mu_j$ is equal to $\frac12-D$ with probability $1/4$, equal to $\frac12$ with probability $1/4$, and uniform on the interval with probability $1/2$. Given the means, the rewards are independent Bernoulli variables. We count the pulls $N_j=N_j(T)$ up to a level $k$ and write $G_j=\min\{N_j/k,1\}$ for this clipped count. The parameters are
\[
 c_0=2^{-12},\qquad D=c_0\min\Bigl\{1,\frac{\sqrt M}{\eps T}\Bigr\},\qquad h=\Bigl(\frac{MD}T\Bigr)^{1/3},\qquad k=\Bigl\lfloor\frac1{64h^2}\Bigr\rfloor .
\]
Suppose that the worst-case regret is below $c_0Th$. If $k>T/2$, the lower bound of order $\sqrt{KT}$ already suffices. Otherwise the learner must pull an arm of mean $\frac12$ often, because this mean could as well be $\frac12+h$, and then fewer than $k$ pulls would cost at least $Th/2$. The histories stopped at the $k$th pull have relative entropy at most $4kh^2\le1/16$, so the expected clipped count is at least $2/3$ already at mean $\frac12$. Pulls of arms of mean $\frac12-D$ are rare in aggregate, as each costs $D$. Since this mean has probability $1/4$, the expected clipped counts given $\mu_j=\frac12-D$ sum over $j$ to at most $4c_0Th/(Dk)\le M/8$.

\paragraph{Step 2: differentiate the counts.} Write $F_j(\mu)=\E_\mu G_j$ for the expected clipped count given the means $\mu$, and $\mu_{-j}$ for the means of the other arms. By Step~1, $F_j$ increases between the endpoints on average over $j$ and $\mu_{-j}$. Its derivative in $\mu_j$ is a correlation with the rewards, because differentiating the product Bernoulli law inserts a centered reward from each row. Integrate the derivative over the uniform component, of density $1/(2D)$, and put $w_j=\ind\{\frac12-D<\mu_j<\frac12\}/[\mu_j(1-\mu_j)]\le5$. This gives
\begin{equation}\label{eq:fp}
 \begin{aligned}
 \partial_{\mu_j}F_j(\mu)&=\E_\mu\!\left[G_j\sum_t\frac{r_t(j)-\mu_j}{\mu_j(1-\mu_j)}\right],\\
 \E\sum_{t,j}w_j(r_t(j)-\mu_j)G_j
 &=\frac1{2D}\sum_j\E_{\mu_{-j}}\!\left[F_j(\tfrac12,\mu_{-j})-F_j(\tfrac12-D,\mu_{-j})\right]
 \ \ge\ \frac M{4D}.
 \end{aligned}
\end{equation}

\paragraph{Step 3: remove the person's own arm.} Joint privacy protects functions of $a_{-t}$, but $G_j$ also depends on $a_t$. For row $t$, count only the others' pulls. The clipped counts satisfy
\[
 G_j^{-t}=\min\{(N_j-\ind\{a_t=j\})/k,1\},\qquad
 \sum_t|G_j-G_j^{-t}|=\tfrac{N_j}{k}\ind\{N_j\le k\}\le1 .
\]
Indeed, a pull changes the clipped count by $1/k$ only if the total is at most $k$. Since $w_j\le5$, replacing $G_j$ by $G_j^{-t}$ in \eqref{eq:fp} costs at most $5M$.

\paragraph{Step 4: compare with a fresh row.} Fix the means and the other rows. The score of row $t$ is $\sum_jw_j(r_t(j)-\mu_j)G_j^{-t}$. Suppose first that $G^{-t}$ were computed after replacing $r_t$ by an independent draw. Its score against the original $r_t$ would have mean zero, expected absolute value at most $5\sqrt M/2$ by independence, and magnitude at most $5M$. By JDP the law of $G^{-t}$ is almost the same for the two rows. With both rows fixed, apply JDP in both directions to the positive and negative tails of the score against the original row. Integrate the tails, then average over both rows. This bounds the actual mean score of row $t$ by $5\eps\sqrt M+10M\delta$ (Appendix~\ref{app:lower}). Summing over the $T$ rows and applying \eqref{eq:fp}, we would obtain
\[
 \frac M{4D}\le 5M+5T\eps\sqrt M+10T\delta M .
\]
By the choice of $D$ the left side is $2^{10}\max\{M,T\eps\sqrt M\}$. The right side is at most $10.1\max\{M,T\eps\sqrt M\}$, because $T\delta\le1/100$. This contradiction gives regret at least $c_0Th$, of order $\min\{M^{1/3}T^{2/3},\sqrt M(T/\eps)^{1/3}\}$. For pure privacy, a packing argument in Appendix~\ref{app:lower} replaces $\sqrt M$ by $M$ in the choice of $D$.
\section{A Consequence for Private Reinforcement Learning}\label{sec:onestep}
\paragraph{The published bounds.} Each person now corresponds to one episode of a Markov decision process (MDP) with $S$ states, $K$ actions and $H$ steps. That person's data specify an initial state and, for every sequence of actions, the resulting state and reward. JDP protects all of this against the others. Here $T$ counts episodes, and $\E\Reg(T)$ is the expected sum over episodes of the optimal value minus the value of the policy played. For each $\eps$-JDP learner \citet{vietri2020} assert the worst-case bounds
\[
 \Omega\Bigl(\sqrt{HSKT}+\frac{SKH\log T}{\eps}\Bigr)
 \qquad\text{and}\qquad
 \Omega\Bigl(\frac{SKH^2}{\alpha^2}+\frac{SKH}{\alpha\eps}\ln\frac1\beta\Bigr)
\]
for regret ($T\ge S^{1.1}$ in v1 and supplement) and, for $(\alpha,\beta)$-PAC with $0<\beta<1/8$, for the mean of ``the number of episodes until the algorithm's policy is $\alpha$-optimal with probability at least $1-\beta$''. Appendix~\ref{app:affected} gives the conditions and three readings of this number.

\paragraph{The error.} Both proofs use their Lemma 9. It says that if a
learner is JDP when the initial states are public, then the opening actions of the episodes that start in one state, together with the final policy there, are
the output of a trace-private bandit algorithm. Proposition~\ref{prop:separation} is a counterexample with one state and one step. The proof of the lemma uses the claim that the law of the present output does
not change when one conditions on future outputs. In the example, $\Prob(a_1=1\mid a_2=2)=2p/(1+p)\ne p$ if $r_1(1)=1$. A machine-generated review \citep{pith2026} had already found the error in the proof of the lemma and noted that the two lower bounds derived from the lemma do not follow; it labels the objection unverified.

\paragraph{The bounds fail with uniform constants.} For fixed $S$ and $H$, neither bound holds on finite runs with a constant that is uniform in $\eps$ and $K$. Theorem~\ref{thm:refute} does not settle what happens if the constant may depend on only one of $K$ and $\eps$. For example, let $0<\eps\le1$ and $0<\alpha,\beta<\frac18$, and let an $(\eps,0)$-JDP learner fix, after a number $n$ of episodes set in advance, a policy that is $\alpha$-optimal with probability at least $1-\beta$ on every MDP. Then $n\ge\log(1/\beta)/(9\alpha\eps)$, already for one state and one step (Appendix~\ref{sec:bai-lower}). So in this case the privacy term of the PAC bound is a valid lower bound if the constant may depend on $K$. If the constant may depend on both $K$ and $\eps$, the privacy term in the regret bound is redundant since $\log(T)/\sqrt T\le 2/e$ for all $T\ge1$ (Appendix~\ref{app:refute}). If the constant may depend on $K$ but not on $\eps$, the regret bound still fails, because of its factor $\log T$, and this already follows from an earlier upper bound. For $M$ arms, losses in $[0,1]$ and $1/T\le\eps\le1$, \citet[Corollary~2]{asi2025} state regret $O(\sqrt{MT/\eps}+1/\eps)$ under pure DP of all actions. Take the $M=K^{SH}$ deterministic policies as arms, and let the loss of a policy be one minus its total reward divided by $H$. For fixed $S,H,K$, $\eps=SK\log(HT)/T$ and $T\to\infty$ the resulting regret is of smaller order than $SKH\log(T)/\eps$. A bound of \citet[Lemma~4]{dewasurendra2026views} leads to the same conclusion.
\begin{theorem}\label{thm:refute}
Let $S,H\ge1$, $0<c\le1$ and $\eps_0=c^3/(2^{16}S^5H^8)$. The following holds for all $0<\eps\le\eps_0$ and $K\ge1/\eps_0$. The learners are $(\eps,0)$-JDP. Their guarantees cover every MDP with $S$ states, $K$ actions, $H$ steps and rewards in $[0,1]$, and every initial distribution.
\begin{enumerate}[label=(\roman*),leftmargin=*,itemsep=0pt,topsep=2pt]
\item For every integer $T\ge3$ with $1\le T\eps/(SK\log(HT))\le2\min\{(\eps_0/\eps)^{1/2},\eps_0K\}$ some learner has $\E\Reg(T)\le c\,SKH\log(T)/\eps$.
\item Let $0<\alpha\le H$, $0<\beta<1/8$ and $\eps\le\eps_0\min\{1,\alpha\}\min\{1,\log(1/\beta)/\log K\}$. Some learner fixes, after at most $c\,SKH\log(1/\beta)/(\alpha\eps)$ episodes, a policy that is $\alpha$-optimal with probability at least $1-\beta$.
\end{enumerate}
\end{theorem}
For $\beta\le1/K$ the condition on $\eps$ in (ii) does not depend on $K$. For one state, one step and $\beta\le1/K$ the range of $K$ and $\eps$ is much wider. Let $S=H=1$, $0<c\le1$, $0<\alpha<1$, $0<\beta\le1/K$, $K\ge12/c$ and $0<\eps\le c\alpha/120$. Then uniform exploration and one private selection, \eqref{eq:bai-size} in Appendix~\ref{app:lower}, fix an $\alpha$-optimal arm with probability at least $1-\beta$ after at most $cK\log(1/\beta)/(\alpha\eps)$ people. For $K=100$, $\alpha=\frac12$, $\beta=\frac1{100}$ and $\eps=\frac1{2000}$ this takes $171657$ people, under $0.094$ times $K\log(1/\beta)/(\alpha\eps)\approx1.84\cdot10^6$. This example only shows the size of the numbers: no single choice of parameters refutes a bound with an unspecified constant. Our sufficient conditions tighten as $c$ decreases.

\paragraph{Why the bounds fail.} The learner, which adapts ExpOracle \citep[arXiv v1]{misra2020}, hides one action at a time. The people of a group take independent uniform actions at one step and follow public policies before and after it. For each state at this step the learner selects an action by the rule of Lemma~\ref{lem:selection} with $q=1$ and $m=K$, where a person's score is the sum of the rewards from this step on, divided by $H$. The steps are treated from last to first, so the policy after this step consists of actions that are already selected. The policies before this step come from earlier groups, which use the same rule to learn a policy for each target state at each step after the first, aiming to maximize its visit probability. There a person's score is one if the person visits the target state at the target step, and zero otherwise. Others may see these selections, but each trial action goes only to its recipient. Thus the lemma replaces the factor $K$ in the PAC privacy term, which is also present in Theorem~3 of \citet{vietri2020}, by a logarithm of $K$, at the price of higher powers of $S$ and $H$: our term is $O(S^4H^5\log(KSH/\beta)/(\alpha\eps))$ (Appendix~\ref{app:refute}). Visible first actions would prevent this averaging at the first step. For fixed $S$ and $H$, large $K$ and $\eps\le K^{-SH}$, half a page suffices, with the $K^{SH}$ deterministic policies as arms (Appendix~\ref{app:refute}). In Theorem~\ref{thm:refute}(i) the cap on $\eps$ is independent of $K$. Appendix~\ref{app:affected} treats both versions of their paper and later papers.

\section{Fixed Instances}\label{sec:fixed}
Here the rows are i.i.d.\ with law $\nu$ on $[0,1]^K$ and arm marginals $P_a$. For a law $P$ on $[0,1]$ and a number $y$ let
$K_{\inf}(P,y)$ be the infimum of the relative entropy $\KL(P\|Q)$ over all laws $Q$ on $[0,1]$ with mean above $y$.
\begin{theorem}[fixed instance]\label{thm:asymptotic}
Fix $K\ge2$ and let $0<\eps_T\le1$.
\begin{enumerate}[label=(\alph*),leftmargin=*,itemsep=1pt,topsep=2pt]
\item If $\eps_T\log T\to\infty$, there are $(\eps_T,0)$-JDP learners depending only on $K,T,\eps_T$ such that on every instance, with any number of best arms,
\begin{equation}\label{eq:fixed-rate}
 \limsup_{T\to\infty}\frac{\E\Reg(T)}{\log T}\ \le\ C(\nu):=\sum_{a:\Delta_a>0}\frac{\Delta_a}{K_{\inf}(P_a,\mu^*)}.
\end{equation}
Use $\Delta_a/K_{\inf}(P_a,\mu^*)=0$ when $K_{\inf}(P_a,\mu^*)=\infty$, in particular when $\mu^*=1$.
\item If $\eps_T\log T$ does not tend to infinity, every sequence of $(\eps_T,0)$-JDP learners violates \eqref{eq:fixed-rate} on some Bernoulli instance, even with interior means and a unique best arm.
\item For fixed $\eps\in(0,1]$, one $(\eps,0)$-JDP learner satisfies \eqref{eq:fixed-rate} without knowing $T$.
\end{enumerate}
\end{theorem}
A learner is \emph{consistent} if its regret is $o(T^\gamma)$ for every $\gamma>0$ on every instance. For such learners, $C(\nu)$ bounds the liminf of $\E\Reg(T)/\log T$ from below (\citealp{burnetas1996}; Appendix~\ref{app:asymptotic}). \citet{honda2010} attain $C(\nu)$ without privacy in their bounded-support model with a unique best arm. For Bernoulli rewards $K_{\inf}(P_a,\mu^*)$ is the binary relative entropy $\kl(\mu_a,\mu^*)$ on suboptimal arms, as in \citet{lairobbins1985}.

The learner in (a), described with that of (c) in Appendix~\ref{app:asymptotic}, gives each person of a test block the tested arm with a small probability $q$ and an incumbent otherwise. Waiting on an optimal incumbent costs nothing, so $q$ can tend to zero faster than $\eps_T$, and the noise scale in \eqref{eq:fixed-block} tends to zero. The guarantee is asymptotic only. In the range of Theorem~\ref{thm:main}, \eqref{eq:gap-upper} in Appendix~\ref{app:upper} gives, under pure JDP, the finite-time bound $O(\ell\sum_{a:\Delta_a>0}1/\Delta_a+\ell K\log(2T)/\eps)$ on every fixed instance for the learner of Section~\ref{sec:upper}, continued to smaller scales. For (b), fix $0<v<1/2$ and take two Bernoulli instances: only arm 1, or only arm 2, has mean $1-v$, and all other arms have mean $v$. By \eqref{eq:fixed-pair} in Appendix~\ref{app:asymptotic}, their regrets add up to at least $(1-e^{-1})(1-2v)\min\{T,1/\eps_T\}$. Along any subsequence on which $\eps_T\log T$ stays bounded, the sum is at least a constant times $\log T$. On both instances $C(\nu)=(K-1)(1-2v)/\kl(v,1-v)$, which tends to zero as $v\downarrow0$. So for a small fixed $v$ at least one of the two regrets violates \eqref{eq:fixed-rate}.

\paragraph{Visible arms.} For Bernoulli rewards with $\mu^*<1$ and fixed $\eps$, \citet[Theorem 5]{azize2025} sharpen the earlier lower bound \citep[Theorem 3]{azize2022} on the liminf of $\E\Reg(T)/\log T$ under pure trace privacy to $\sum_{a:\Delta_a>0}\Delta_a/\mathrm d_\eps(\mu_a,\mu^*)$ for every consistent learner.
Their divergence is $\mathrm d_\eps(\mu_a,\mu^*)=\min_{\mu_a\le y\le\mu^*}\{\kl(y,\mu^*)+\eps(y-\mu_a)\}\le\eps\Delta_a$, so every suboptimal arm contributes at least $1/\eps$. For their upper bounds see Appendix~\ref{app:trace}.

\section{Extensions}\label{sec:extensions}
The first extension is to identify an $\alpha$-optimal arm with probability at least $1-\beta$ from a fixed number of people, for $0<\eps\le1$ and $0<\alpha,\beta<1$. Some $(\eps,0)$-JDP learner does so with $O(\log(K/\beta)\,[K/\alpha^2+1/(\eps\alpha)])$ people. If $\beta\le1/4$ and $\delta\le\eps/(4K)$, every $(\eps,\delta)$-JDP learner with this guarantee on every instance needs at least a universal constant times $[K/\alpha^2+\log(K)/(\eps\alpha)]$ people (Theorem~\ref{thm:bai}). For such $\delta$ and constant $\beta\le1/4$ the bounds agree up to logarithms of $K$, and pure trace privacy takes $K/\alpha^2+K/(\eps\alpha)$ people up to the same logarithms (Appendix~\ref{sec:bai-lower}; cf.\ \citealp[Lemma 8]{vietri2020} for trace DP and \citealp{steinke2017} for full-data selection).
In the second extension, each person has one of $S$ private contexts (the initial states in Section~\ref{sec:onestep}). The learner sees the person's context before choosing an arm, and the context is part of the protected data. The minimax regret under $(\eps,\delta)$-JDP is $S\,\Phi_{\sqrt K}(T/S)$ up to logarithms of $K$, $T$ and $1/\delta$ for $T\ge SK$, $0<\eps\le1$ and $0<\delta\le S/(100T)$ (Theorem~\ref{thm:contexts} in Appendix~\ref{app:contexts}).
The third extension concerns $K$ fixed linear bandit arms of rank $d$. For $0<\eps\le1$ and $0<\delta<1$, Theorem~\ref{thm:linear} in Appendix~\ref{app:linear} gives, under $(\eps,\delta)$-JDP, an additive term on top of $\sqrt{dT\log(KT)}$ of at most $\sqrt d/\eps$ up to logarithms of $K$, $T$ and $1/\delta$. We prove no lower bound for general sets; see Appendix~\ref{app:linear} for a concurrent preprint.

\section{Related Work and Open Questions}\label{sec:related}
\paragraph{Trace privacy.} The visible-arm upper bound in Table~\ref{tab:summary} comes from \citet[Theorems~4.1 and~4.4]{sajed2019} and \citet[Theorems~7 and~12]{azize2022}. Appendix~\ref{app:related} applies them to rows under pure trace DP and compares further work.
\paragraph{Joint privacy with contexts.} \citet{shariff2018} introduced JDP for contextual bandits, with protection in later rounds only. For linear contexts \citet{hehezhang2022} state a $d/(\eps+\delta)$ lower bound. Our additive $\widetilde O(\sqrt d/\eps)$ bound (Theorem~\ref{thm:linear}) assumes fixed arms, whereas in their setting the contexts vary across people.
\paragraph{Open questions.}\label{sec:discussion} Appendix~\ref{app:delta} settles the dependence on very small $\delta$ in Theorems~\ref{thm:main} and~\ref{thm:contexts} up to logarithms of $K$ and $T$; the exact powers of these logarithms are open. For linear bandits the dependence on the geometry of the action set remains open. For reinforcement learning with $H>1$ the sharp $S,H$-dependence of JDP regret and sample size is open.

\section*{Use of AI tools}
Large language models (Claude by Anthropic and GPT by OpenAI) helped write this paper and assisted in proving the theorems. The author takes full responsibility for the content.

\bibliographystyle{plainnat}
\bibliography{refs}
\clearpage
\appendix
\section{Privacy of a batch and of the interaction}\label{app:privacy}

Fix the public history at the entrance to a batch. It sets the length
$n$, a nonempty active set $I$ of size $m$, a candidate $c$ and a
probability $0<q\le1$. We take $1\le m\le K$, $T\ge1$,
$\varepsilon>0$, and $0<\delta<1$ in the approximate calibration.
User $i$ draws an independent Bernoulli$(q)$
flag and, on exploration, a uniform $J_i\in I$. The action is $J_i$
on exploration and $c$ otherwise. The contribution is respectively
$r_i(J_i)e_{J_i}$ and the zero vector. In particular an exploration
of $c\in I$ contributes to its bin, whereas a play of $c$ on the
other branch discards the reward. The candidate may also lie outside
$I$. The learner stores only the sums needed for the specified release.

Fix any two rows $r,r'$ for user $t$ and fix every other row. Reveal, for
the purpose of the proof, the flags and assignments of the other users
in this batch. Their common law is independent of $t$'s row and coins.
Their actions and their vector of contributions $s$ are now fixed.
We integrate the following inequalities over this common law, which
proves privacy jointly with the other users' actions.

The base mechanisms are the exponential mechanism \citep{mcsherry2007} and the Laplace mechanism \citep{dwork2006}. The trace identification rule in Appendix~\ref{sec:bai-lower} uses report noisy max \citep[Section~3.3]{dworkroth2014}.
\paragraph{Proof of Lemma~\ref{lem:selection}.}
Let $p_o=\exp(\lambda s_o)/\sum_{i\in I}\exp(\lambda s_i)$ and
$d_a=\exp(\lambda r(a))-1$, with $0\le d_a\le x=e^\lambda-1$.
The probability of output $o$, divided by $p_o$, is
\[
 F_r(o)=1-q+\frac qm\sum_{a\in I}
        \frac{1+\ind\{a=o\}d_a}{1+p_a d_a}.
\]
The term indexed by $o$ lies in $[1,1+x]$, while every other term
lies in $[1-p_a x,1]$ by $(1+y)^{-1}\ge1-y$. Summing gives
$1-qx/m\le F_r(o)\le1+qx/m$, since $\sum_{a\ne o}p_a\le1$.
The same holds for $r'$. With $x=m\tau/q$, $\tau=\tanh(\varepsilon/2)$,
the pointwise ratio is at most $(1+\tau)/(1-\tau)=e^\varepsilon$.
Summation over an event and integration over the other allocations
give the result in both orders.
\hfill\BlackBox

For an example with two arms, let $q=1$ and suppose the other people's scores are tied. Changing one row from $(0,0)$ to $(1,0)$ moves the probability of selecting arm~1 from $1/2$ to $\tfrac14+\tfrac12 e^\lambda/(1+e^\lambda)$. Only one of the two equally likely allocations changes the score.

\paragraph{Proof of Lemma~\ref{lem:vector}.}
Let $Q$ be the law with density $\prod_{a\in I} f_b(y_a-s_a)$,
where $f_b(z)=e^{-|z|/b}/(2b)$. For the actual law $P_r$ set
\[
 \psi_a(y_a)=\frac{f_b(y_a-s_a-r(a))}{f_b(y_a-s_a)},\qquad
 F_r(y)=\frac{dP_r}{dQ}(y)
       =1+\frac qm\sum_{a\in I}(\psi_a(y_a)-1).
\]
The proof of \citet[Lemma~F.1]{feldman2025} averages likelihood ratios for a common randomizer. Here the Laplace shifts depend on the arm, and independent inclusion with probability $q$ mixes that average with $1$. This participation rule also appears in the random check-ins of \citet{balle2020}. Their Eq.~(10) (arXiv:2007.06605) is a pure bound of a form similar to that in the proof of Lemma~\ref{lem:selection}: one step of an auxiliary algorithm in their analysis, given the earlier outputs, has the parameter $\log(1+p(e^{\eps_0}-1))$ if the local randomizer is $\eps_0$-DP and the person takes part in this step with probability at most $p$. See also \citet[Section~3.3]{dong2025}. \citet[Appendix~A.9]{dong2025} likewise fix the other allocations and allow unequal Gaussian shifts on disjoint coordinate blocks. \citet[Section~5 of arXiv:2106.00477v3]{koskela2023} give the Gaussian unit-shift mixture. \citet[Theorem~3.1 and Eq.~(2)]{chua2024} give the dominating pair and its log likelihood ratio.
Under $Q$ the $\psi_a$ are independent with mean one by translation
of a probability density. For $b=1/\log(1+x)$ their range is
$[(1+x)^{-1},1+x]$ by $0\le r(a)\le1$ and the triangle inequality.
In the pure case $|F_r-1|\le qx=\tau$. The same pointwise comparison
as for selection proves pure JDP.

For approximate privacy, the width of each range is at most $2x$.
Hoeffding's inequality gives
\[
 Q(|F_r-1|>\tau)\le
 2\exp\!\left(-\frac{m\tau^2}{2q^2x^2}\right)=2e^{-8L}
 \quad\text{at }x=\frac{\tau\sqrt m}{4q\sqrt L}.
\]
Let $B$ be the union of the exceptional sets for $r$ and $r'$.
For either actual law, $F\le1+qx\le1+\sqrt K$ when $m\le K$ and
$L\ge1$. Consequently
\[
 \max(P_r(B),P_{r'}(B))\le4(1+\sqrt K)e^{-8L}\le\delta
 \qquad (L=\log(32KT^3/\delta)).
\]
On $B^c$ the ratio $F_r/F_{r'}$ is at most $e^\varepsilon$.
Splitting any measurable event at $B$ yields
$P_r(E)\le e^\varepsilon P_{r'}(E)+\delta$. Interchanging $r,r'$
proves the reverse inequality. The comparison uses exceptional mass
under the two output laws.
\hfill\BlackBox

For the pure vector release the lack of a factor in $m$ also has a
direct witness. At $q=1$, compare the all-ones and all-zeros rows
with other sums zero. On $\{y_a\ge1\ \forall a\}$ all coordinate
ratios equal $e^{1/b}$, so the density ratio has that value on a set
of positive probability for every $m$.

How can the learner set the vector noise using only the batch and the privacy parameters?
\begin{lemma}[A calibration independent of the horizon]\label{lem:local-noise}
For privacy parameters $e>0$, $0<\gamma<1$, let
$\eta=\min(e,1)$ and $p_\gamma=\log(16/\gamma)$. The same vector
operation on $m$ bins is $(e,\gamma)$-JDP with scale
\[
 b_*(m,q;e,\gamma)=
 \min\!\left\{\frac1e,\
         \max\!\left(1,\frac{16q\sqrt{p_\gamma}}{\sqrt m\,\eta}\right)
       \right\}.
\]
\end{lemma}
\begin{proof}
The scale $1/e$ suffices even conditional on the target user's flag
and assignment because the two shifts on that branch differ by at
most one in $\ell_1$. For the other scale $b\ge1$ the ranges of the
$\psi_a$ have width $e^{1/b}-e^{-1/b}\le3/b$ (by convexity of
$\sinh$ on $[0,1]$). Hoeffding yields
$Q(|F_r-1|>\eta/4)\le2\exp(-mb^2\eta^2/(72q^2))$.
Every $F_r\le e^{1/b}\le\exp(1)$, so under either output law the
union for two rows has mass at most
$4\exp(1)\exp(-256p_\gamma/72)\le\gamma$.
On the complement the log ratio is at most
$\log((1+\eta/4)/(1-\eta/4))\le\eta$, as follows by integrating
$2/(1-v^2)$ from $0$ to $\eta/4$. Both proposed scales suffice, so
their data-independent minimum suffices.
\end{proof}

\paragraph{The full interaction.}
For actions computed from a common private signal and each user's data, see the billboard lemma of \citet{hsu2016}, restated by \citet[Lemma~2]{vietri2020}. As in \citet[Lemma~21]{attias2026} and \citet{zhou2026weighted}, we isolate the affected block and simulate the suffix. The guarantee of \citet{zhou2026weighted} also covers the others' actions. Here the others' allocations in the same block also enter its release, so we compare these allocations and the release jointly.
Fix a distinguished calendar time $t$ and neighboring input tables.
The history of batches completed before the batch containing $t$,
including their actions, has the same law for the two tables.
Indeed the start, length and instructions of each such batch are
determined by earlier public releases, public randomness and the
horizon, before its first user arrives. Thus the batch containing $t$
is located without querying row $t$. Condition on this common
history. The comparison just proved gives the protected actions in
that batch jointly with its release. An unfinished batch can discard
all its sums and make no release. All later instructions, actions and
the final recommendation can be simulated from the public state, the
other fixed rows and fresh coins. This simulation is the same Markov
kernel for both tables. Integrating an event probability in $[0,1]$
against a DP inequality preserves that inequality (integrate its
superlevel sets). Applying this to the simulation and then averaging
the common history proves Definition~\ref{def:jdp}, with one batch's parameters.
The construction uses fresh users for each release. In particular
the selected candidate can be played later without exposing its
selection batch's individual allocations.

\paragraph{Rows chosen during the interaction.} Let the others choose their rows one after the other, from their own data and coins, the releases of all completed batches, and their own earlier rows, actions and rewards. Their data and coins are independent of the learner's coins. Let the two possible rows of person $t$ be given by two rules on what the others have seen before round $t$. Nobody else sees $a_t$ or the reward of $t$. Then the inequality of Definition~\ref{def:jdp} holds, with the same parameters, for the joint law of everything that the others see. For the proof fix the data and the coins of the others. Given the history at batch entry, all allocations can be drawn independently with fresh coins before consulting any row of this batch. Until the release, the messages to each other person use only this history and that person's row and allocation. In time order the others' joint view is thus determined without the row or allocation of $t$. So the history before this batch, and the allocations of the others in it, have the same law in both cases. Given them, the rows of the others in this batch and both rows of $t$ are fixed, and Lemmas~\ref{lem:selection}, \ref{lem:vector} and~\ref{lem:local-noise} compare the release of the batch. If $t$ is in no batch, or if its batch does not end, nothing that the others see depends on its row, and the two laws are equal. Everything later is computed in both cases by the same rules from this release, the earlier history, the allocations of the others and fresh coins. Besides this comparison and the independence and observation rules above, the argument uses that the parameters of a batch are set before its first member arrives, that the batch releases nothing before it ends, and that the learner later uses nothing about its members except the release. The blocks of Appendix~\ref{app:asymptotic} and the stages of Appendix~\ref{app:refute} have these properties, and the comparison of their releases, given the allocations of the others, is proved there. In a stage a row is a response tree and an allocation is a pair $(I,J)$. For the trace constructions in Appendices~\ref{sec:bai-lower} and~\ref{app:trace}, fix any rounding coins. The sums released with Laplace noise have sensitivity one. For either rule using a subset of rewards, couple the arm draws and the learner's subset across runs. The views agree unless $t$ is retained, which has probability at most $\delta$. Keep the subset internal to the release. The argument does not cover the learner with contexts, whose proof conditions on all routing counts (Appendix~\ref{app:contexts}).

\section{Lower bounds for private reinforcement learning}\label{app:refute}

\paragraph{Protocol and reading.}
In \citet[Definitions 1--3]{vietri2020} a person is a tree of responses: an initial state, and a state and a reward after every sequence of actions. For two trees of person $t$, JDP compares the joint laws of the actions in all other episodes and of the released policy. The actions of person $t$ are not part of this view. For utility the trees are drawn independently from an MDP with $S$ states, $K=A$ actions, $H$ steps, time-dependent dynamics, rewards in $[0,1]$ and any initial distribution. A policy $\pi$ maps states and steps to actions, $\rho^\pi\in[0,H]$ is its expected total reward, $\rho^*=\max_\pi\rho^\pi$ and $\E\Reg(T)=\sum_{t\le T}\E(\rho^*-\rho^{\pi_t})$. If a state admits only a forced action, let every action act there as the forced one and release the legal version of the policy.

We read the bounds as follows. For all $S$ and $H$ there is a constant $c'>0$ such that the regret bound holds with $c'$ for all $K$, $\eps$ and $T\ge\max\{S^{1.1},SK\log(HT)/\eps\}$, and the PAC bound with $c'$ for all $K,\eps,\alpha,\beta$. Theorem~\ref{thm:refute} with $c<c'$ contradicts both. A constant that may also depend on $K$ and $\eps$ would make the privacy term in the regret bound redundant, since this term is at most $(2/e)\sqrt{SKH}/\eps$ times $\sqrt{HSKT}$ for every $T$. We count $T$ in episodes. If $T$ counts steps, the privacy term becomes $SKH\log(HT)/\eps$ in our notation, which is no smaller.

\paragraph{The learner.}
The first groups learn a roll-in policy for each target state at each step $h=2,\dots,H$, with state-visit indicators as scores. New groups then treat the steps from last to first. We adapt ExpOracle \citep[arXiv v1]{misra2020} with the exponential mechanism as bandit oracle. \citet[Algorithm~1 and Theorem~3.1]{he2026towards} also update a policy in batches by the exponential mechanism under joint privacy: they sample a value function from a general class and prove $(\eps,\delta)$-JDP with a regret bound.

The learner is the scheme of \citet[arXiv v1, Algorithms 1 and 2]{misra2020}, which is policy search by dynamic programming \citep{bagnell2003} with a learned policy cover. The exponential mechanism replaces their contextual bandit oracle. Use $G=H+SH(H-1)/2$ consecutive groups of $n_0$ people in fixed target order. The proof of Theorem~\ref{thm:refute} fixes $n_0$. Each group runs one stage.

\emph{A stage at step $h$.} Given are $S$ public roll-in policies for the steps before $h$ and a public continuation for the steps after $h$. For each person of the group the learner draws a roll-in policy $I$ and an action $J\in[K]$, uniformly and independently. The person receives the actions of $I$ before step $h$, the action $J$ at step $h$ in whatever state, and then the actions of the continuation. A statistic $u\in[0,1]$ is computed from the states and rewards that follow. Let $X_{s,a}$ be the sum of $u$ over the people of the group with $s_h=s$ and $J=a$. The output is a map $f:[S]\to[K]$, drawn independently over $s$ with
\[
 \Prob(f(s)=a)\propto e^{\lambda X_{s,a}},\qquad \lambda=\log(1+K\tau),\quad \tau=\tanh(\eps/2).
\]

\emph{Policies that reach a state.} For $h=2,\dots,H$ and every state $s^*$ build a policy $\psi_{s^*,h}$ for the steps before $h$. For $j=h-1,\dots,1$ run a stage at step $j$ with the roll-ins $\psi_{1,j},\dots,\psi_{S,j}$ (none for $j=1$) and $u=\ind\{s_h=s^*\}$. The continuation is the part of $\psi_{s^*,h}$ found so far, and a fixed action from step $h$ on. The output is $\psi_{s^*,h}$ at step $j$. Earlier constructions use uniform policy-cover roll-ins \citep[Algorithm~1]{du2019provably} and state-visit rewards \citep[arXiv v1, Section~3.1]{jin2020rewardfree}. \citet[arXiv v1, Section~3.2]{mhammedi2023} note that with observed states a policy cover can be built by optimizing such visitation rewards with policy search by dynamic programming.

\emph{The released policy.} For $h=H,\dots,1$ run a stage at step $h$ with the roll-ins $\psi_{1,h},\dots,\psi_{S,h}$ (none for $h=1$), the continuation $\pi_{h+1},\dots,\pi_H$ and $u=(r_h+\dots+r_H)/H$. The output is $\pi_h$. All later people follow $\pi=(\pi_1,\dots,\pi_H)$, and $\pi$ is released. If the protocol ends before the last group does, a fixed policy is released.

For $H=1$ there is one stage and there are no roll-ins.

\begin{lemma}\label{lem:rl-privacy}
For $\eps>0$ the learner is $(\eps,0)$-JDP on all response trees with rewards in $[0,1]$.
\end{lemma}
\begin{proof}
People after the last group influence no output about others. Let person $t$ belong to a group. Fix the public input of its stage, the trees of all other people, and the draws $(I,J)$ of the others in the group. None of these depends on the tree of $t$. Let $Q$ be the law of $f$ computed from the others alone. Fix also the roll-in $I$ of person $t$. On the tree of $t$ this determines the state $s$ at step $h$ and the statistic $u_a$ that results from $J=a$. Compared with omitting person $t$, only the scores in state $s$ change. The proof of Lemma~\ref{lem:selection}, with $q=1$, $m=K$ and the row $(u_a)_a$, gives $1-\tau\le\Prob(f)/Q(f)\le1+\tau$ for every $f$ after averaging over $J$. This holds for every $I$ and every tree of $t$, with the same $Q$. So for two trees of $t$ the probabilities of $f$, jointly with the actions of the others in the group, have a ratio of at most $(1+\tau)/(1-\tau)=e^\eps$. All other outputs about the others are computed from $f$, from earlier outputs, and from the trees and coins of other people. For the post-processing argument see Appendix~\ref{app:privacy} and \citet[Lemma~2]{vietri2020}.
\end{proof}

\begin{lemma}[one stage]\label{lem:rl-stage}
Fix the public input of a stage. Let $m(s)=\Prob(s_h=s)$ in this stage, let $q(s,a)$ be the mean of $u$ after action $a$ in state $s$ at step $h$, and $g(s)=\max_aq(s,a)-q(s,f(s))$. If $0<\eps,\xi\le1$, $0<b<1$ and
$n_0\ge(8K/\xi^2+6/(\eps\xi))\log(K^S/b)$, then $\sum_sm(s)g(s)\le\xi$ with probability at least $1-b$.
\end{lemma}
\begin{proof}
Each of the $K^S$ maps $f$ has probability proportional to $\exp(\lambda\sum_sX_{s,f(s)})$. One person adds $u\ind\{J=f(s_h)\}$ to the sum for $f$. As $J$ is uniform and independent of $s_h$, this has mean $v(f)/K$ with $v(f)=\sum_sm(s)q(s,f(s))$. Let $f^*$ maximize $v$ and let $v(f)<v(f^*)-\xi$. The difference $Y$ of the contributions of one person to the sums for $f$ and $f^*$ satisfies $|Y|\le1$, $\E Y<-\xi/K$ and $\E Y^2\le2/K$. With $\theta=\min\{\xi/4,\lambda\}$ and $\sum Y$ over the group,
\[
 \Prob(\text{output }f)\le\E\min\{1,e^{\lambda\sum Y}\}\le\E e^{\theta\sum Y}
 \le\Bigl(1-\frac{\theta\xi}K+\frac{2\theta^2}K\Bigr)^{n_0}\le e^{-n_0\theta\xi/(2K)} .
\]
Since $\lambda\ge K\tau/(1+K\tau)$ and $\tau\ge\eps/3$, we have $K/\theta\le4K/\xi+3/\eps$. A union bound over the maps completes the proof. The scores, up to the factor $K$, and the second-moment argument follow \citet[arXiv v1, Proposition~6]{misra2020}.
\end{proof}

\begin{lemma}[the policy]\label{lem:rl-policy}
Let $0<\eps,\eta\le1$, $0<b<1$, $\kappa=1+2S(H-1)$ and $D=\kappa^2$. After $G$ stages, if $n_0\ge(8KD^2/\eta^2+6D/(\eps\eta))\log(K^SG/b)$, then $\rho^*-\rho^\pi\le\eta H$ with probability at least $1-b$.
\end{lemma}
\begin{proof}
The learned policies may miss states that are hard to reach. We adapt the truncation argument of \citet[arXiv v1, Section~4]{mhammedi2023}, switching policies at the first rare visit. Put $\xi=\eta/D$. By Lemma~\ref{lem:rl-stage}, used for each stage given the past, all $G$ stages satisfy $\sum_sm(s)g(s)\le\xi$ with probability at least $1-b$. Work on this event. Let $p_j(s)$ be the probability that $\psi_{s,j}$ reaches $s$ at step $j$, and call the pair $(s,j)$ rare if $j\ge2$ and $p_j(s)<\kappa\xi$. Let $w_j(s)$ be the largest probability, over all policies, of the event that $s_j=s$ and no pair $(s_i,i)$ with $i<j$ is rare. We claim that
\[
 w_j(s)\le p_j(s)+\kappa\xi\qquad\text{for all }j\ge2\text{ and }s.
\]
Then $w_j(s)\le2p_j(s)$ if $(s,j)$ is not rare, and $w_j(s)\le2\kappa\xi$ if it is.

We use induction on $j$. Take a policy that attains $w_j(s^*)$ and change it so that from the first rare pair on it follows $\psi_{s^*,j}$. It still reaches $s^*$ at step $j$ with probability at least $w_j(s^*)$. Let $m_i$ and $g_i$ be the functions $m$ and $g$ of the stage at step $i$ for the target $s^*$ at step $j$. By the performance difference identity, which also holds for a comparison policy that depends on the past, the changed policy reaches $s^*$ with probability at most
\[
 p_j(s^*)+\sum_{i<j}\ \sum_{s:\,(s,i)\text{ not rare}}w_i(s)g_i(s).
\]
For $i=1$ the inner sum is at most $\xi$, since $w_1=m_1$. For $i\ge2$ the roll-ins give $Sm_i(s)\ge p_i(s)\ge w_i(s)/2$ for the pairs that are not rare, and the inner sum is at most $2S\xi$. The total is at most $\kappa\xi$, which proves the claim. This combines the performance difference argument of \citet[Theorem~1]{bagnell2003} with the cover comparison of \citet[arXiv v1, Theorem~5]{misra2020}.

Now follow an optimal policy up to the first rare pair and $\pi$ from there on. This loses at most $H$ times the probability that a rare pair is met, hence at most $H\cdot S(H-1)\cdot2\kappa\xi$. By the same identity, with $u=(r_h+\dots+r_H)/H$, the changed policy exceeds $\rho^\pi$ by at most $H\kappa\xi$. Together $\rho^*-\rho^\pi\le H\kappa\xi\,(2S(H-1)+1)=H\kappa^2\xi=\eta H$. For related bounds on the loss from poorly covered states see \citet[arXiv v1, Definition~3.2 and Eq.~8]{jin2020rewardfree} and \citet[arXiv v1, Appendix~D]{mhammedi2023}.
\end{proof}
For $0<\eta,\eps\le1$ and $0<b<1$, $O((S^6H^6K/\eta^2+S^4H^4/(\eps\eta))\log(KSH/b))$ episodes thus give gap $\le\eta H$ with probability $\ge1-b$.

\paragraph{Proof of Theorem~\ref{thm:refute}.}
Since $\kappa\le2SH$ and $G\le SH^2$, we have $GD^2H^2\eps_0\le16S^5H^8\eps_0\le(c/16)^3$. We use $1+\log H\le H$ and $K\ge1/\eps_0\ge G$. Let $N=Gn_0$ with the least $n_0$ allowed by Lemma~\ref{lem:rl-policy}.

(i) Put $r=T\eps/(SK\log(HT))$, $\eta=c/(4Hr)$ and $b=1/T$. Then $\E\Reg(T)\le H(N+T\eta+1)$, also if $N\ge T$. As $K,G\le T$, $\log(K^SGT)\le3S\log T$. Divide by $SKH\log(T)/\eps$. Since $r^2\eps\le4\eps_0$ and $r\le2\eps_0K$, the term $N$ gives at most
\[
 3G\Bigl(\frac{128D^2H^2r^2\eps}{c^2}+\frac{24DHr}{cK}\Bigr)+G\eps\le\frac{3c}8+\frac c{16} .
\]
As $\log(HT)\le H\log T$, the term $T\eta$ gives at most $rH\eta=c/4$, and the last term at most $\eps$. The published privacy term is at most $SKH\log(HT)/\eps\le HT$. The range of $T$ is not empty, since the least $T\ge3$ with $r\ge1$ has $r\le2$. All its members satisfy $T\ge SK/\eps\ge S^{1.1}$.

(ii) Put $\eta=\alpha/H$, $b=(\beta/K)^4$ and $\varrho=\max\{1,\log(K)/\log(1/\beta)\}$. As $G\le K$, $\log(K^SG/b)\le10S\varrho\log(1/\beta)$. Divide $N$ by $\frac{SKH}{\alpha\eps}\log\frac1\beta=\frac{SK}{\eta\eps}\log\frac1\beta$. Since $\varrho\eps/\alpha\le\eps_0$, $\varrho/K\le\log(K)/K\le\eps_0\log(1/\eps_0)\le\frac4e\eps_0^{3/4}$ and $GD\le4S^3H^4$, the quotient is at most
\[
 10G\varrho\Bigl(\frac{8D^2H\eps}\alpha+\frac{6D}K\Bigr)+G\eps\le\frac c4 .
\]
For $T\le(K/\beta)^3$ the expected number of episodes with policy gap above $\alpha$ is at most $N+bT\le N+\beta$, and the expected first $\alpha$-optimal episode, censored at $T$, is at most $N+1+\beta$. Both are still at most $c$ times the published privacy term. If $\eps\ge1/K$, then $K\ge1/(\eps_0\alpha)\ge SH/\alpha$, and this term is at most $SHK^2\log(1/\beta)/\alpha<(K/\beta)^3$. Thus for $\eps\ge1/K$ the range includes runs longer than this term.\hfill\BlackBox

\paragraph{One state and one step.} Let $S=H=1$, $0<c\le1$, $0<\alpha<1$, $0<\beta\le1/K$, $K\ge12/c$ and $0<\eps\le c\alpha/120$. Take $n=n(\alpha,\beta)$ from \eqref{eq:bai-size}, with $\lambda=\log(1+K\tanh(\eps/2))$. As $\log(1/\beta)\ge\log K$ and $K\ge12$, $\log(4K/\beta)\le\log(1/\beta)\,\log(4K^2)/\log K\le2.56\log(1/\beta)$. Divide $n$ by $cK\log(1/\beta)/(\alpha\eps)$. The first term of the maximum gives at most $2.56\cdot40\,\eps/(c\alpha)\le0.86$. For the second, $K\tanh(\eps/2)\ge5.99\,\eps/c$, so $\lambda\ge5.8\,\eps/c$ because $\eps/c\le1/120$ and $\log(1+x)\ge x-x^2/2$, and it gives at most $2.56\cdot2\,\eps/(c\lambda)\le0.89$. Rounding up adds less than $0.001$. So $n\le cK\log(1/\beta)/(\alpha\eps)$.

\paragraph{A short argument for fixed $S$ and $H$.} For fixed $S$ and $H$ the failure has a short proof. Fix $S,H\ge1$ and $0<c\le1$, and take $0<\xi\le1$ and $0<b<1$. Treat the $M=K^{SH}$ deterministic policies as arms and let $0<\eps\le1/M$. Each of $N$ people follows an independent uniform policy. The row of a person holds the total rewards of all $M$ policies on the person's tree, divided by $H$. Select one policy as in Lemma~\ref{lem:selection}, with $m=M$ and $q=1$, and let all later people follow it. This is $(\eps,0)$-JDP. By Lemma~\ref{lem:rl-stage} for one state, one step and $M$ actions, the selected policy loses at most $\xi H$ with probability at least $1-b$ if $N=\lceil14\log(M/b)/(\eps\xi^2)\rceil$. Apart from the logarithm, $\eps N$ does not grow with $K$. Now let $T\ge3$ and $1\le T\eps/(SK\log(HT))\le2$, so that $T\ge M$. With $\xi=c/(8H)$ and $b=1/T$ we get $\E\Reg(T)\le H(N+\xi T+1)\le c\,SKH\log(T)/\eps$ for $K\ge7200H^2/c^3$. For policy learning let $0<\alpha\le H$ and $0<\beta<1/8$. With $\xi=\alpha/H$ and $b=\beta$ the policy is $\alpha$-optimal with probability at least $1-\beta$, and it is fixed after at most $c\,SKH\log(1/\beta)/(\alpha\eps)$ episodes once $K\ge2$ and $K/\log K\ge15H^2/(c\alpha)$. Theorem~\ref{thm:refute} says more in several respects. Its $\eps_0$ does not depend on $K$ and is polynomial in $1/S$ and $1/H$, whereas here $\eps\le K^{-SH}$. Part~(i) allows $T\eps/(SK\log(HT))$ up to $2\min\{(\eps_0/\eps)^{1/2},\eps_0K\}$ instead of $2$. In part~(ii) the condition on $K$ does not involve $\alpha$, and the bound on $\eps$ depends on $K$ only through $\log K$.

\paragraph{Fixed gaps and large horizons.}
The published regret proof cites \citet{shariff2018}, whose Claim~14 assumes fixed gaps, large $T$ and expected regret at most $T^{3/4}$. Suppose that every policy with $\rho^*-\rho^\pi\le\gamma H$ is optimal, for some $0<\gamma\le1$ known to the learner. With $\eta=\gamma$ and $b=1/T$, for every $T\ge\max\{3,K,SH^2\}$,
\[
 \E\Reg(T)\le H(N+1)\le\Bigl(\frac{24GD^2\eps}{\gamma^2}+\frac{18GD}{\gamma K}+\frac{2G\eps}{SK}\Bigr)\frac{SKH\log T}\eps .
\]
For fixed $S,H,\gamma$ this factor vanishes uniformly in $T$ as $\eps\to0$ and $K\to\infty$.

\paragraph{Visible actions.}
For $S=H=1$ and small $c$, hiding actions is essential at some horizons in (i). Let $S=H=1$ and $K\ge2$, and let a learner with worst-case regret $B$ protect the whole sequence of actions with $(\eps,0)$-DP. Then
\[
 B\ge\min\Bigl\{\frac T8,\ \frac{K-1}{4\eps}\log\frac T{8B}\Bigr\},
\]
a finite-$T$ variant of the argument of \citet[Claim~14]{shariff2018}. For the proof let action~1 pay $1/2$ and the others $0$. Some action $a\ge2$ is played at most $m=4B/(K-1)$ times with probability at least $1/2$. Now let $a$ pay $1$ to everyone. The probability of a sequence of actions depends only on the rewards of the actions played, so by group privacy it falls at most by the factor $e^{-\eps N_a}$, where $N_a$ is the number of plays of $a$ in the sequence. Every episode without $a$ now costs at least $1/2$, so $B\ge(T-m)e^{-\eps m}/4$. If $B\le T/8$, then $m\le T/2$ and $\eps m\ge\log(T/(8B))$. Thus for each $v>0$, $B\ge vK\log T/[16(1+v)\eps]$ for all sufficiently large $T\ge(K/\eps)^{1+v}$. For fixed $w>0$, $\eps=K^{-w}$, $v<\min\{w/2,1\}/(1+w)$ and all large $K$, the range in (i) contains such $T$. See also \citet[Lemma~7]{vietri2020} for a comparison on events with few pulls of the changed arm.

\paragraph{Their hard MDPs.}
In the MDPs of their proof (the figure ``Class of hard MDP instances used in the lower bound'') one of $S-2$ start states leads, by the first action, to one of two absorbing states with a forced action. Only the first action matters. The single stage at step~1 with $u=(r_1+\dots+r_H)/H$ and fixed later actions suffices. So on this family, and for $H=1$ on all MDPs, $G=D=1$, and Theorem~\ref{thm:refute} holds with $\eps_0=(c/16)^3/H^2$ for every $S\le(K/\eps)^{10}$. Their description gives total reward $0$ or $H$ and their regret proof $\{0,H-1\}$. Both are covered.

\paragraph{Counting bad episodes on an infinite run.}
An uncensored first-good time on an infinite run is a different quantity. For an infinite count of bad \emph{played arms} there is already a nonprivate obstruction. It follows from \citet[Lemma~16.3]{lattimore2020}; we give a short direct proof with the likelihood ratio, as in \citet[Lemma~18]{kaufmann2016}.
\begin{proposition}\label{prop:infinite-count}
For $K\ge2$ and $0<\alpha<1/8$, there are two one-state, one-step Bernoulli instances such that every learner run forever, with or without privacy, has infinitely many episodes of arm gap greater than $\alpha$ in expectation on at least one instance.
\end{proposition}
\begin{proof}
In $\nu$, arm~1 has mean $1/2+2\alpha$ and all others have mean $1/2$. In $\nu'$ raise only arm~2 to $1/2+4\alpha$. Draw all entries independently. Every pull of arm~2 is bad under $\nu$. If $\E_\nu N_2(\infty)<\infty$, choose a finite integer $m$ for which $\Prob_\nu(N_2(\infty)\le m)\ge1/2$.

On the history of the learner's seed, actions and observed rewards through $t$, the likelihood ratio $d\Prob_{\nu'}/d\Prob_\nu$ has one factor for each pull of arm~2. It is $1+8\alpha$ for a success and $1-8\alpha>0$ for a failure. Hence for $A_t=\{N_2(t)\le m\}$,
\[
 \Prob_{\nu'}(A_t)\ge(1-8\alpha)^m\Prob_\nu(A_t)
 \ge (1-8\alpha)^m/2 .
\]
The events decrease to $\{N_2(\infty)\le m\}$, so this event has positive probability under $\nu'$. There all but at most $m$ episodes play an arm of gap at least $2\alpha$. This proves the claim.
\end{proof}
The count is for the arm played, equivalently the sampled deterministic policy at one state. If one evaluates a mixed policy before drawing its arm, the half--half mixture of arms 1 and 2 has policy gap exactly $\alpha$ on both instances. In the finite counterexample each training policy and the released policy are deterministic once sampled.

\section{What is affected}\label{app:affected}

\subsection{Vietri et al.}
\paragraph{Theorem 6 (regret).} In both the ICML paper and arXiv:2009.09052v1 of \citet{vietri2020}, Definition~3 protects the other users' actions and the final policy under replacement of one user. At $H=1$ a user supplies an initial state and one potential reward per action. Definition~2 sums policy gaps $\rho^*-\rho^{\pi_t}$. Theorem~6 states no range for $H$. For every $\eps$-JDP algorithm it asserts that some MDP with $S$ states, $A$ actions and $H$ steps per episode gives expected regret
\begin{equation}
 \E[\mathrm{Regret}(T)]=\Omega\!\left(\sqrt{HSAT}+\frac{SAH\log(T)}{\eps}\right).
 \label{eq:published-reg}
\end{equation}
In arXiv v1 and the ICML supplement, Section~6 states this bound for any initial state and any $T\ge S^{1.1}$. The ICML main text specifies neither condition. Both appendix restatements retain the threshold on $T$ and omit the initial-state clause. Theorem~\ref{thm:refute}(i) covers every initial law, including point masses, and every $T$ in its range satisfies $T\ge S^{1.1}$. On these finite ranges \eqref{eq:published-reg} fails for each $S,H$ with constants uniform in $A,\eps$, whether $T$ counts episodes or steps.

\paragraph{Equation (42) and Lemma 9.} The proofs in arXiv v1 and the ICML supplement say ``conditioning on the output of future events does not affect the probability of the present event.'' In both versions Lemma~9 places no restriction on $H$. It asserts that under public-state JDP (Definition~5), for each initial state $s$ the trace $\mathcal M_{1,s}(U,S_1)$ comes from an $\eps$-DP bandit mechanism on the users $U_s$ starting at $s$. Definition~5 fixes all initial states across neighbors. Definition~4 includes the person's own arm in this trace. In Proposition~\ref{prop:separation} take $H=S=1$, $A=T=2$, a public start and a constant final policy. At $r_1(1)=1$, (42) would give $2p/(1+p)=p$. The trace event $(a_1,a_2)=(1,2)$ has probabilities $p$ and zero on neighboring rows. This contradicts (42) and the conclusion of Lemma~9 for every $0<p<1$. A machine-generated review \citep{pith2026} gives an example against (42) and explains the gap in the derivation of Theorems~5 and~6. It labels this objection unverified and elsewhere calls the lower bounds reasonable. \citet[Remarks~4.5 and~D.5]{nguyentang2026} already report a gap in the reduction to bandits, in a different step: the hard instances share their absorbing states across initial states.

\paragraph{Theorem 5 and Lemma 10 (PAC).} Both versions leave the range of $H$ unspecified. For an $\eps$-JDP agent that is $(\alpha,\beta)$-PAC for some $\beta\in(0,1/8)$, each asserts the existence of a fixed-horizon episodic MDP, with no threshold on $T$ or stated range for $\alpha$. Lemma~10 assumes public initial states. Both describe $n_{\mathcal M}$ as ``the number of episodes until the algorithm's policy is $\alpha$-optimal with probability at least $1-\beta$'' and assert
\begin{equation}
 \E[n_{\mathcal M}]\ge\Omega\!\left(\frac{SAH^2}{\alpha^2}
                +\frac{SAH}{\alpha\eps}\ln\!\left(\frac1\beta\right)\right).
 \label{eq:published-pac}
\end{equation}
Definition~1 requires that ``with probability at least $1-\beta$ it follows an $\alpha$-optimal policy $\pi$ such that $\rho^*-\rho^\pi\le\alpha$ except for at most $f(S,A,H,1/\alpha,\log(1/\beta))$ episodes.'' It does not define $n_{\mathcal M}$. In the finite protocol we consider three readings of $n_{\mathcal M}$, namely the reporting time, the count $B_T$ of episodes with policy gap greater than $\alpha$, and the first good episode censored at $T$. The proof of Lemma~10 counts locally bad actions at visits to $s$ and uses $\E n_{\mathcal M}\ge\sum_s\E n_s$. For $28\alpha\le H$, a local loss of $14\alpha$ at just one of 32 uniform starts costs $14\alpha/32<\alpha$ in policy gap.

Under the conditions of Theorem~\ref{thm:refute}(ii), its proof in Appendix~\ref{app:refute} shows that $c$ times the privacy term in \eqref{eq:published-pac} bounds the report time (stop at $N$) and, for $T\le(A/\beta)^3$, $\E B_T$ and $\E[\min\{T,\tau_\alpha\}]$, where $\tau_\alpha$ is the first good episode. The learner protects the start, so it also meets Definition~5 for Lemma~10. Thus \eqref{eq:published-pac} fails for every $S$ and $H$ in both versions on each of these finite-protocol readings, if its constant is uniform in $A$ and $\eps$. An uncensored hitting time on an infinite run is a different question.

Both lower-bound proofs use Lemma~9. \citet{vietri2020} attribute the statistical PAC term to \citet[Theorem~2]{dann2015} and the statistical regret term to \citet{jaksch2010}. Lemma~9 is not used for the first term in \eqref{eq:published-pac}. In both versions the introduction infers a privacy cost that ``grows linearly with the state space size,'' and Appendix~B.1 (arXiv v1 and ICML supplement) says ``the privacy term matches the lower bound in $\varepsilon$ and $\alpha$.'' Both comparisons rely on the same lower bounds. Our examples fix $S$ and $H$ and vary $A$ and $\eps$, so they do not settle either comparison.

Lemma~11 (``also satisfies $\eps$-JDP in the public state setting'') restricts adjacency. Lemma~8 assumes full-trace DP. Theorem~1 (``Algorithm (2) PUCB is $\eps$-JDP'') and the PUCB upper bounds in Theorems~3 and~4 use private counters. These results are \emph{not affected} by Lemma~9.

\subsection{Wu et al.}
In arXiv:2306.01121v2 of \citet{wu2023}, Definition~1 protects the other users' actions. A final policy can be discarded. Their $A$ is our $K$ and at $H=1$ their episode count $K$ is our $T$. They sum gaps at the visited initial states. For i.i.d.\ starts, our policy is sampled before the start, so averaging gives its gap in Appendix~\ref{app:refute}, even for a point mass.

\paragraph{Bounded rewards.} Remark~5 gives ``$\Omega(\sqrt{HSAK}+SAH\log K/\epsilon)$'' and Table~1 gives ``$\Omega(\sqrt{HSAT}+SAH\log T/\epsilon)$.'' If these are uniform finite bounds in $A,\eps$ for i.i.d.\ starts, Theorem~\ref{thm:refute}(i) refutes both for each $S,H$.

\paragraph{Lemma 25.} The statement reads ``the trace $\mathcal M_{1,s}(U,S_1)$ is the output of an $\epsilon$-DP MAB mechanism on input $U_s$.'' Definition~3 protects every action in that trace, and Definition~5 fixes the public states. Use the same two users at one public state, clipping real rewards to $[0,1]$ before using them. This preserves JDP on the larger input domain and leaves the trace event with probabilities $p$ and zero. If Lemma~25 covers $H=1$, this contradicts it as it does Vietri et al.'s Lemma~9.

\paragraph{Theorem 8, Table 1 and Remark 5 (heavy tails).} Theorem~8 says ``there exists a heavy-tailed MDP'' and gives $\Omega((SA/\epsilon)^{v/(1+v)}K^{1/(1+v)})$ at $H=1$, also in Table~1. The proof invokes Lemma~25, explicitly identified as Vietri et al.'s Lemma~9, after Lemma~24 to apply full-trace Theorem~7 to the $S-2$ bandits at public initial states. Theorem~8 allows unbounded rewards with bounded $(1+v)$th absolute moment, $0<v\le1$. Our regret guarantee covers only the bounded subclass. The proof of Theorem~8 thus relies on Lemma~9 at $H=1$. We give no counterexample to this heavy-tailed lower bound. Any optimality claim in Remark~5 based on this lower bound needs a separate proof.

Lemma~24 (``also satisfies $\epsilon$-JDP in the public initial state setting'') restates \citet[Lemma~11]{vietri2020} and restricts adjacency. Theorems~1--6 give algorithmic privacy or upper bounds, Theorem~7 assumes trace DP, and Theorem~9 (``For any $\epsilon$-LDP algorithm'') uses a separate locally private construction. These results are \emph{not affected}.

\subsection{Qiao and Wang}
\paragraph{Theorems 5.3 and 5.6.} In arXiv:2404.07559v1 of \citet{qiao2024}, rewards are ``deterministic and known'' and every episode starts at a fixed state $s_1$ (Section~2.1). At $H=1$ the payoff matrix at $s_1$ is known. At $H=1$ and under mixed-policy regret, playing a fixed equilibrium therefore gives zero regret with constant LDP reports and no use of trajectories. Under that convention, positive bounds in Theorems~5.3 and~5.6 would require $H\ge2$. The authors describe the privacy term of Theorem~5.3 as ``a direct adaptation'' of Vietri et al.'s bound. For $H\ge2$ this term and the optimality comparison drawn from it rely on Theorem~6 of the cited ICML paper. Its proof in the ICML supplement uses Lemma~9, as does the proof in arXiv v1. With one action for the second player ($B=1$, their single-agent case) such a game is an MDP with a fixed start. For fixed $S,H$, $0<w\le1$ and all large $A$, take $\eps=A^{-w}$, $c^3=2^{16}S^5H^8\eps$ and the least $T$ in Theorem~\ref{thm:refute}(i). The regret is then at most $O_{S,H}(A^{-w/3}\log A)$ times $HSA/\eps$. For $B=1$, a uniform lower bound with this term fails on these runs even up to logarithms. We give no counterexample for $B\ge2$.

The statistical and local lower bounds cite separate results of \citet{bai2020selfplay} and of \citet{garcelon2021local}, respectively. Those proof routes at $H>1$, and the upper bounds of Theorems~4.1, 4.2, 5.2 and~5.5 derived from privatizer accuracy, are \emph{not affected}.

\section{The bandit algorithm and its regret}\label{app:upper}

Throughout this appendix $K\ge2$, $T\ge K$, $0<\varepsilon\le1$ and
$\delta$ is in the range of Theorem~\ref{thm:main}. Put $C_0=2^{14}$ and use
$\ell,L$ from Section~\ref{sec:results}. To keep
the confidence and privacy logarithms distinct, set
\[
 (V_m,P)=
 \begin{cases}
  (\sqrt m,\sqrt L),&\delta>0,\\
  (m,1),&\delta=0.
 \end{cases}
 \qquad V=V_K .
\]
For target $0<u\le1$ and $m$ active arms the exploration budget
and the two possible batch lengths are
\begin{align}
 B&=\lceil C_0m\ell/u^2\rceil,\qquad q=B/n,\nonumber\\
 n_{\mathrm{sel}}&=B+\lceil C_0\ell/(\varepsilon u)\rceil,\qquad
 n_{\mathrm{vec}}=B+\lceil C_0\ell P V_m/(\varepsilon u)\rceil .
 \label{eq:batch-lengths}
\end{align}
Use the $n$ for the operation being performed. The number $B$ is the
\emph{expected} number of explorations in a full batch.

How accurately do these budgets estimate the active means and select a candidate?
\begin{lemma}[Batch accuracy]\label{lem:accuracy}
Conditional on any starting history, a completed selection batch
with Lemma~\ref{lem:selection} chooses an arm within $u$ of the best
active mean, except with probability $3m e^{-\ell}$. A completed
vector batch with Lemma~\ref{lem:vector} has
$\max_a|m(S_a+Z_a)/B-\mu_a|\le u/4$ with the same failure bound.
If this inequality holds, retaining every arm within $u/2$ of the
largest estimated mean preserves all active maximizers and leaves gaps
at most $u$ relative to the active maximum.
\end{lemma}
\begin{proof}
Each score has mean $B\mu_a/m$ and variance at most $B/m$. Bernstein's
inequality for bounded independent summands, with deviation $Bu/(8m)$,
bounds the simultaneous failure probability by
$2m\exp(-Bu^2/(134m))\le2m e^{-2\ell}$.
Also, since $\log(1+x)\ge x/(1+x)$,
\[
 \frac{m}{\lambda B}\le\frac mB+\frac1{n_{\mathrm{sel}}\tau}
 \le\frac{4u}{C_0\ell}.
\]
If the raw score estimates are accurate, an arm with gap greater than
$u$ has a score deficit of at least $3Bu/(4m)$. Its probability under
the selection rule is at most $\exp(-3\lambda Bu/(4m))$.
Summing this over arms adds at most $m e^{-2\ell}$.

Both vector calibrations give $b\le1+4qPV_m/(m\tau)$. The Laplace
tail bounds $\max_a|Z_a|$ by $b\ell$ except with probability
$m e^{-\ell}$. Equation \eqref{eq:batch-lengths} and
$\tau\ge\varepsilon/3$ give
$m b\ell/B\le u^2/C_0+12u/C_0\le u/8$.
Adding raw-score error proves the accuracy bound. The estimated best
is at most $u/4$ above the true best and an active maximizer's estimate
is at most $u/4$ below it. A retained arm's true deficit is at most
$u/4+u/2+u/4=u$.
\end{proof}

\paragraph{Schedule.}
Successive elimination goes back to \citet{evendar2002}. The elimination batches use the geometric scales, fresh samples and noisy comparisons of private successive elimination \citep[Algorithm~3]{sajed2019}, here combined with separate candidate selection and hidden exploration.
For $x\in(0,1]$ let $\mathcal D(x)$ be the decreasing list of
$1,1/2,1/4,\ldots$ strictly greater than $x$, followed by $x$.
Thus $\mathcal D(1)=(1)$, and consecutive entries decrease by a
factor of at most two. Use the first applicable row of the following
table. Ties among arms use a public order.
\begin{center}
\begin{tabular}{lcc}
Horizon & $z$ & $\rho$\\ \hline
$T\ge V^2/(K\varepsilon^2)$ & $\sqrt{K/T}$ & $1$\\
$T\le V/\varepsilon$ among remaining horizons & $1$ & $(K/T)^{1/3}$\\
otherwise & $V/(\varepsilon T)$ & $(KT\varepsilon^2/V^2)^{1/3}$
\end{tabular}
\end{center}
\begin{tabbing}
\quad\=\quad\=\qquad\=\kill
1.\> $I\gets[K]$, \quad $c\gets$ first arm in the public order.\\
\>\textbf{for} $u\in\mathcal D(\rho)$ \textbf{do}\\
\>\>$c\gets\mathrm{Select}(I,c,u)$.\\[2pt]
2.\> $\mathcal S\gets\mathcal D(z)$ with its first entry removed.\\
\>\textbf{for} $d\in\mathcal S$ \textbf{do}\\
\>\>$c\gets\mathrm{Select}(I,c,\rho d)$.\\
\>\>$(Y,m,B)\gets\mathrm{Vector}(I,c,d)$ on fresh users.\\
\>\>$I\gets\{a\in I:(m/B)(\max_{i\in I}Y_i-Y_a)\le d/2\}$.\\[2pt]
3.\> Play $c$ for every remaining round and return $c$.
\end{tabbing}
Here $Y_a=S_a+Z_a$ and $m,B$ are the parameters of the vector
batch. The candidate is kept even if it has left $I$. For the
gap-dependent version, in the first row of the parameter table
append $z/2,z/4,\ldots$ down to $1/T$ to $\mathcal S$ before the
loop, shortening the last reduction if necessary.
Each subroutine uses \eqref{eq:batch-lengths}, fresh flags and
allocations, and the corresponding release of Appendix~\ref{app:privacy}.
It executes the first $\min(n,\text{rounds remaining})$ plays with
the original $q$. If the batch is incomplete, end the run without
updating. At any horizon that is fixed in advance the last completed candidate, or
the initial one, can be released. All batch lengths are set before
the first reward of the batch is seen, so Appendix~\ref{app:privacy} proves
JDP for either version.

\paragraph{Accounting at a fixed scale.}
On a starting history with all earlier tests successful, a best arm
is still active. In the initial phase all active gaps are at most
one and the old candidate has gap at most $2u$. This holds at
$u=1$ and propagates by Lemma~\ref{lem:accuracy} and the scale ratio.
The conditional expected regret of a full batch, or any deterministic
prefix of it given its starting history, is at most
\[
 B+2u(n_{\mathrm{sel}}-B)
 \le C\ell\left(K/u^2+1/\varepsilon\right).
\]
In each batch the expected numbers of explorations and other plays
in a prefix are bounded by $B$ and $n-B$. For the second phase at
scale $d$, the initial gaps are at most $2d$ on $I$ and $2\rho d$
for $c$. At its first scale these follow from $d\ge1/2$ and the
preceding selection at $\rho$. The selection at $\rho d$ then gives
a candidate of gap at most $\rho d$, and the vector operation gives
surviving gaps at most $d$. These bounds give the induction at the
next scale. Writing $B_s,B_v$ for the respective budgets, the two
conditional cost bounds, each on its own good starting history, are
\begin{align*}
 2d B_s+2\rho d(n_{\mathrm{sel}}-B_s)
   &\le C\ell\left(\frac{m}{\rho^2d}+\frac1\varepsilon\right),\\
 2d B_v+\rho d(n_{\mathrm{vec}}-B_v)
   &\le C\ell\left(\frac{m}{d}+\frac{\rho P V_m}{\varepsilon}\right).
\end{align*}
Integer roundings are absorbed since $d,\rho,\varepsilon\le1$.
The probability of any failed completed batch is at most
$3KT e^{-\ell}$ by conditional union bounds over at most $T$ batches.
Rounds after the first failure cost at most $T$ in total, so their
expected cost is below one. This argument only conditions the cost
of a batch on its starting history.

\paragraph{Summing the scales.}
Write $N(x)=1+\lceil\log_2(1/x)\rceil$. The initial phase has
$N(\rho)$ scales and $\sum_{u\in\mathcal D(\rho)}u^{-2}
\le(1+4/3)\rho^{-2}$ by the geometric series and the last appended
endpoint. The second phase has $N(z)-1$ scales and
$\sum_{d\in\mathcal D(z)}1/d\le3/z$. Until its possible continuation
the total expected regret is bounded, including the cost of commitment,
by
\begin{align}
 1+C\ell\bigg[
  \frac K{\rho^2}+\frac{N(\rho)}{\varepsilon}
  +\frac K{\rho^2 z}
  +(N(z)-1)\left(\frac1\varepsilon+\frac{\rho PV}{\varepsilon}\right)
 \bigg]+T\rho z . \label{eq:summed-cost}
\end{align}
If $z=1$, the nominal second phase has no batches. On completing the
nominal schedule, the candidate has gap at most $\rho z$ on the
success event. If the run stops earlier, its prefix
cost is already included. For the long-horizon continuation, all
active arms and the candidate have gap at most $z$ on good histories
after the nominal schedule (also true at $z=1$). Its whole suffix therefore costs
at most $Tz$ up to the same failure charge.

For each parameter row, $1/T\le z\le1$ and
$(K/T)^{1/3}\le\rho\le1$. In the intermediate regime $z=V/(\varepsilon T)\ge1/T$ because $V\ge1\ge\varepsilon$.
Here $T>V/\varepsilon$ gives $z<1$ and $\rho\ge(K/T)^{1/3}$, and $T<V^2/(K\varepsilon^2)$ gives $\rho<1$.
Thus each list has at most $1+\lceil\log_2 T\rceil$ entries, and the
optional continuation adds at most $\lceil\log_2 T\rceil+1$ more.
Both scale counts are $O(\ell)$ and $P\ge1$. Hence \eqref{eq:summed-cost} is at most
\[
 C \ell^2 P\left[\frac K{\rho^2 z}+\frac1\varepsilon+
       \ind\{z<1\}\frac{\rho V}{\varepsilon}+T\rho z\right].
\]
In the long regime $K/z=Tz=\sqrt{KT}$ and
$V/\varepsilon\le\sqrt{KT}$. In the short regime $K/\rho^2=T\rho
=K^{1/3}T^{2/3}$ and $T\le V/\varepsilon$ makes this the smaller
exploration term. In the intermediate regime
\[
 \frac K{\rho^2z}=\frac{\rho V}{\varepsilon}=T\rho z
   =(KVT/\varepsilon)^{1/3},
 \qquad T>V/\varepsilon.
\]
Taking the deterministic cap $T$ gives $C\ell^2P\Phi_V(T)$, since $\ell^2P\ge1$. The pure learner has $P=1$, so its bound $C\ell^2\Phi_K(T)$ is also available under approximate privacy. Choosing between the two bounds using only $K,T,\eps,\delta$ proves Theorem~\ref{thm:main}. The regimes are listed in Table~\ref{tab:phases}.

\begin{table}[tb]
\centering
\caption{Regret scales when $\varepsilon\le V/K$. The full rate also
includes $1/\varepsilon$ and the cap $T$. For $\varepsilon>V/K$,
the statistical term dominates the exploration term throughout
$T\ge K$. Here $V=\sqrt K$ under approximate JDP and $V=K$ under
pure JDP.}\label{tab:phases}
\begin{tabular}{ll}
Horizon & Larger of the statistical and exploration terms\\ \hline
$K\le T\le V/\varepsilon$ & $K^{1/3}T^{2/3}$\\
$V/\varepsilon\le T\le V^2/(K\varepsilon^2)$ & $(KVT/\varepsilon)^{1/3}$\\
$T\ge V^2/(K\varepsilon^2)$ & $\sqrt{KT}$
\end{tabular}
\end{table}
Under pure JDP the exploration term can be of order $K/\varepsilon$ and exceed the statistical term. At $T=\kappa K/\varepsilon^2$ with fixed $\kappa$ and $\varepsilon<\kappa<1$ it is $\kappa^{1/3}K/\varepsilon$, while the statistical term is $\kappa^{1/2}K/\varepsilon$. For a small enough universal $\kappa$ the lower bound of Theorem~\ref{thm:main} is then more than twice the minimax regret without privacy, which is $O(\sqrt{KT})$ \citep[Theorem~9.1]{lattimore2020}, so the difference is itself at least a constant times $K/\varepsilon$.

\paragraph{Instance-dependent regret.}
With the continuation of the scale list the same learner satisfies
\begin{equation}
 \E\Reg(T)\le C\left[1+
 \ell\sum_{a:\Delta_a>0}\frac1{\Delta_a}
 +\frac{\ell\,P V\log(2T)}{\varepsilon}\right].
 \label{eq:gap-upper}
\end{equation}
In the approximate range $K\le T$ and $\delta\le1/(100T)$ give
$L\le C\log(16/\delta)$, so the privacy term here is
$O(\ell\sqrt{K\log(16/\delta)}\log(2T)/\varepsilon)$.
For $T<V^2/(K\varepsilon^2)$, both $K/(\rho^2z)$ and $T\rho z$
at the chosen parameters are at most $(KVT/\varepsilon)^{1/3}
\le V/\varepsilon$. Equation \eqref{eq:summed-cost} then fits inside
the privacy term of \eqref{eq:gap-upper}.

In the long regime $\rho=1$. At any good batch entrance, an active
arm $a$ gets at most $B/m\le C\ell/d^2$ expected explorations, and
can participate only while $d\ge\Delta_a/2$. This includes the
initial selection at $d=1$. There are at most two operations per
scale. The scales consist of two halving lists with at most one
additional endpoint each. In either list the sum of $d^{-2}$ over
$d\ge\Delta_a/2$ is at most $C/\Delta_a^2$, by geometric summation.
The exploration charge to $a$ is thus at most $C\ell/\Delta_a$ for
$\Delta_a>0$. Nonexploration plays cost at most
$2d(n-B)\le C\ell PV/\varepsilon$ per batch. Summing this over the
stated number of batches gives \eqref{eq:gap-upper}. Any final
commitment after target $1/T$ costs at most one. In particular the
instance-dependent claim does not require resolving a small gap by
the deterministic minimax cutoff $\sqrt{K/T}$.

\paragraph{An unknown horizon.}
Start independent runs of nominal lengths $1,2,4,\ldots$, each with
its own confidence logarithms. At each nominal horizon use whichever of the pure and approximate calibrations has the smaller proved minimax upper bound for the requested $(\varepsilon,\delta)$. For the instance-dependent guarantee one can instead keep its stated calibration throughout.
Use uniform independent plays in runs of length less than $K$.
A run starting at calendar time $2^i$ has nominal length $2^i\le T$
if reached. Its prefix is covered by the truncated analysis above.
Restart times are deterministic, all users are fresh, and the joint
interaction has the original JDP parameters by the argument of
Appendix~\ref{app:privacy}. For any evaluation horizon satisfying the theorem's
conditions the per-run $\Phi_V$ and confidence logarithms are at
most their horizon-$T$ values, and there are at most
$1+\lfloor\log_2 T\rfloor$ runs. The initial short runs have total
length below $2K$ and expected regret at most $2\sum_a\Delta_a$.
These costs fit the minimax and instance-dependent bounds, respectively.
Thus both rates hold with at most one extra logarithmic factor.

\section{Lower bounds under joint privacy}\label{app:lower}

Fix a learner and let $R$ be its worst-case expected regret. In the
regret proof $T\ge K\ge2$, $0<\varepsilon\le1$, and
$0\le\delta\le1/(100T)$. We use Bernoulli rewards, including their
deterministic endpoints. Write $N_j=\sum_{t=1}^T\ind\{a_t=j\}$.
For the standard bandit divergence decomposition see \citet{lattimore2020} and \citet[Lemma~7]{azize2022}. For the stopped event comparison see \citet[Lemma~1]{kaufmann2016}, as used by \citet{azize2026}.
For Bernoulli instances differing only in arm $j$, with its two
means in $(0,1)$, the
relative entropy of the observed history stopped at a bounded stopping
time $\sigma$ satisfies
\begin{equation}
 \KL(P_{\le\sigma}\|Q_{\le\sigma})
 \le\E_P N_j(\sigma)\,\kl(\mu_j,\mu'_j).
 \label{eq:stopped-kl}
\end{equation}
One may include the learner's independent seed. Conditional on it,
the action is determined by the past. The log likelihood up to $\sigma$
is the sum of the observed reward log ratios, with a nonzero term only
on pulls of $j$. Whether the next observation is taken is decided
before its reward is seen. Conditional expectation of each included
term gives equality for the history including the seed. Projecting away the seed gives \eqref{eq:stopped-kl} by data processing. A public recommendation formed from this
history can be included by post-processing.

\subsection{Two elementary terms}\label{sec:elementary}

Under the all-$1/2$ instance some $j$ has $\E_0 N_j\le T/K$.
Raise its mean by $x=\sqrt{K/T}/8$. For $0\le x\le1/4$,
$\kl(1/2,1/2+x)=-\frac12\log(1-4x^2)\le4x^2$.
Equation \eqref{eq:stopped-kl} gives KL at most $1/16$, hence
total variation less than $1/4$ by Pinsker's inequality.
Since $0\le N_j\le T$, its raised-instance expectation is at most
$T/K+T/4\le3T/4$. Thus $R\ge\sqrt{KT}/32$.

\citet[Appendix~U]{sarmasarkar2026} apply a two-point privacy comparison directly to the current action, using a linearized form of \citet[Lemma~6.1]{karwa2017}. We use this approach here and for the scalar contextual bound in Appendix~\ref{app:contexts}.
Next compare deterministic instances in which only arm 1, respectively
only arm 2, pays one. For every $s<t$, the marginal $a_t$ is a protected
output for user $s$. Across a change at $s$, its total variation is at
most $e^\varepsilon-1+\delta\le2\varepsilon+\delta$. Rows from $t$
onward cannot affect $a_t$, so $t-1$ hybrid steps bound its distance
between instances by $(t-1)(2\varepsilon+\delta)$. Up to
$m=\min(T,1+\lfloor1/(8\varepsilon)\rfloor)$ this is at most
$1/4+T\delta<1/2$. The sum of the two error probabilities at each of
these times is at least one minus this distance, by testing whether
$a_t=1$. Hence $R\ge m/4\ge\min(T,1/\varepsilon)/32$.

\subsection{Clipped counts and fingerprinting}
\citet[Lemma~9 of arXiv:1704.03024v1]{steinke2017} give the Bernoulli derivative identity below as a rescaling of results of \citet{steinke2015,dwork2015trace}. \citet{cai2023score} generalize such tracing arguments to statistical models with a score, starting from the likelihood score. \citet{azize2024concentrated} proposed adapting fingerprinting to bandit lower bounds under approximate DP.

Use one anchor arm of mean $1/2$ and $M=K-1$ other arms with means
$\mu_1,\ldots,\mu_M$. Define
\begin{equation}
 \begin{gathered}
 c_0=2^{-12},\qquad D=c_0\min(1,\sqrt M/(\varepsilon T)),\\
 h=(MD/T)^{1/3},\qquad k=\lfloor1/(64h^2)\rfloor .
 \end{gathered}
 \label{eq:lower-scales}
\end{equation}
Here $h\le1/16$ and $k\ge1/(128h^2)$, since $M\le T$ and the
unrounded count is at least four. If $k>T/2$, then $Th<\sqrt{T/32}$
and the statistical bound implies $R\ge c_0Th$. Suppose henceforth
that $k\le T/2$ and $R<c_0Th$. Let $G_j=\min(N_j/k,1)$.

Fix $\mu_{-j}$ in $[1/2-D,1/2]^{M-1}$. When arm $j$ is raised from $1/2$ to
$1/2+h$, the event $N_j<k$ costs at least $Th/2$ under the raised law,
since all other arms have mean at most $1/2$. Its probability there is
at most $2c_0$. Stop at the $k$th pull of $j$ or the horizon.
The event is measurable at that stop. Equation \eqref{eq:stopped-kl}
in the direction from $1/2$ to $1/2+h$ gives KL at most $4kh^2\le1/16$.
Therefore
\begin{equation}
 \Prob_{1/2,\mu_{-j}}(N_j<k)\le 2c_0+1/4,\qquad
 F_j(\tfrac12,\mu_{-j}):=\E_{1/2,\mu_{-j}}G_j\ge2/3 .
 \label{eq:upper-endpoint}
\end{equation}

Independently for each $j$ put mass $1/4$ at $1/2-D$, $1/4$ at $1/2$, and
mass $1/2$ uniformly on $[1/2-D,1/2]$. Given the means, take all reward
entries $X_{tj}=r_t(j)$ independent across rows and arms.
Each lower-endpoint pull costs $D$, and $N_j\ge kG_j$. Consequently
\[
 \sum_j\E_{\mu_{-j}}F_j(\tfrac12-D,\mu_{-j})\le\frac{4R}{Dk}
 <512c_0M=M/8,
\]
where $Th^3=MD$. Subtracting from \eqref{eq:upper-endpoint} shows
$\sum_j\E_{\mu_{-j}}[F_j(\tfrac12,\mu_{-j})-F_j(\tfrac12-D,\mu_{-j})]\ge M/2$.

Conditional on a full binary reward table, the expectation of $G_j$
over the learner's coins is a bounded function of that table.
Differentiate its finite sum against the product Bernoulli law to get
\[
 \partial_{\mu_j} F_j(\mu)=
 \E_\mu\!\left[G_j\sum_t\frac{X_{tj}-\mu_j}{\mu_j(1-\mu_j)}\right].
\]
The derivative is taken for $1/2-D<\mu_j<1/2$. Integrating it against the
uniform component, whose unconditional density there is $1/(2D)$,
gives, with $w_j=\ind\{\tfrac12-D<\mu_j<\tfrac12\}/[\mu_j(1-\mu_j)]\le5$,
\begin{equation}
 \E\sum_{t,j}w_j(X_{tj}-\mu_j)G_j\ \ge\ M/(4D).
 \label{eq:full-score}
\end{equation}
The score identity uses the distribution of the full table even
though the learner observes only one entry per row.

For each $t$ put
$G_j^{-t}=\min((N_j-\ind\{a_t=j\})/k,1)$.
On every action sequence,
\[
 \sum_t|G_j-G_j^{-t}|=(N_j/k)\ind\{N_j\le k\}\le1.
\]
Thus replacing $G_j$ by $G_j^{-t}$ in \eqref{eq:full-score} changes
the total score by at most $5M$. The vector $G^{-t}$ can be computed
from $a_{-t}$ and so satisfies the JDP comparison for row $t$.

Fix $\mu$, all rows other than $t$, and two possible rows $x,x'$. Denote
the laws of $G^{-t}$ at these rows by $P_x,P_{x'}$. For a fixed $x$ set
\[
 Z(x,g)=\sum_j w_j(x_j-\mu_j)g_j,\qquad
 Z^+=\max(Z,0),\qquad Z^-=\max(-Z,0).
\]
Both parts are at most $B_0=5M$. At every $0\le y\le B_0$ the
forward and reverse privacy inequalities applied to the indicated
events give
\begin{align*}
 P_x(Z^+(x,g)>y)&\le e^\varepsilon P_{x'}(Z^+(x,g)>y)+\delta,\\
 P_x(Z^-(x,g)>y)&\ge e^{-\varepsilon}
                         \big(P_{x'}(Z^-(x,g)>y)-\delta\big).
\end{align*}
Integrate over $y$ and subtract to obtain
\[
 \E_{P_x} Z(x,g)\le e^\varepsilon\E_{P_{x'}}Z^+(x,g)
       -e^{-\varepsilon}\E_{P_{x'}}Z^-(x,g)
       +(1+e^{-\varepsilon})B_0\delta .
\]
Now average over independent rows $x,x'$ drawn at the fixed means.
Under $P_{x'}$ the vector $g$ is independent of $x$. Conditional on
$g$, the centered coordinates in $x$ are independent with variances
at most $1/4$. Therefore $\E Z=0$ and
$\E|Z|\le(\E Z^2)^{1/2}\le(5/2)\sqrt M$ under this reference
experiment. The two mean parts equal $\E|Z|/2$. The resulting upper
bound on the actual expected score of this row is
$\sinh(\varepsilon)(5/2)\sqrt M+10M\delta
 \le5\varepsilon\sqrt M+10M\delta$.
Integrating the fixed conditioning variables and summing gives
\[
 \frac{M}{4D}\le5M+5T\varepsilon\sqrt M+10T\delta M .
\]
Divide by $\max(M,T\varepsilon\sqrt M)$. The left side is $2^{10}$
and the right side is at most $10.1$. This
contradicts $R<c_0Th$. In particular
\[
 R\ge c_0Th
 =2^{-16}\min\{M^{1/3}T^{2/3},\sqrt M(T/\varepsilon)^{1/3}\}.
\]
Since $M\ge K/2$, taking the maximum with the two elementary bounds
gives $R\ge 2^{-20}\Phi_{\sqrt K}$: the sum of the statistical term,
the capped scalar term, and the exploration minimum dominates
$\Phi_{\sqrt K}$ and is at most three times their maximum.

\subsection{Packing for pure privacy}
For classical pure-DP packing arguments see \citet{feldman2009,beimel2010,hardt2010}, as discussed by \citet{steinke2017}. Here the decoder uses only pulls outside the changed rows.

Take $\delta=0$. Replace $\sqrt M$ by $M$ in the definition of $D$ in
\eqref{eq:lower-scales}, using the same formulas for $h,k$. The reductions for
$k>T/2$ and the endpoint comparison \eqref{eq:upper-endpoint} apply
unchanged. Suppose $R<c_0Th$ in the remaining case. Draw a mask
$\sigma\in\{0,1\}^M$ of independent fair bits, giving arm $j$ mean $1/2$
if $\sigma_j=1$ and $1/2-D$ otherwise. Couple fixed-input tables across masks
by i.i.d.\ uniforms $U_1,\ldots,U_T$ and put
$X_{tj}=\ind\{U_t\le\mu_j\}$, also for the anchor. For each mask,
conditional on the past and the chosen arm its reward is a fresh
Bernoulli with the stated mean. Induction gives the same observed
history law as for independent arm coordinates, including in the
endpoint comparison.

Let $I=\{t:1/2-D<U_t\le1/2\}$. The table for $\sigma$ and that for the zero
mask agree off $I$. Decode $\widehat\sigma_j=1$ if arm $j$ is played at
least $k/2$ times \emph{outside} $I$. At an upper endpoint the
probability of fewer than $k$ pulls is at most $2c_0+1/4$.
For any fixed mask the expected number of indices in $I$ among the
first $k$ pulls of $j$ (stopped at $T$) is at most $Dk$: the event
of pulling $j$ with fewer than $k$ previous pulls is decided before
the independent $U_t$ is seen. Markov's inequality adds at most
$2D$ to the upper-endpoint error probability. Each falsely decoded
lower-endpoint arm incurs regret at least $Dk/2$. Consequently
\[
 \frac1M\E d_{\mathrm H}(\widehat\sigma,\sigma)
 \le \tfrac12(2c_0+1/4+2D)+\frac{2R}{MDk}
 < \tfrac12(2c_0+1/4+2D)+256c_0<1/5 .
\]
Markov's inequality gives probability at least $2/5$ of at most
$M/3$ errors.

Fix $U$ and $\sigma$. The decoder is now a function of $a_{-I}$, and its
success event is fixed for this $\sigma$. Change the rows in $I$ one at a
time. At each change $a_{-I}$ is a projection of the outputs protected
for that user, so pure JDP bounds success by $e^{\varepsilon |I|}$
times its probability on the zero mask. Conditional on $U$, that
reference prediction is independent of $\sigma$. Its Hamming distance
from the uniform mask is $\operatorname{Bin}(M,1/2)$, whose lower
tail at $M/3$ is at most $e^{-M/18}$ by Hoeffding. Finally
$|I|\sim\operatorname{Bin}(T,D)$, giving the upper bound
\[
 e^{-M/18}(1+D(e^\varepsilon-1))^T
 \le \exp(-M/18+2\varepsilon TD)
 \le \exp((-1/18+2c_0)M)<2/5
\]
for $M\ge32$. This contradicts the success lower bound and proves
$R\ge c_0Th$ for this choice of $D$. Here
$Th=2^{-4}\min\{M^{1/3}T^{2/3},(M^2T/\varepsilon)^{1/3}\}$.
When $M<32$, the ratio of the two choices of exploration minimum
in Theorem~\ref{thm:main} is at most $K^{1/6}\le32^{1/6}<2$, and the
fingerprinting bound already applies to pure JDP. Adding the two
elementary terms as above yields $R\ge c\Phi_K$ for all $K\ge2$.

For $T<K$, beyond the theorem's range, a uniformly chosen unique
deterministic rewarding arm gives expected regret at least $T/2$.
Indeed, up to the first hit the run follows its all-zero path, and
the probability of a hit by time $t$ is at most $t/K$ for each fixed
seed. Sum $1-t/K$ for $1\le t\le T$. The upper bound $T$ holds for
any policy. The minimax formulas in the theorem assume $\varepsilon\le1$.

\subsection{Fixed-sample identification}\label{sec:bai-lower}
Here the sample size is fixed in advance and the task is to recommend an $\alpha$-optimal arm.
\begin{theorem}[fixed-sample PAC identification]\label{thm:bai}
Let $0<\eps\le1$ and $0<\alpha,\beta<1$. There is an $(\eps,0)$-JDP learner that releases, after
$n=O(\log(K/\beta)\,[K/\alpha^2+1/(\eps\alpha)])$ people, an arm with $\mu_{\hat a}\ge\mu^*-\alpha$ with probability at least $1-\beta$. If $\beta\le1/4$ and
$\delta\le\eps/(4K)$, then every $(\eps,\delta)$-JDP learner that guarantees this accuracy with probability at least $1-\beta$ on every instance needs $n\ge c\,[K/\alpha^2+\log(K)/(\eps\alpha)]$.
\end{theorem}
For constant $0<\beta\le1/4$ and $\delta\le\eps/(4K)$, these bounds determine the sample size up to logarithms of $K$. The released arm is a private function of all rows. \citet{steinke2017} prove $\Omega(\log K)$ for selection at constant error under $(1,1/(nK))$-DP. The privacy term dominates for $\eps\ll\alpha\log(K)/K$. Under pure trace privacy the corresponding lower bound is of order $K/(\eps\alpha)$ for $\beta\le1/4$ (shown below, cf.\ \citealp[Lemma 8]{vietri2020}).

\paragraph{Uniform exploration and the upper bound in Theorem~\ref{thm:bai}.}
For $0<\alpha,b<1$, let $\tau=\tanh(\varepsilon/2)$,
$\lambda=\log(1+K\tau)$ and take
\begin{equation}
 n(\alpha,b)=\left\lceil\log(4K/b)\max\left\{
 \frac{40K}{\alpha^2},\frac{2K}{\lambda\alpha}\right\}\right\rceil .
 \label{eq:bai-size}
\end{equation}
Play independent uniform arms, sum their observed rewards by arm, and
release one arm with probabilities proportional to $\exp(\lambda S_a)$.
By Lemma~\ref{lem:selection} with $q=1$, this release jointly with every
other user's arm satisfies pure $\varepsilon$-JDP. Committing to this
arm in all further rounds and releasing it as the final policy is
post-processing. A user arriving after selection affects no output.

Each summand of $S_a$ lies in $[0,1]$, has mean $\mu_a/K$ and variance
at most $1/K$. Independence across rounds and Bernstein's inequality
with deviation $n\alpha/(4K)$ give
\begin{align*}
 \Prob\!\left(\max_a|S_a-n\mu_a/K|>n\alpha/(4K)\right)
 &\le 2K\exp\left(-\frac{n\alpha^2}{K(32+8\alpha/3)}\right)\\
 &\le 2K e^{-n\alpha^2/(35K)}\le b/2.
\end{align*}
On its complement, each arm of gap greater than $\alpha$ trails an
optimal arm in score by more than $n\alpha/(2K)$. Its selection
probability is at most $e^{-\lambda n\alpha/(2K)}$. Summing over at
most $K$ arms bounds the remaining failure probability by $b/2$.
For $0<\varepsilon\le1$, concavity of $\tanh$ on $[0,1/2]$ gives
$\tau\ge\varepsilon/3$. Integrating $(1+x)^{-1}$ gives
$\log(1+x)\ge x/(1+x)$ for $x\ge0$. Thus
$K/\lambda\le K+1/\tau\le K+3/\varepsilon$.
Substitution of $b=\beta$ proves the sample-size upper bound in
Theorem~\ref{thm:bai}.

\paragraph{Identification under trace privacy.}
The proof of Lemma~8 of \citet{vietri2020} swaps two arms when applying a comparison for a change at one arm. For the fixed-sample, $\alpha$-approximate task of Theorem~\ref{thm:bai}, we use alternatives that each change just one arm. Use a null table of
zeros and, on alternative $j$, let only arm $j$ give independent
Bernoulli rewards of mean $g=\min(2\alpha,1)>\alpha$.
For $E=\{\hat a=j\}$, change the rows in reverse chronological
order. At row $i$ the earlier rows are still zero, so $a_i$ has its
null law. If the new entry is one, the common-coins runs agree on
$E\cap\{a_i\ne j\}$. On $E\cap\{a_i=j\}$ pure trace privacy bounds
the increase by $(e^\eps-1)\Prob_0(a_i=j)$, as in
\eqref{eq:trace-group}, including the final recommendation.
Averaging over that new entry and summing yields
$1-\beta\le\Prob_j(E)\le\Prob_0(E)+g(e^\eps-1)\E_0N_j$.
Summing over $j$ gives
$n\ge[K(1-\beta)-1]/[g(e^\eps-1)]\ge K/(16\eps\alpha)$ for
$\beta\le1/4$ and $0<\eps\le1$. Conversely, uniform exploration and release of the
argmax of the scores plus independent $\Lap(1/\eps)$ noises are
pure trace-DP: given all arms, one row changes the score vector by at
most one in $\ell_1$. The preceding Bernstein bound and the Laplace
tail at $\log(4K/\beta)/\eps$ give a sufficient
$O(\log(K/\beta)[K/\alpha^2+K/(\eps\alpha)])$ users. This comparison
uses the same public recommendation and accuracy convention throughout.

\paragraph{Identification lower bounds under JDP.}
The group comparison below and in the preceding packing proof averages an exponential privacy factor over a binomial count of changed rows, as in \citet[proof of Lemma~6.1, Eqs.~(19)--(20)]{karwa2017}.
Suppose a public final arm from $n$ users is $\alpha$-optimal with
probability at least $1-\beta$ on every Bernoulli instance, where
$K\ge2$, $0<\alpha<1$ and $\beta\le1/4$. First ignore privacy. When
$\alpha\le1/8$, under the all-$1/2$ null let $q_j$ be the output
probabilities. Raising arm $j$ by $2\alpha$ makes it the unique
acceptable answer. By \eqref{eq:stopped-kl} and Pinsker,
$1-\beta-q_j\le\sqrt{8\alpha^2\,\E_0N_j}$. Averaging and using
concavity of the square root gives
$1/4\le1-\beta-1/K\le\sqrt{8\alpha^2 n/K}$.
For all $\alpha<1$, compare the $K$ deterministic single-rewarding-arm
instances with the zero table. For a fixed random seed, success is
possible only for arms tried on the zero path or for the one final
guess on that path. Thus $K(1-\beta)\le n+1$ and $n\ge K/4$.
Together these arguments yield $n\ge K/(256\alpha^2)$ over the
whole range.

The final arm by itself is ordinary row-level DP by projection of
JDP. Let $0<\varepsilon\le1$, $s=\delta/(e^\varepsilon-1)$ and
$g=\min(2\alpha,1)$. Against an all-zero reference use an alternative
where only arm $j$ can pay one, independently with probability $g$
in each row. Choose a $j$ of reference output probability at most
$1/K$. Since $g>\alpha$, the alternative must output $j$ with
probability at least $1-\beta$. Conditional on the alternative table,
$m$ rows differ. Iterating the one-row inequality for the final arm
gives the upper bound $e^{m\varepsilon}/K+s(e^{m\varepsilon}-1)$.
Averaging over $m\sim\operatorname{Bin}(n,g)$ yields
\begin{equation}
 n\ \ge\
 \frac{\log((1-\beta+s)/(1/K+s))}
      {\log(1+g(e^\varepsilon-1))}.
 \label{eq:bai-group}
\end{equation}
If $\delta\le\varepsilon/(4K)$ then $s\le1/(4K)$ and the ratio
inside the numerator's logarithm is at least $3K/5\ge K^{1/4}$
for $K\ge2$. The denominator is at most $4\alpha\varepsilon$.
Combining the two lower bounds, for instance,
\[
 n\ge\frac1{512}\left(\frac{K}{\alpha^2}
                     +\frac{\log K}{\varepsilon\alpha}\right).
\]
This proves Theorem~\ref{thm:bai} with $\delta=0$ included. Also
$\delta\le1/(256n^2)$ implies the displayed small-$\delta$ condition
for a successful learner: the zero table and a least likely arm's
deterministic alternative differ in at most $n$ rows and have final
selection probabilities differing by at least $1/4$. The
total-variation hybrid gives $n(2\varepsilon+\delta)\ge1/4$, hence
$\varepsilon\ge1/(10n)$, and $K\le4n$ as above.

For the confidence dependence at $\alpha\le1/8$, give reference arm 1
mean $2\alpha$ and the rest zero. Some $j\ne1$ is selected there with
probability at most $\beta/(K-1)$. Raise this $j$ to $4\alpha$, adding
its successes independently of the entire reference table. Conditional
group comparison and independence of the binomial row count from the
reference table give \eqref{eq:bai-group} with $1/K$ replaced by
$\beta/(K-1)$ and $g$ by $4\alpha$. In particular the pure lower
bound is $\log((1-\beta)(K-1)/\beta)/\log(1+4\alpha(e^\varepsilon-1))$. For $0<\varepsilon\le1$ and $\beta\le1/4$ this is at least $\log(1/\beta)/(9\alpha\varepsilon)$.

For general $\delta>0$ the bound \eqref{eq:bai-group} retains its
$\delta$ dependence. For example, give all $n$ users independent uniform arms. Independently choose a uniform subset of $b_0=\lceil40K\log(4K/\beta)/\alpha^2\rceil$ users and return the arm with the largest reward sum on that subset. The Bernstein bound used for \eqref{eq:bai-size} makes the
maximizer $\alpha$-optimal. Coupling neighboring tables by the same
coins makes all protected outputs equal unless the changed user is in
the subset. Thus $n\ge b_0/\delta$ suffices for $(0,\delta)$-JDP.

\section{The sharp constant on a fixed instance}\label{app:asymptotic}

We prove Theorem~\ref{thm:asymptotic}. The rows are i.i.d.\ with law $\nu$ on $[0,1]^K$.
Only one entry of each row is observed, so the entries of a row may be dependent.
The cost of a set of rounds is its expected sum of gaps. Thus the cost through $T$
is the pseudo-regret $\E\Reg(T)=\sum_a\Delta_a\E N_a(T)$. If all arms are optimal
this cost is zero for every rule. For the rest of the regret proof assume
there is a positive gap and let $\Delta_{\min}$ be the smallest one. The learner uses no gap or other
instance parameter. All logarithms are natural unless a base is indicated.

\paragraph{Overview of the learners.} Each block has a designated arm $a$ and an incumbent $b$. A private coin gives each person $a$ with probability $q$ and $b$ otherwise. Only designated pulls enter the noisy sum. Preliminary blocks double in length at the same expected number of explorations per arm. Their estimates give a set of possible best arms, an incumbent in the set and a target mean $z$. The learner checks those arms on fresh people. In the known-horizon learner of Theorem~\ref{thm:asymptotic}(a), each remaining arm is a challenger. Estimate the mean of $\log f_{h,z}(X)$ on a grid, where $f_{h,z}(x)=1-h+h(1-x)/(1-z)$. Test the score with the largest estimate on fresh people with $q=(\log T)^{-3}$. If $\mu_a\ge z$, then $\E f_{h,z}(X)\le1$. For large $T$ this challenger's noisy sum passes the threshold $\log T+\log 2$ with probability at most $1/T$. The bound for a wrong recommendation by the whole routine is $K/T$ on each fixed instance for sufficiently large $T$. On accurate estimates the incumbent is optimal. For $\mu^*<1$, the chosen score has mean at least $K_{\inf}(P_a,\mu^*)-o(1)$, so about $\log T/K_{\inf}(P_a,\mu^*)$ explorations suffice. Keep the incumbent if all checks pass. Otherwise sample every arm afresh and keep the one with the largest private mean. The horizon-free learner repeats the routine and resamples unless all recommendations in a growing window agree on an arm (Appendix~\ref{sec:fixed-anytime}).

\subsection{A private block}
The calibration below inverts the Poisson subsampling formula against a null contribution. \citet[Theorem~8]{balle2018} credit the tight DP formula to \citet{li2012}.

Choose a designated arm $a$, an incumbent $b$, a length $m$, a probability
$q\in(0,1]$ and a score $u$ with $|u|\le B$, $B>0$. Each person $s$ in
the block draws a fresh coin $C_s\sim\mathrm{Bernoulli}(q)$. Play $a$ on
heads and $b$ on tails. At the end release
\begin{equation}\label{eq:fixed-block}
 Y=\sum_{s:C_s=1}u(r_s(a))+\Lap\bigl(B/\lambda(q)\bigr),
 \qquad \lambda(q)=\log\bigl(1+(e^{\eps/2}-1)/q\bigr).
\end{equation}
All noise variables are independent, and $\Lap(d)$ has scale $d$.
Discard the incumbent rewards on tails, even when $a=b$. After the release
discard the individual observations and all the block's allocation coins.
Later blocks use only earlier releases and fresh randomness. We also use
blocks that play one arm throughout and release its reward sum plus
$\Lap(1/\eps)$. These sums have sensitivity one.

For privacy, fix two arbitrary input tables $r,r'$ differing in row $t$.
The preceding history $H$ fixes the parameters of the block containing $t$.
Condition also on the allocation coins $c$ of all its other people. Their
actions and contributions are then fixed. Let $p_0$ be the density of $Y$
with the contribution of $t$ set to zero. With $v=u(r_t(a))$, the density
$p_{r_t}(y\mid H,c)$ is $(1-q)p_0(y)+qp_0(y-v)$. Its ratio to $p_0(y)$ is
between $1-q+qe^{-\lambda(q)}$ and $1-q+qe^{\lambda(q)}=e^{\eps/2}$.
The product of the two endpoints is at least one. Thus the ratio between
the densities for any two rows is at most $e^\eps$.

The law $\rho$ of $H$ and the conditional law $\sigma_H$ of $c$ are common
to both tables. The block containing $t$ is chosen before using its row.
Write $O_t=(a_{-t},\hat a)$. Given $H,c,y$, let $G_E(H,c,y)$ be the
probability that $O_t\in E$, integrating over the future.
This kernel is common to both tables because only $y$ is carried forward
from the block. Including the other actions already fixed by $H,c$ gives
\[
 \begin{aligned}
 \Prob_r(O_t\in E)
 &=\iiint G_E(H,c,y)\,p_{r_t}(y\mid H,c)\,dy\,\sigma_H(dc)\,\rho(dH)\\
 &\le e^\eps\Prob_{r'}(O_t\in E).
 \end{aligned}
\]
The same integral applies to a deterministic block by its sensitivity bound.
In rounds that only play a recommended arm the row is unused. A final
recommendation or a decision to stop or change blocks can use any completed
releases. This proves pure JDP for the whole interaction.

\paragraph{Why the exact exploration count stays hidden.}
When $a\ne b$, the other people know their own coins from their arms.
Subtracting their heads from the exact count would reveal $C_t$.
For example, take $u(x)=x$ and $B=1$. Given $C_t=1$, changing $0$ to $1$
gives a likelihood ratio $e^{\lambda(q)}$ on a Laplace tail. This exceeds
$e^\eps$ for small $q$. The count alone can be independent of the rows.

\subsection{A recommendation from fresh blocks}\label{sec:fixed-routine}

The routine takes $K,\eps$ and a number $w\ge4$. It returns an arm or an
inconclusive result. We analyze it for $\eps\ge1/w$. Put
\[
 n=\lceil\sqrt w\rceil,\quad \eta=w^{-1/16},\quad
 g=\max\{4,\lceil\log w\rceil\},\quad
 m_0=\lceil w^2\rceil,\quad M=\lceil w^3\rceil .
\]
Break ties by the smallest index. A probability called superpolynomially
small below is $O_{\nu,d}(w^{-d})$ for every $d>0$, uniformly over
$1/w\le\eps\le1$.

\begin{figure}[!htb]
\centering
\fbox{\begin{minipage}{0.94\linewidth}
\small\textbf{Fixed-instance learner.} Use fresh blocks in increasing arm and grid order.
\begin{enumerate}[leftmargin=*,itemsep=1pt,topsep=3pt]
\item Start with incumbent 1. At $m=n,2n,\ldots$, estimate all arms by \eqref{eq:fixed-block} with $q=n/m$ and $u(x)=x$. Scale by $1/n$ and clip to $[0,1]$. Set the incumbent to an estimated maximizer after each stage. Stop doubling at $m\ge w^2$.
\item Keep arms $H$ within $\eta$ of the largest estimate. Set $b=\min H$ and clip the largest estimate to $[1/g,1-1/g]$ to obtain $z$.
\item Validate by \eqref{eq:fixed-validate} with $M$ pulls per arm in $H$. Every deterministic block of $m'$ pulls reports $(\sum X+\Lap(1/\eps))/m'$.
\item For each challenger $a\notin H$, estimate all grid scores $\log f_{h,z}$ by \eqref{eq:fixed-block} with $m=m_0$, $q=n/m_0$, $B=\log g$. Divide by $n$ and keep the largest estimate $\widehat d_a$ and its grid point.
\item After all estimates, require $\widehat d_a>2\eta$ for all challengers. Test each chosen score with $L_a$ and $q$ from \eqref{eq:fixed-test-size}. Require $Y\ge w+\log2$. Any failed check returns inconclusive. Otherwise return $b$.
\item With known $T$, use $w=\log T$. If inconclusive, take $M$ fresh pulls per arm and keep the largest private mean.
\item Without $T$, use $w_j=2j+\sqrt j$. If answers $\lceil\sqrt j\rceil$ through $j$ agree on an arm, keep it. Otherwise use $\lceil j^6\rceil$ fresh pulls per arm and the largest private mean. See Appendices~\ref{sec:fixed-known} and~\ref{sec:fixed-anytime} for the horizon checks.
\end{enumerate}
\end{minipage}}
\end{figure}

\paragraph{Preliminary stages.}
Start with incumbent 1. At each length $m=n,2n,4n,\ldots$, use one block
per arm with $q=n/m$ and $u(x)=x$, $B=1$. Keep the incumbent fixed within
the stage. Divide each release by $n$, clip to $[0,1]$, and make an
empirical maximizer the next incumbent. Stop after the first $m\ge w^2$
and write $\widehat\mu_a$ for the last estimates.

For an estimate $\widehat\mu_{a,m}$ at any stage, conditional on the
history at its entrance and for $0<x\le1$,
\begin{equation}\label{eq:fixed-pilot}
 \Prob\bigl(|\widehat\mu_{a,m}-\mu_a|>x\mid\text{history}\bigr)
 \le 2e^{-c n x^2}+e^{-c x\min(n,\eps m)} .
\end{equation}
The raw sum has mean $n\mu_a$, variance at most $n$, and independent
summands in $[0,1]$. Apply Bernstein's inequality at $nx/2$ and the
Laplace tail at the same threshold. Here
$\lambda(q)\ge\log(1+\eps/(2q))\ge c\min(1,\eps/q)$.

There are $1+\lceil\log_2(w^2/n)\rceil$ stages. The first, with fixed
incumbent 1, costs at most $Kn$. At each later stage the designated pulls
cost at most $Kn$ in expectation. Set $x=\Delta_{\min}/3$. By
\eqref{eq:fixed-pilot} the probability that the stage of length $m$
chooses a suboptimal incumbent is at most
\[
 K\bigl(2e^{-cnx^2}+e^{-cx n}+e^{-cx\eps m}\bigr).
\]
Indeed, errors at most $x$ leave every suboptimal arm below a best arm.
The next stage uses $2Km$ people. Summing the first two error terms
against these lengths costs $O_\nu(w^2e^{-c_\nu n})$. For the last one,
the dyadic intervals $[m/2,m]$ give
$\sum_m m e^{-u m}\le 2\int_0^\infty e^{-u s}\,ds=2/u$ for $u>0$.
The preliminary cost is therefore
\begin{equation}\label{eq:fixed-preliminary-cost}
 O_\nu\bigl(n\log w+w^2e^{-c_\nu n}+1/\eps\bigr)
 =O_\nu\bigl(\sqrt w\log w+1/\eps\bigr).
\end{equation}
At the last stage $\eps m\ge w$. Taking $x=\eta/4$ in
\eqref{eq:fixed-pilot} gives errors at most $\eta/4$ on all arms except
with probability $O_K(e^{-c w^{3/8}})$.

\paragraph{Check the possible best arms.}
Let $H=\{a:\widehat\mu_a\ge\max_j\widehat\mu_j-\eta\}$, $b=\min H$,
and clip $\max_j\widehat\mu_j$ to $[1/g,1-1/g]$ to obtain $z$.
For each $a\in H$ take $M$ fresh deterministic pulls and divide the
private reward sum by $M$, obtaining $\widetilde\mu_a$. Require
\begin{equation}\label{eq:fixed-validate}
 \widetilde\mu_b\ge z-\eta,\qquad
 \max_{a\in H}\widetilde\mu_a\le\widetilde\mu_b+\eta .
\end{equation}
Any failed requirement gives an inconclusive result. Conditional on any
preliminary estimates, Hoeffding's inequality and the Laplace tail bound
the chance of any validation error greater than $\eta/4$ by
$K(2e^{-cM\eta^2}+e^{-c\eps M\eta})\le e^{-2w}$ for large $w$.
On accurate preliminary estimates and for $2\eta<\Delta_{\min}$,
$H$ consists of all optimal arms. Since $\mu^*>0$ when there is a
positive gap, eventually $z\le\mu^*+\eta/4$. Accurate validation
then passes both checks. These $M|H|$ pulls cost zero on the accurate
preliminary event, and at most $KM$ on its complement.

\paragraph{Choose the score and run the test.}
DMED and IMED compare arms with an estimated best mean through empirical divergence \citep{honda2010,honda2015}. Here we choose $z$ before validating the arms in $H$. After validation we select the challenger scores, then test them on fresh private blocks.
For $a\notin H$ and $h$ in the grid $\mathcal H_g=\{0,1/g,\ldots,(g-1)/g\}$ use
\begin{equation}\label{eq:fixed-score}
 f_{h,z}(x)=1-h+h\,\frac{1-x}{1-z}.
\end{equation}
Here $1/g\le f_{h,z}\le g$. Estimate each $\E_{P_a}\log f_{h,z}(X)$ with
a fresh block of length $m_0$, incumbent $b$, $q=n/m_0$, score
$u=\log f_{h,z}$ and $B=\log g$. Divide the release by $n$. Take the
largest estimate $\widehat d_a$ and its grid point $h_a$, using the
smaller $h$ in a tie. Make all these estimates before testing. If any
$\widehat d_a\le2\eta$, return inconclusive. Otherwise put
\begin{equation}\label{eq:fixed-test-size}
 s_a=\frac{w+w^{3/4}}{\widehat d_a-\eta},\qquad q=w^{-3},
 \qquad L_a=\lceil s_a/q\rceil .
\end{equation}
Use a fresh block of length $L_a$ with the same two arms, score
$\log f_{h_a,z}$ and bound $B$. Require its release to be at least
$w+\log 2$. Return $b$ if every challenger passes.

Conditional on the earlier releases, each score estimate before the test
has raw variance at most $nB^2$ before division by $n$. Bernstein's
inequality and the Laplace tail give error at most $\eta/4$ except with
probability at most
\[
 2\exp(-c n\eta^2/B^2)+\exp\bigl(-c n\eta\,\lambda(n/m_0)/B\bigr).
\]
Here $\lambda(n/m_0)\ge c$ eventually and $n\eta^2\ge w^{3/8}$.
There are at most $Kg$ estimates. Let $G_w$ be the event that all
preliminary estimates at the last stage, all validation means and all
score estimates used are accurate to $\eta/4$. Its complement is
superpolynomially small. The score estimates use at most $Kgn=o(w)$
designated pulls in expectation. Their incumbent can cost regret only
when the preliminary estimates were inaccurate.

\paragraph{A wrong recommendation.}
Fix all releases before a challenger's test, including its choice of
$h_a,z,L_a$. If $\mu_a\ge z$, then
$\E_{P_a} f_{h_a,z}=1+h_a(z-\mu_a)/(1-z)\le1$.
The noise scale $\beta=B/\lambda(w^{-3})$ is at most
$\log g/\log(1+w^2/2)\le1/2$ for large $w$. The fresh test release satisfies
\[
 \E[e^Y\mid\text{history}]
 =\frac{(1-q+q\,\E_{P_a} f_{h_a,z})^{L_a}}{1-\beta^2}
 \le \frac43 .
\]
Markov's inequality gives a pass probability at most $e^{-w}$ for
\emph{every} such history. There are at most $K-1$ challengers.
If validation is accurate and passes, \eqref{eq:fixed-validate} implies
$\max_{a\in H}\mu_a\le\mu_b+3\eta/2$ and $z\le\mu_b+5\eta/4$.
If every passing challenger has mean below $z$, a returned $b$ must
therefore be optimal once $3\eta<\Delta_{\min}$. In particular, uniformly
over $1/w\le\eps\le1$,
\begin{equation}\label{eq:fixed-wrong}
 \Prob_\nu(\text{return a suboptimal arm})
 \le (K-1)e^{-w}+e^{-2w}\le K e^{-w}
 \qquad\text{for } w\ge w_0(\nu).
\end{equation}
For fixed $K$ only the starting value $w_0(\nu)$ depends on the instance.

\subsection{The cost on the true instance}

\paragraph{The best expected score.}
For $\E_P X<z<1$, let $D(P,z)=\sup_{0\le h<1}\E_P\log f_{h,z}(X)$.
The dual form $D(P,z)=K_{\inf}(P,z)$ is due to \citet[Theorem~8]{honda2010} and \citet[Theorem~2]{honda2015}. We give the argument for the strict mean constraint used here. Write $f_\lambda=1+\lambda(z-X)$
with $\lambda=h/(1-z)$, and put $F(\lambda)=\E_P\log f_\lambda$.
For any law $Q$ of mean at least $z$, $\E_Q f_\lambda\le1$.
The entropy inequality gives
$\KL(P\|Q)\ge\E_P\log f_\lambda-\log\E_Q f_\lambda\ge F(\lambda)$.
Also $F'(0)=z-\E_P X>0$, and $F$ is concave and bounded above.

If the supremum is attained in the interior, $F'(\lambda)=0$ and
$\E_P(1/f_\lambda)=1-\lambda F'(\lambda)=1$.
The law $dQ=dP/f_\lambda$ has mean $z$ because
$\E_P[(z-X)/f_\lambda]=0$, and $\KL(P\|Q)=F(\lambda)$.
Otherwise $F'(\lambda)\ge0$ throughout the interior and the supremum
is the limit as $\lambda\uparrow1/(1-z)$. In this case $P(\{1\})=0$.
Indeed, an atom at 1 would send $F$ to $-\infty$ while the positive
part of the integrand stays bounded. Put $f_*=(1-X)/(1-z)$. Fatou's
lemma and $\E_P(1/f_\lambda)=1-\lambda F'(\lambda)\le1$ give
$m_*=\E_P(1/f_*)\le1$. Add mass $1-m_*$ at 1 to $dP/f_*$. The resulting
law $Q$ has $\E_Q(1-X)=1-z$, hence mean $z$. On $\{X<z\}$ the log
scores increase to $\log f_*$. On $\{X>z\}$ fix one interior $\lambda_0$.
The integrable $\log f_{\lambda_0}$ minus $\log f_\lambda$ increases
to $\log f_{\lambda_0}-\log f_*$ as $\lambda$ approaches the endpoint.
Here $-\log f_*\le1/f_*$ on this set. Monotone convergence on both
sets gives $\KL(P\|Q)=\E_P\log f_*=\lim_\lambda F(\lambda)$.
In either case $Q_t=(1-t)Q+t\delta_1$ has mean strictly above $z$ for
$0<t<1$, and $\KL(P\|Q_t)\le\KL(P\|Q)-\log(1-t)$.
Taking $t\downarrow0$ proves equality.

For $P=\mathrm{Bernoulli}(p)$ and $p<z<1$, concavity gives the
maximizing $h=1-p/z$ (a limit as $h\uparrow1$ if $p=0$). The two
values of $f_{h,z}$ at 1 and 0 are $p/z$ and $(1-p)/(1-z)$.
Their expected logarithm is $\kl(p,z)$, with the usual convention
$0\log0=0$.

\paragraph{Accuracy of the selected score.}
First let $\mu^*<1$. For $w$ large enough, all outcomes in $G_w$ have
$|z-\mu^*|\le\eta/4$ because the clipping interval then contains
$[\mu^*-\eta/4,\mu^*+\eta/4]$. Write $D_a=D(P_a,\mu^*)>0$ for a
suboptimal arm. On $G_w$ there is a deterministic bound
$\widehat d_a\ge D_a-\delta_w$ with $\delta_w\to0$. Indeed, one can take
\[
 \delta_w=\frac{\eta}{4}+\max_{a:\Delta_a>0}\
 \sup_{|y-\mu^*|\le\eta/4}
 \left[D_a-\max_{h\in\mathcal H_g}\E_{P_a}\log f_{h,y}(X)\right]_+ .
\]
For each fixed $h<1$, take grid points tending to $h$. Their log
scores converge uniformly in $x\in[0,1]$ and $|y-\mu^*|\le\eta/4$
to $\log f_{h,\mu^*}(x)$, since $1-h>0$ and $\mu^*<1$. Taking $h$
arbitrarily close in value to the supremum proves the assertion for
each of the finitely many arms. Thus the guard $\widehat d_a>2\eta$
passes on $G_w$ for large $w$. Set $s_a=0$ when no test is planned.
From \eqref{eq:fixed-test-size},
\begin{equation}\label{eq:fixed-estimated-cost}
 \E[s_a\ind_{G_w}]\le\frac{w+w^{3/4}}{D_a-\delta_w-\eta},
 \qquad
 \E[s_a\ind_{G_w^c}]\le 2w^{17/16}\Prob(G_w^c)=o(1).
\end{equation}

If $\mu^*=1$, accurate preliminary estimates give
$z=1-1/g$ since $\eta/4<1/g$ eventually. Validation still passes on
$G_w$. For every suboptimal arm choose $d\in(0,1]$ such that
$p=P_a(X\le1-d)>0$. Take the grid point $h=\lfloor g/2\rfloor/g$.
Since $h\le1/2$, its log score is at least $-\log 2$ everywhere. On
$\{X\le1-d\}$ we have $f_{h,z}(X)\ge 1/2+(g-1)d/2\ge dg/2$. Hence
\[
 \E_{P_a}\log f_{h,z}(X)\ge p\log(dg/2)-\log 2 .
\]
On $G_w$, $\widehat d_a\ge p\log g-O_\nu(1)$. The guard passes and
$s_a=O_\nu(w/\log\log w)=o(w)$. The second bound of
\eqref{eq:fixed-estimated-cost} still holds. The alternative set in
$K_{\inf}(P_a,1)$ is empty, so these arms contribute zero to $C(\nu)$.

\paragraph{Power and cost.}
For both cases, on $G_w$ the chosen score has mean at least
$\widehat d_a-\eta/4$. Conditional on the history at the test entrance,
the raw sum has mean at least $s_a(\widehat d_a-\eta/4)\ge w+w^{3/4}$.
It has variance at most $(s_a+1)B^2\le (2w^{17/16}+1)B^2$, since
$s_a\le L_aq\le s_a+1$. Bernstein's inequality at deviation
$w^{3/4}/2$ gives probability at most $\exp(-c w^{7/16}/B^2)$.
The probability that the added noise is below $-w^{3/4}/4$ is at most
$\exp(-c w^{3/4})$ since $\beta\le1/2$. Outside these events the
release exceeds $w+\log 2$ for large $w$. Together with the validation
check and $\Prob(G_w^c)$, this proves that the routine returns the
smallest optimal arm except with superpolynomially small probability.

Regardless of the estimates, a deterministic upper bound on the number of
people in the routine is
\[
 U_K(w)=K\bigl(4m_0+M+gm_0+\lceil 2w^{17/16}w^3\rceil\bigr)=O_K(w^5).
\]
The preliminary lengths sum to less than $4m_0$ per arm and the last
term bounds each test length on every outcome that passes the guard.
On $G_w$, waiting on $b$ during score estimation and testing costs zero.
Conditional on reaching the test of arm $a$ with its chosen parameters,
the expected number of designated pulls is $L_aq\le s_a+1$.
The event $G_w$ is determined before the tests. Thus the expected
routine cost $R_{\mathrm{routine}}(w,\eps)$ is at most the preliminary cost
\eqref{eq:fixed-preliminary-cost}, plus
\[
 Kgn+U_K(w)\Prob(G_w^c)
       +\sum_{a:\Delta_a>0}\Delta_a\bigl(\E[s_a\ind_{G_w}]+1\bigr).
\]
The first two terms here are $o(w)$. By \eqref{eq:fixed-estimated-cost}
and the case $\mu^*=1$,
\begin{equation}\label{eq:fixed-routine-regret}
 \limsup_{w\to\infty}\frac{R_{\mathrm{routine}}(w,\eps)}{w}\le C(\nu)
 \qquad\text{whenever }\eps w\to\infty .
\end{equation}

\subsection{A known horizon and the statistical lower bound}\label{sec:fixed-known}

For part (a), set $w=\log T$ and $\eps=\eps_T$. If $w<4$ play arm 1
throughout. For $w\ge4$ do the same if $\eps<1/w$ or $U_K(w)+KM>T$.
For the remaining horizons, run the
routine. If it returns an arm, keep it. If it returns inconclusive,
take $M$ fresh deterministic pulls per arm, add independent $\Lap(1/\eps)$ noise to each reward sum, divide by $M$
and keep their maximizer. All exploitation rewards are discarded.
Under $\eps_T\log T\to\infty$ the routine and these further pulls fit
eventually, since $U_K(w)+KM=o(e^w)$.

Entering the fallback has superpolynomially small probability, so its
sampling costs $o(1)$ in expectation. Conditional on entry, the fallback
uses fresh rows. At error threshold $\Delta_{\min}/3$, Hoeffding's
inequality and the Laplace tail bound its probability of picking a worse
arm by $O_\nu(e^{-c_\nu M}+e^{-c_\nu\eps M})=O_\nu(e^{-2w})$.
Only a wrong commitment can cost $T$. By \eqref{eq:fixed-wrong} and the
fallback bound its expected cost is $O_\nu(Te^{-w})=O_\nu(1)$.
Equation \eqref{eq:fixed-routine-regret} now gives \eqref{eq:fixed-rate}.

For optimality, call a learner consistent if its pseudo-regret is
$o(T^\gamma)$ on every fixed instance for every $\gamma>0$. The upper
bound just proved implies consistency. Suppose $\mu^*<1$ and change
one suboptimal arm $a$ to a law $Q$ with mean above $\mu^*$. We may
use product laws for the rows of both instances because each fresh row is
observed in only one coordinate. By the chain rule the relative entropy
of the interaction, including the independent random seed and the
observed rewards, is $\E_\nu N_a(T)\KL(P_a\|Q)$. For
$E=\{N_a(T)<T/2\}$, consistency gives $\Prob_\nu(E)\to1$. Under the
changed instance $\nu'$ arm $a$ is uniquely best, so
$\Prob_{\nu'}(E)=o(T^{-1+\gamma})$ by Markov's inequality.
Apply data processing to $E$ and use
$\kl(u,v)\ge u\log(1/v)-\log2$. For each $Q$ of finite divergence,
letting $\gamma\downarrow0$ gives
\[
 \liminf_{T\to\infty}\frac{\E_\nu N_a(T)}{\log T}
 \ge \frac{1}{\KL(P_a\|Q)} .
\]
Take the supremum over $Q$, multiply by $\Delta_a$ and sum over
suboptimal arms. This proves the lower bound $C(\nu)$ on the liminf.
For consistency just on Bernoulli instances take Bernoulli alternatives
with means decreasing to $\mu^*$. This gives the same bound with
denominators $\kl(\mu_a,\mu^*)$. When $\mu^*=1$ the zero lower bound
follows from nonnegative gaps, and $\kl(p,1)=\infty$ for $p<1$.

\subsection{Necessity of the privacy condition}

For part (b), take $0<v<1/2$. In instance 1 only arm 1 has Bernoulli
mean $1-v$. In instance 2 only arm 2 does. Every other arm in each
instance has mean $v$. Put $\Delta=1-2v$ and let $R_T^{(1)},R_T^{(2)}$
be the two pseudo-regrets. The action $a_s$ is visible under the JDP
guarantee for every person before $s$. Replacing the first $s-1$ rows
one at a time changes the probability of any value of $a_s$ by a factor
of at most $e^{(s-1)\eps_T}$. By causality the other rows do not affect
this probability. Averaging the inequality over a pair of tables from
the two instances gives
$\Prob_2(a_s=1)\ge e^{-(s-1)\eps_T}p_s$, where $p_s=\Prob_1(a_s=1)$.
Consequently for every $T$,
\begin{equation}\label{eq:fixed-pair}
 \begin{aligned}
 R_T^{(1)}+R_T^{(2)}
 &\ge\Delta\sum_{s=1}^T(1-p_s+e^{-(s-1)\eps_T}p_s)
 \ge\Delta\sum_{s=1}^T e^{-(s-1)\eps_T}\\
 &\ge (1-e^{-1})\Delta\min\{T,1/\eps_T\}.
 \end{aligned}
\end{equation}
The sum dominates $\int_0^T e^{-\eps_T x}\,dx=(1-e^{-\eps_T T})/\eps_T$,
and $1-e^{-u}\ge(1-e^{-1})\min\{u,1\}$ for $u\ge0$. If
$\eps_T\log T$ fails to diverge, it is at most some $A\ge1$ along an
infinite subsequence. There the liminf of the sum of regrets divided by
$\log T$ is at least $(1-e^{-1})\Delta/A$. The sum of the two proposed
constants is $2(K-1)\Delta/\kl(v,1-v)$. Since $\kl(v,1-v)\to\infty$
as $v\downarrow0$, choose one fixed $v$ making this sum smaller than
$(1-e^{-1})\Delta/A$. At least one of these two instances violates
\eqref{eq:fixed-rate}.

\subsection{One learner at all horizons}\label{sec:fixed-anytime}

For part (c), fix $\eps\in(0,1]$. Use deterministic epoch ends
$T_0=0$, $T_j=\lceil e^{j^2}\rceil$ for $j\ge1$. At the start of
epoch $j$ run the routine with $w_j=2j+\sqrt j$, using only fresh
rows and coins. Let $A_j$ be its answer, possibly inconclusive, and
put $m_j=\lceil\sqrt j\rceil$. If $A_{m_j},\ldots,A_j$ all name the
same arm, play it to the end of the epoch. Otherwise run the fallback
with $\lceil j^6\rceil$ new people per arm and keep its choice for the
rest of the epoch. If $w_j<4$, $\eps<1/w_j$ or the epoch cannot fit
$U_K(w_j)+K\lceil j^6\rceil$ people, set $A_j$ to inconclusive and
play arm 1 for that epoch. This affects only finitely many epochs.
The $A_i$ are independent since each routine starts at a deterministic
time and ignores earlier epochs. Using their released answers again
preserves the block privacy proof. Each finite prefix has the same
guarantee by projection, with an optional recommendation based on its
completed releases.

With $\eps$ fixed take $i_0(\nu)$ large enough that no epoch
$i\ge i_0(\nu)$ is skipped and $w_i\ge w_0(\nu)$ in \eqref{eq:fixed-wrong}.
For $m_j\ge i_0(\nu)$, agreement on a suboptimal arm requires an error
by every routine in the window. For all sufficiently large $j$, independence gives
\begin{equation}\label{eq:fixed-window}
 \Prob_\nu(\text{agreement on a suboptimal arm in epoch }j)
 \le \prod_{i=m_j}^j (K e^{-w_i})\le e^{-j^2-j}.
\end{equation}
Indeed, $\sum_{i=m_j}^j 2i=j(j+1)-(m_j-1)m_j=j^2+O(\sqrt j)$.
Summing $\sqrt i$ by integration and removing $i<m_j$ gives
\[
 \sum_{i=\lceil\sqrt j\rceil}^j(2i+\sqrt i)
 =j^2+\tfrac23 j^{3/2}+O(j^{3/4}).
\]
The surplus over $j^2$ exceeds $j\log K+j$ eventually. The expected
cost of wrong agreement is summable since an epoch lasts at most
$e^{j^2}+1$ rounds.

If every routine in the window returns the smallest optimal arm,
there is no fallback. The probability of any other answer in the window
is $O_{\nu,d}(j^{1-d/2})$ for every $d>0$, since there are at most
$j$ answers and $w_i\ge2\sqrt j$. Multiplication by $K\lceil j^6\rceil$
still gives a summable bound on fallback sampling cost for large $d$.
Conditional on entering, its error probability is
$O_{\nu,\eps}(e^{-c_{\nu,\eps}j^6})$ by the same private-mean bound
as in part (a). Its expected exploitation cost is summable too.

For $T_{j-1}<T\le T_j$, nonnegative gaps bound a partial routine's cost
by the full routine's cost. We have $\log T\ge(j-1)^2$ for $j\ge2$ and
$\sum_{i\le j}w_i=j^2+O(j^{3/2})$. By \eqref{eq:fixed-routine-regret}
the total routine cost through epoch $j$ is at most
$C(\nu)\sum_{i\le j}w_i+o(j^2)$. Adding the bounded expected cost of
the skipped epochs, fallbacks and wrong agreements proves
\eqref{eq:fixed-rate} along all horizons.

\section{A finite-horizon comparison under trace privacy}\label{app:trace}

In Theorem~\ref{thm:trace} the privacy term alone holds with constant $1/48$ on deterministic
stationary reward tables, even when $1\le T<K$. A released final arm
is optional.

\begin{proof}
The pure-DP arguments of \citet[Claim~14]{shariff2018} and \citet[Lemma~7]{vietri2020} compare events with few pulls of the changed arm using the coupling of \citet{karwa2017}. Here we couple runs on fixed tables with common coins and restrict the privacy comparison to pulls in changed rows. A reverse-order hybrid charges $\delta$ once per row for each prefix comparison.
Let $P_0$ denote the all-zero table and let $P_j$ denote the table
with arm $j$ paying one at every time and the other arms paying zero.
We use the same notation for the induced action laws. Fix $j$ and a
time $t$. Only rows $1,\ldots,t-1$ can affect the action at $t$.

First consider any two fixed tables differing only on coordinate
$j$ of a fixed group $I\subseteq[t-1]$ of $g$ rows. Denote the
prefix-trace laws by $P,Q$. By changing the rows one at a time,
trace privacy and projection give, for every prefix event $A$,
\[
 P(A)\le e^{g\varepsilon}Q(A)+\delta_g,\qquad
 \delta_g=\delta\sum_{i=0}^{g-1}e^{i\varepsilon}.
\]
This follows by inserting the one-row bound successively in the
right side, starting with $\delta_0=0$. Let $H_I=\{\exists s\in I:
a_s=j\}$. Couple the runs with identical random coins. Until the
first such pull the observed histories coincide. If it never occurs,
the entire prefixes coincide. Thus $P(A\cap H_I^c)=Q(A\cap H_I^c)$.
The event $H_I$ itself is measurable in the released action trace.
Applying group privacy to $A\cap H_I$ gives the localized comparison
\begin{equation}
 P(A)-Q(A)\le (e^{g\varepsilon}-1)Q(A\cap H_I)+\delta_g .
 \label{eq:trace-group}
\end{equation}
The inequality is for a fixed group, before averaging over any actions.

Apply \eqref{eq:trace-group} along a sequence of singleton groups
in reverse calendar order. More explicitly, hybrid $s$ has zero
rows through $s$ and arm $j$ rewarding in rows $s+1,\ldots,t-1$.
Compare hybrid $s-1$ to hybrid $s$. In both, the law of $a_s$ is the
all-zero law because all earlier observations are zero.
Use $A=\{a_t=j\}$ and bound the intersection on the right by
$P_0(a_s=j)$. Telescoping over $s=1,\ldots,t-1$ yields
\[
 P_j(a_t=j)\le P_0(a_t=j)
       +(e^\varepsilon-1)\sum_{s<t} P_0(a_s=j)+(t-1)\delta .
\]
Here each row contributes one additive privacy error. Applying DP
separately to exact action paths would charge that error multiple
times. The event intersection in \eqref{eq:trace-group} requires
the changed person's action to be among the protected outputs.

Averaging over a uniform $j$ now gives
\[
 \frac1K\sum_{j=1}^K P_j(a_t=j)
 \le\frac1K+(t-1)\left(\frac{e^\varepsilon-1}{K}+\delta\right).
\]
For $m=\min\{T,1+\lfloor K/(16\varepsilon)\rfloor\}$ and $t\le m$
the right side is at most $1/2+1/8+1/100<2/3$, using
$e^\varepsilon-1\le2\varepsilon$. Each error costs one, so some
instance has expected regret at least $m/3\ge
\min\{T,K/\varepsilon\}/48$. The statistical lower bound
$\sqrt{KT}/32$ in Appendix~\ref{sec:elementary} applies to trace-private
learners too. If $R$ is worst-case regret, these inequalities give $\sqrt{KT}\le32R$ and $\min(T,K/\eps)\le48R$. Thus $\min(T,\sqrt{KT}+K/\eps)\le80R$, which implies the stated constant $1/128$.

More generally, the same averaging inequality alone gives
$\Omega(\min\{T,1/((e^\varepsilon-1)/K+\delta)\})$ by keeping the
last product at most $1/4$. In the stated range the $T\delta$ bound
suffices for the full comparison, even when $\varepsilon\ll1/T$.
\end{proof}

For example, take $\varepsilon=1/K$, $T=K^2$ and
$\delta=1/(100T)$. The trace lower bound is of order $K^2$, whereas
Theorem~\ref{thm:main} gives an approximate-JDP upper bound of order
$K^{3/2}$ up to logarithms at the same parameters. At horizons
$T\ge K/\varepsilon^2$, the statistical term already dominates
$K/\varepsilon$.

\paragraph{The trace coefficient in Section~\ref{sec:fixed}.}
Taking $y=\mu^*$ in the definition of $\mathrm d_\eps(\mu_a,\mu^*)$ gives the upper bound $\eps\Delta_a$, and $\kl(y,\mu^*)\ge2(\mu^*-y)^2$ gives the lower bound $\eps\Delta_a-\eps^2/8$. So for fixed $\Delta_a>0$ the term $\Delta_a/\mathrm d_\eps(\mu_a,\mu^*)$ is $\sim1/\eps$ as $\eps\downarrow0$.

For Bernoulli rewards with $\mu^*<1$ and fixed $\eps$, Theorem~9 of \citet{azize2025} bounds the regret by $\rho\log T$ times the sum of the terms $\Delta_a/\mathrm d_\eps(\mu_a,\mu^*)$, plus $o(\log T)$, for every batch ratio $\rho>1$. \citet[Appendix~F]{azize2025} state that DP-KLUCB with polynomial batches attains the optimal coefficient. Their reduction for low optimal-arm indices draws on \citet{honda2019}. We give a proof for square cumulative pull counts. Round each observed reward
independently to a Bernoulli bit of the same conditional mean.
For each arm use cumulative pull counts $n_j=j^2$, $j\ge1$.
Initially play every arm once. Add independent $\Lap(1/\eps)$
noise to each fresh batch sum. Let $X_j$ denote the cumulative
noisy average of an arm after $n_j$ pulls, clipped to $[0,1]$.
At a batch start $t$ advance the arm of largest index, the
smallest such arm in a tie, to its next count, truncating at
the horizon. No final arm is released. The index is
\[
 U_j(t)=\max\{y\in[0,1]:n_jD(X_j,y)\le\log t\},\qquad
 D(x,y)=\min_{0\le u\le1}\{\kl(u,y)+\eps|u-x|\}.
\]
On $x\le y$ this is the divergence $\mathrm d_\eps$.
Fix the rounding coins. The noisy sums before the affected batch
determine its arm and its rounds. Its sum has sensitivity one.
Given the noisy sums so far, the later ones do not depend on the
changed row. The actions are a function of the noisy sums.
This gives pure $\eps$ trace privacy.
For utility pre-generate independent stacks of observations and
noises for each arm. For an arm of mean $p$ and fixed $0<r<1$,
\[
 \E\exp(rn_jD(X_j,p))
 \le 2(n_j+1)(1-r^2)^{-j}=\exp(o(n_j)).
\]
Indeed, the average of the $n_j$ bits before noise takes each
possible value $u$ with probability at most
$\exp(-n_j\kl(u,p))$, by the binomial theorem, and
$n_j|X_j-u|$ is at most the absolute value of the sum of the
$j$ noises. Use both signs in the Laplace moment generating
function.
Fix a suboptimal arm $a$ and $\mu_a<b<z<\mu^*$.
The function $D$ is continuous, strictly increasing in $y>x$
and decreasing in $x<y$. These properties follow on $x\le y$
by substituting the minimizing value
$\max\{x,ye^{-\eps}/(1-y+ye^{-\eps})\}$ and taking endpoint
limits. For $x>y$ use $D(x,y)=D(1-x,1-y)$. By compactness, for $r$ sufficiently close to one,
$rD(x,\mu^*)-D(x,z)\ge c>0$ uniformly on $0\le x\le z$.
If a fixed optimal arm at count $n_j$ has index below $z$,
then $X_j<z$ and $t<\exp(n_jD(X_j,z))$. A batch begun at
$t$ ends by $4t$, since consecutive counts have ratio at most
four. The expected total number of pulls in all such batches
is therefore at most
$4\sum_j\exp(-cn_j+o(n_j))<\infty$.
Batches of $a$ begun with $X_j>b$ also have finite expected
total length, by the moment bound,
$\min_{x\ge b}D(x,\mu_a)>0$, and the increment $2j+1$.
Otherwise selection of $a$ implies
$n_jD(b,z)\le n_jD(X_j,z)\le\log T$.
Including initialization, at most
$(\sqrt{\log T/D(b,z)}+1)^2$ pulls are charged in this case.
This proves consistency on every fixed instance, including
$\mu^*=1$. Letting $b\downarrow\mu_a$ and $z\uparrow\mu^*$
gives the desired coefficient for each positive gap when
$\mu^*<1$. The argument permits any number of optimal arms.

\paragraph{When the additive slack is larger.}
The condition on $\delta$ matters in the regime $\varepsilon\le1/T$.
Take $K=2$, $0<\delta=\delta_T<1$ and $T\delta_T\to\infty$.
Use $n=\lceil(T^2/\delta_T)^{1/3}\rceil$ uniform independent plays
(so $n<T$ eventually). For each of these plays independently retain
its observed reward with probability $\delta_T$. Let $S_a$ sum the
retained rewards of arm $a$, and commit to the arm maximizing
$\widehat\mu_a=2S_a/(n\delta_T)$. Coupling the full traces by the same
coins gives identical outputs whenever the changed reward is
discarded. A change after exploration has no effect. Hence the
learner is $(0,\delta_T)$ trace-DP, including its final arm.
Each estimate is unbiased with variance at most $2/(n\delta_T)$,
since a bounded reward enters its arm's sum with probability
$\delta_T/2$. The expected gap of the selected arm is bounded by
$2\E\max_a|\widehat\mu_a-\mu_a|\le4/\sqrt{n\delta_T}$ by
Cauchy--Schwarz. The worst-case regret is at most
$n+4T/\sqrt{n\delta_T}=O((T^2/\delta_T)^{1/3})=o(T)$.
In this range $\min(T,K/\varepsilon)=T$, so extending the lower
bound uniformly to such $\delta_T$ would give a false statement.

\section{Private, predictably chosen contexts}\label{app:contexts}
Now let person $t$ also have a context $s_t\in[S]$, which the learner sees before it chooses $a_t$ and which is part of the protected data. The mean reward is
$\mu_{s,a}$ conditional on the past and the current context. For utility, contexts may be chosen from the past before the current allocation coins, which are conditionally independent of the potential rewards given the past and context. Regret compares with the best arm in each context. Privacy compares arbitrary fixed sequences differing in one context-and-reward row.
What is the price of protecting the context as well as the rewards?
\begin{theorem}[private contexts]\label{thm:contexts}
Let $S\ge1$, $T\ge SK$, $0<\eps\le1$ and $0<\delta\le S/(100T)$. Put $x=T/S$ and keep $\ell,L$ at the calendar horizon $T$. For universal $c,C>0$, the minimax expected regret $R^{(S)}$ over these context and reward laws under $(\eps,\delta)$-JDP satisfies
\[
 cS\,\Phi_{\sqrt K}(x)\le R^{(S)}
 \le CS\ell^2\min\{\sqrt L\,\Phi_{\sqrt K}(x),\,\Phi_K(x)\}.
\]
\end{theorem}
The pure learner again gives the smaller bound for sufficiently small $\delta$. The upper bound covers predictable contexts, including i.i.d.\ initial states at $H=1$. A deterministic rotation gives the lower bound. Independent uniform initial states give the same lower rate (below). For constant $K$ the additive price is at most $S/\eps$ up to logarithms. The comparison with Vietri et al.\ uses the learner in Theorem~\ref{thm:refute}, which works for every initial distribution. The private-context learner also pays for its release of noisy visit counts.

With $S$ contexts in rotation, use $n=\lfloor T/S\rfloor$ complete cycles. Draw each context's instance independently from a common prior whose Bayes risk is within arbitrary slack of the one-context minimax risk. Simulating the other contexts gives an $n$-round JDP learner at each context. Summing these risks gives the contextual lower bound (below).

In Theorem~\ref{thm:contexts}, a row specifies a context $s_t\in[S]$ and
potential rewards in $[0,1]^K$. It can be replaced in both components.
The learner sees $s_t$ before acting. For utility allow $s_t$ to be
chosen from the past before the current private allocation coins.
Conditional on the past and $s_t=s$, the reward from drawing $a$ has
mean $\mu_{s,a}$. Current potential rewards are independent of those
coins given this information. Regret sums
$\max_a\mu_{s_t,a}-\mu_{s_t,a_t}$. Privacy compares fixed neighboring
input sequences as in Definition~\ref{def:jdp}.

\subsection{Upper bound}

\paragraph{Public visit counts.}
We use the binary mechanism for continual release \citep{dwork2010,chan2011}, also used for private visit counts by \citet[Algorithm~5]{vietri2020}. Here the released context counts determine the learning blocks.
Use $e=\varepsilon/3$ with $0<\varepsilon\le1$. The clocks are pure $e$-DP for both learners. Set
\[
 \begin{gathered}
 h=1+\lceil\log_2(2T)\rceil,\quad \beta_c=(T+1)^{-2},\quad
 b_c=2h/e,\quad a_c=\log(8ST/\beta_c),\\
 H_c=2b_c\bigl(a_c+h\log(4/3)\bigr),\qquad n_0=\lceil8(H_c+1)\rceil .
 \end{gathered}
\]
At the end of each aligned dyadic interval contained in $[T]$,
publish its $S$ context counts plus independent $\Lap(2h/e)$ noises.
Each calendar time belongs to at most $h$ intervals, and a change
of context changes an interval vector in $\ell_1$ by at most two.
The full collection has sensitivity at most $2h$, so its joint
density ratio is at most $\exp(e)$. A prefix is a disjoint union of
at most $h$ completed intervals. For each context take the running
maximum of its noisy prefix sums, starting at zero, clipped to
$[0,T]$. Call this public clock $\widehat C_s(t)$, and let $C_s(t)$
be the true visit count. For a fixed calendar prefix and context, the raw prefix error $W$ sums at most $h$ independent $\Lap(b_c)$ noises. Each has exponential moment $4/3$ at $\pm1/(2b_c)$. Markov's inequality gives $\Prob(|W|>H_c)\le2(4/3)^h e^{-H_c/(2b_c)}=2e^{-a_c}$. A union bound over $ST$ prefixes and contexts gives simultaneous error at most $H_c$ with probability at least $1-\beta_c$. Running maxima and clipping preserve this error because
$C_s(t)$ is nondecreasing in $[0,T]$. This implication is pathwise
also when contexts depend on earlier outputs.

\paragraph{Learning at one context.}
Write $L_c=\log(128SK(T+1)^4)$. For the approximate learner take $\gamma=\delta/4$, $V_m=\sqrt m$ and $P=\sqrt{\log(16/\gamma)}$. For the pure learner take $\gamma=0$, $V_m=m$ and $P=1$. Write $V=V_K$.
Each context starts with all arms active and any candidate. It has
two consecutive blocks of nominal clock length $n$ per epoch, with
$n=n_0,2n_0,4n_0,\ldots$. At the start of the pair, with $m$ active
arms, freeze the active set, the old candidate, and
\[
 D_n=\min\{1,\max(\sqrt{K/n},V/(en))\},\qquad
 q_n=\min\{1,(K/(nD_n^2))^{1/3}\}.
\]
At each visit, explore uniformly in that set with probability $q_n$.
Otherwise play the old candidate and discard its reward. Use the
clock \emph{before} its update to place this person. After updating
all clocks close every crossed boundary in order for each context,
including empty blocks if a clock jumps. In the first block select
a new candidate by softmax with
$\lambda=\log(1+m\tanh(e/2)/q_n)$. In the second block release the
noisy vector using $b=b_*(m,q_n;e,\gamma)$ for $\gamma>0$ or $b=1/\log(1+\tanh(e/2)/q_n)$ for $\gamma=0$. The two releases use
disjoint people. Put
\[
 R_0=2\sqrt{nq_n L_c/m}+2L_c,\qquad R_v=R_0+bL_c .
\]
At the end of the pair keep arms $a$ with
$\max_iY_i-Y_a\le2R_v$ and use the newly selected candidate, including
when it is outside the surviving set. No exact visit count is used
in the update. A terminal partial block contributes plays only.
Each context uses separate allocation and learning coins.

\paragraph{Privacy of routing and releases.}
For fixed input sequences the entire noisy interval transcript $z$
uses only contexts and count noise independent of the learning coins.
Given $z$, all clock boundaries in calendar time are fixed. Compare
the conditional learning mechanism first to the mechanism suppressing
the one contribution of the distinguished user $t$. With $t$'s
action omitted, this null mechanism has the same distribution for
either possible context and reward row of $t$: every other user's
membership is determined by $z$ and their own fixed context, and
an empty contribution to any block leaves its sums unchanged. With
$z$ fixed, streams at different contexts use separate learning
states. Within the affected stream the instructions of the block
were determined by previous public learning releases. Given its
entrance state, the block-to-null comparison in either direction
costs at most $(e,\gamma)$ by Lemmas~\ref{lem:selection}, \ref{lem:vector} and~\ref{lem:local-noise}. In the pure vector case the density relative to the null lies between $1-\tanh(e/2)$ and $1+\tanh(e/2)$, so both directions cost at most $e$.
A zero shift represents the null contribution on every allocation.
Future releases and other users' actions follow by the interaction
argument of Appendix~\ref{app:privacy}. Thus for fixed $z$ the two learning
transcripts compare through their common null at cost
$(2e,(1+\exp(e))\gamma)$, even if $t$ moves to a different block.
For an event in the joint output let $k_r(z)$ be its conditional probability at clock transcript $z$ on input $r$, and let $\mu_r$ be the clock law. Put $d_0=(1+\exp(e))\gamma$. For neighboring inputs $r,r'$,
\[
 \int k_r\,d\mu_r
 \le e^{2e}\int k_{r'}\,d\mu_r+d_0
 \le e^{3e}\int k_{r'}\,d\mu_{r'}+d_0 .
\]
The second inequality uses pure $e$-DP of the clocks on the superlevel sets of $0\le k_{r'}\le1$. The joint cost is
$(3e,(1+\exp(e))\gamma)$. This is at most $(\varepsilon,\delta)$ for $\gamma=\delta/4$ and equals $(\varepsilon,0)$ for $\gamma=0$.
This conditioning argument concerns privacy on fixed inputs. The
utility argument below keeps future clock readings random.

\paragraph{Concentration at the random boundaries.}
On the clock accuracy event, at the first crossing of a positive
threshold $b_0$ the true count lies in
$[b_0-H_c,b_0+H_c+1]$: the clock was below $b_0$ one round earlier,
and the true count increased by at most one. Subtracting endpoint
counts, including the initial count zero, places the number $\nu$ of
visits in a completed block in $[n-2H_c-1,n+2H_c+1]\subset[n/2,2n]$.
Any partial block has at most $2n$ visits by the same upper bound.
In particular, on this event there are no empty completed blocks.

At a block entrance, stop at its boundary, at the horizon, or at its
$2n$th actual visit, whichever occurs first. For one active arm,
subtract $q_n\mu_{s,a}/m$ at each included visit from its score
increment. The resulting martingale differences are bounded by one
and have total predictable variance at most $2nq_n/m$. Indeed both
the current context and the decision to include a visit are known
before its independent allocation. Freedman's inequality with this
variance bound gives
\[
 |S_a-\nu q_n\mu_{s,a}/m|\le R_0
\]
at the stop except with probability $2e^{-L_c}$. The analogous bound
for the exploration indicators gives at most $4nq_n+2L_c$
explorations: use the deviation
$2\sqrt{nq_nL_c}+2L_c/3$ above $\nu q_n$ (or the usual
$\sqrt{2vL_c}+2L_c/3$ form with $v=2nq_n$) and
$2\sqrt{nq_nL_c}\le 2nq_n+L_c/2$.
This also covers a partial last block. On clock accuracy the stops
cover the blocks actually used. The maximum Laplace error is at most
$bL_c$ except with probability $m e^{-L_c}$, and a softmax choice
has raw score within $L_c/\lambda$ of the largest except with
probability $m e^{-L_c}$, by summing its probabilities. There are
at most $S(T+1)$ started blocks up to an absolute constant since each
clock lies in $[0,T]$ and $n_0\ge1$. Conditional union bounds at their
entrances, together with the clock event, give total failure cost
$T(\beta_c+C SK(T+1)e^{-L_c})=O(1)$.

On the resulting good event an active best arm survives: its noisy
score is within $2R_v$ of the maximum. A retained arm's mean gap
from the active maximum is at most $4mR_v/(\nu q_n)$. For the
candidate the corresponding bound is
$m(2R_0+L_c/\lambda)/(\nu q_n)$ from its own block. In each expression
$\nu\ge n/2$ and the same $\nu$ multiplies every arm's mean inside
that block. This is why the rule can compare unnormalized sums.

\paragraph{Regret.}
For $n\ge K$, $D_n\ge\sqrt{K/n}$ and
\[
 v_n=\sqrt{K/(nq_n)}=(KD_n/n)^{1/3}\le D_n,\qquad q_nD_n=v_n .
\]
Substituting in the candidate bound and using
$1/\lambda\le1+3q_n/(me)$ bounds the new candidate's gap by
$C L_c(v_n+1/(en))$: the raw terms are at most
$C(\sqrt{L_c}\,v_n+L_c v_n^2)$. In the vector bound use
$b\le1+16q_n P V_m/(me)$ to add at most
$C L_c(v_n^2+PV/(en))$. This bound on $b$ follows from Lemma~\ref{lem:local-noise} in the approximate case and $1/\log(1+x)\le1+1/x$ in the pure case.
If $D_n<1$, then $V/(en)\le D_n$. If $D_n=1$ each gap is at most
one. Survivors therefore have gaps at most $C L_c P D_n$.
For $n/2\ge K$, $D_{n/2}\le2D_n$ by definition and
$v_{n/2}\le2v_n$ by the displayed identity. The next pair thus has
active gaps at most $C L_c P D_n$ and the old candidate
has gap at most $C L_c(v_n+1/(en))$. Its at most $4n$ visits
and $8nq_n+4L_c$ explorations cost at most
\[
 C L_c P\,[\,n v_n+1/e\,]+4L_c .
\]
Here the excess $4L_c$ explorations can each be charged at most one.
The count and cost bounds also cover a truncated pair. For $n\ge K$,
\[
 n v_n=(KD_n)^{1/3}n^{2/3}
 \le\sqrt{Kn}+
 \min\{K^{1/3}n^{2/3},(KVn/e)^{1/3}\}.
\]
Indeed $D_n$ is the maximum of $\sqrt{K/n}$ and
$\min(1,V/(en))$ in this range. The two terms on the right
are the contributions of these two alternatives.

Let $N_s=C_s(T)$. The first pair costs at most $4n_0$. For any
later started pair, the previous pair had at least $n/2$ visits
by the crossing bound, hence $n\le2N_s$. Pairs at $n<2K$ cost
$O(\min(K,N_s))$ in total by geometric summation and the per-visit
cap, so their cost is $O(\sqrt{KN_s})$. For subsequent lengths the
square-root term forms a geometric sum, and the minimum of the other
two terms grows by a factor at least $2^{1/3}$ at each doubling.
The constants $1/e$ and $L_c$ are paid at most $1+\log_2(2T)$
times per context. Since $S\le T$, we have $h,a_c,L_c=O(\ell)$, and the initial pair costs $O(\ell^2/e)$ per context. For each exponent
$b\in\{1/2,2/3,1/3\}$ use
$\sum_s N_s^b\le S^{1-b}T^b$. The sum of the exploration minima
is bounded by each of the two sums separately. These inequalities
hold for every realized vector of visit counts, and yield
\[
 \E\Reg(T)\le C\ell^2P\left[
 \sqrt{SKT}+\frac S\varepsilon+
 \min\{(SK)^{1/3}T^{2/3},\
          S^{2/3}(KVT/\varepsilon)^{1/3}\}\right].
\]
The deterministic cap $T$ gives $CS\ell^2P\,\Phi_V(T/S)$. For $V=\sqrt K$ the last cube-root expression is at most $\sqrt{SKT}$ when $T\ge S/\varepsilon^2$, and at most $S\sqrt K/\varepsilon$ otherwise. In the theorem's range the approximate learner has $P=\sqrt{\log(64/\delta)}\le\sqrt L$. The pure learner has $P=1$ and satisfies the same requested privacy guarantee. Choosing the smaller proved bound before seeing the contexts yields Theorem~\ref{thm:contexts}.

\subsection{Lower bound for a rotation of contexts}
For reductions to parallel bandits see \citet{vietri2020} and the independent-state construction of \citet[Lemma~D.4]{nguyentang2026}. Here a common minimax prior permits simulation of the other contexts while preserving JDP on the remaining users' actions.

Fix $n=\lfloor T/S\rfloor\ge K$ and the same $(\eps,\delta)$ as the
contextual learner. We first construct a prior for one $n$-round
bandit that works for every private learner.

On binary rewards there are finitely many deterministic decision
trees. A tree specifies an arm at every finite history of past arms
and observed bits and, if desired, a recommendation at each terminal
history. An arbitrary randomized rule is a mixture of these trees:
its independent random tape fixes a tree, with unreachable histories
filled arbitrarily. Conversely, drawing a tree at the start
implements any such mixture. For fixed binary potential-outcome
tables, the probabilities of transcript events are linear in the
mixture weights. Impose the JDP inequalities on every ordered pair
of tables differing in one row, at each time and for each subset of
the finite alphabet of protected outputs. Their intersection with
the finite simplex is a nonempty compact convex polytope
$\mathcal P$ (a constant tree is feasible). The recommendation can
always be chosen constant in a regret problem.

Take $\mu\in[0,1]^K$ and use independent Bernoulli entries of the
given means. The risk $r(P,\mu)=\E_{\mu,P}\Reg(n)$ is linear in
$P\in\mathcal P$ and continuous in $\mu$: each binary history has
probability polynomial in the means for a fixed tree, and every gap
is continuous. The value $\min_{P\in\mathcal P}\max_\mu r(P,\mu)$
equals $R_{K,n}(\eps,\delta)$ of Section~\ref{sec:results}. Restricting
any bounded-reward learner to binary rows gives one inequality.
For the converse, round each observed $r$ to an independent
$\mathrm{Ber}(r)$ bit before applying a binary learner. Equivalently,
use an independent uniform coin for each potential entry in the full
table. With the same coins on two neighboring bounded tables, the
rounded binary tables differ in at most the distinguished row.
Integrating their JDP inequalities proves privacy for arbitrary rows.
The selected bits on independent rows of fixed means have exactly the
Bernoulli feedback law for $\mu$, including when different arms in a
row are dependent. Thus this extension has risk $r(P,\mu)$.

For any $\xi>0$, uniform continuity on the compact product supplies a
finite grid of means such that restricting the maximum to the grid
reduces it by at most $\xi$, simultaneously for all $P$. Apply the
finite minimax theorem to the vertices of $\mathcal P$ and this
grid, with matrix entries $r(P,\mu)$. Mixtures of the vertices fill
$\mathcal P$, and linearity gives a probability measure $\Lambda$
on the grid satisfying
\[
 \inf_{P\in\mathcal P}\int r(P,\mu)\,d\Lambda(\mu)
       \ge R_{K,n}(\eps,\delta)-\xi .
\]
The vertices here are private mixtures of decision trees; the
individual deterministic trees in their support need not be private.

Use contexts $1,\ldots,S$ in rotation. Independently draw a mean
vector from $\Lambda$ for each context and generate its Bernoulli
rows. Fix any contextual JDP learner and one context $s$. Construct
an $n$-round bandit learner by running that contextual learner with
its original parameters $S,K,T,\eps,\delta$. Supply its $n$ visits
to $s$ in the first $Sn$ rounds with real feedback. Simulate the
other contexts using independent draws of their instances and rows
and give the real user precisely the action chosen for this visit.
Return a constant recommendation. At a visit to $s$ the simulator
has used only earlier real observations, as required of a bandit rule.

For privacy, fix all simulated input tables, independently of the
real data. Complete the last $T-Sn$ inputs with fixed dummy rows
if needed. Replacing one real reward row changes exactly one calendar
row of the full input (or none). The other real actions are a
projection of the contextual outputs protected for that calendar
user. Causality makes the arbitrary completion immaterial to this
projection. Apply JDP and average over the simulated tables.
This proves that the induced rule belongs to $\mathcal P$, including
when its real inputs are arbitrary neighboring binary tables.
Under the product prior its regret has exactly the marginal law of
the regret at the $n$ visits to $s$. Independence of the simulated
instances from the real mean is essential to this application of the
prior. Summing the Bayes lower bound over $s$, discarding the
nonnegative suffix regret, and taking a supremum over fixed mean
vectors gives at least $S(R_{K,n}(\eps,\delta)-\xi)$ for every
contextual learner. Let $\xi\downarrow0$.

Finally $\delta\le S/(100T)\le1/(100n)$, so the lower bound in
Theorem~\ref{thm:main} applies with horizon $n$. Put $x=T/S$. Then $x/2\le
n\le x$, and $\Phi_V(n)\ge(n/x)\Phi_V(x)$ because all powers of
the horizon in its definition have exponents in $[0,1]$ and its
sums and minima preserve this inequality. This proves the claimed
$\Omega(S\Phi_{\sqrt K}(T/S))$ for the deterministic rotation,
which is an admissible predictable context sequence.

\paragraph{Independent uniform initial states.} Let $x=T/S\ge2$ and take $m=\lfloor x/2\rfloor\ge x/4$. Each $N_s$ has mean $x$ and second moment at most $x^2+x$. Since $\E[N_s\ind\{N_s\ge x/2\}]\ge x/2$, Cauchy--Schwarz gives $\Prob(N_s\ge m)\ge x^2/(4(x^2+x))\ge1/6$. Draw the $S$ instances independently from the preceding prior with horizon $m$. Fix the complete context sequence, which is independent of these draws. Whenever $N_s\ge m$, the same simulation up to visit $m$ at $s$ gives conditional expected regret at least $R_{K,m}(\eps,\delta)-\xi$ there. Causality allows arbitrary dummy rows after that visit. Summing over $s$ and averaging gives at least $S(R_{K,m}(\eps,\delta)-\xi)/6$ for arbitrarily small $\xi>0$. If $m\ge K$, then $\delta\le1/(100m)$ and $\Phi_{\sqrt K}(m)\ge\Phi_{\sqrt K}(x)/4$. If $m<K$, the single-rewarding-arm argument in Appendix~\ref{app:lower} gives $R_{K,m}\ge m/2\ge\Phi_{\sqrt K}(x)/8$. Letting $\xi$ decrease to zero gives the same lower rate as for a rotation.

The scalar part of the lower bound also has a direct version at larger
$\delta$. In each context independently, let a fair bit choose which
of arms 1 and 2 pays one, with all other rewards zero. Given the
other bits, changing this bit changes the law of the action on its
$i$th visit in total variation by at most
$(i-1)(e^\eps-1+\delta)\le(i-1)(2\eps+\delta)$.
Only its earlier $i-1$ rows need to change, and the current action
is protected in each comparison. For the first
$m=1+\lfloor1/(4(2\eps+\delta))\rfloor$ visits the average error
probability is therefore at least $3/8$. There are $\min(T,Sm)$
such visits in rotation. Since $m\ge1/(8(\eps+\delta))$, this gives
at least $(3/64)\min(T,S/(\eps+\delta))$ worst-case expected regret
for $0<\eps\le1$ and $0\le\delta<1$.

\section{Linear bandits with a fixed finite action set}\label{app:linear}
For a fixed set of linear bandit arms, how does the upper bound depend on their rank?
\begin{theorem}[linear bandits]\label{thm:linear}
Let the arms be $K\ge2$ fixed vectors of rank $d$. Each reward lies in $[0,1]$ and has mean $x^\top\theta$ at arm $x$. For $0<\eps\le1$ and $0<\delta<1$ there is an $(\eps,\delta)$-JDP learner with
$\E\Reg(T)\le C(\sqrt{dT\log(KT)}+\tfrac1\eps\sqrt{d\log(KT)\log(16/\delta)}\,\log(2T))$.
\end{theorem}
For the $d$ unit vectors, the coordinates of $\theta$ are arbitrary arm means. This is the $K=d$ bandit model. In their stated ranges, Theorem~\ref{thm:main} gives the JDP lower bound $c\,\Phi_{\sqrt K}(T)$ at $K=d$ and Theorem~\ref{thm:trace} gives $\Omega(\min\{T,d/\eps\})$ for visible arms.

\paragraph{A concurrent preprint.} \citet{dewasurendra2026dimension} considers the worst case over finite public menus in the unit ball of $\R^d$, each fixed throughout the horizon. Rewards lie in $[-1,1]$ and have conditional mean $x^\top\theta$ with $\|\theta\|_2\le1$. Privacy is tested on arbitrary tables differing in one row. For $T\ge2$, $d\ge1$ and $0<\eps\le1$, the preprint states, up to powers of $\log(2T)$, the minimax expected regret rate $\min\{T,d\sqrt T+d^{3/2}/\eps\}$ when all actions are released and $\delta\le\eps$, and also under pure joint privacy (its Theorem~1), and the rate $\min\{T,d\sqrt T+d\sqrt{\min\{d,1+\log(1/\delta)\}}/\eps\}$ under joint privacy with $0<\delta\le\eps\le1$ (its Theorems~5 and~7), with lower bounds. The Gaussian mixture in its Theorem~5 and in one case of its Theorem~7 averages over the changed person's hidden design draw, conditional on earlier releases and the other draws in that phase. For $0<\delta\le\eps\le1$ with $\delta<1$ and $\log(1/\delta)\le d$, the bound of Theorem~\ref{thm:linear}, capped at $T$, agrees with the stated joint rate up to powers of $\log(2T)$ when $\log K=\Theta(d)$. Before capping, both terms are of smaller order if $\log(KT)\log^2(2T)=o(d)$. Our lower bounds above concern the $d$ unit vectors. For these $K=d$ arms the rate that the preprint states under joint privacy is, up to logarithms, not below the rate for visible arms. But the noisy release in the proof of its Theorem~5, private by its Lemma~6, gives more if it is used to estimate only the $K$ arm means. Up to logarithms it then yields regret $\sqrt{KT}+\sqrt K/\eps$ for $\delta=T^{-2}\le\eps$, hence $\sqrt{KT}$ from $T\ge1/\eps^2$ on. With a few more known steps (subsampling, releasing a single arm, and mixing this arm with a uniformly random one) it also yields $K^{1/3}T^{2/3}+\sqrt K/\eps$ for $\delta=0$, for example $K^{5/3}$ for $T=K^2$ and $\eps=1/K$ as in the introduction. The preprint does not state these bounds for $K$ arms.

We prove Theorem~\ref{thm:linear} for $K\ge2$, $T\ge1$, $\varepsilon>0$
and $0<\delta<1$. The $K$ public vectors span a space of dimension
$d$. Rewards lie in $[0,1]$ and have fixed means $\mu_x=x^\top\theta$.
For utility it suffices that these are the conditional means of fresh
potential rewards given the past, with fresh arm randomization.
Privacy compares arbitrary reward tables.

Put $L_0=\log(128K(T+1)^4)$ and $p_\delta=\log(16/\delta)$. Start
with all arms active and use consecutive epochs of nominal lengths
$n=1,2,4,\ldots$. At the start of an epoch let $r$ be the span rank
of the active set. In rank zero play any active arm without an update.
Otherwise work in orthonormal coordinates of that span.
The leverage bound below is one direction of the Kiefer--Wolfowitz theorem \citep{kiefer1960}. For design-based phased elimination see \citet[Algorithm~12]{lattimore2020}, its adaptation by \citet[Alg.~2, Thms.~3--4]{azize2024concentrated} (their Assumption~1, $\delta_{\rm conf}=1/T$, interactive $\rho$-zCDP for all actions, expected regret $O(\sqrt{dT\log(KT)}+d\log^{3/2}(KT)/\sqrt\rho)$), and the elimination algorithm using noisy arm sums and least squares of \citet[Algorithm~1]{hanna2022}.
\begin{enumerate}[leftmargin=*]
\item Choose a distribution $\pi$ on the active arms maximizing
$\log\det V$, $V=\E_\pi xx^\top$. A spanning distribution has positive
determinant, so a determinant maximizer on the compact simplex is
nonsingular. The right derivative of $\log\det$ toward a point mass
at $x$ is $\operatorname{tr}(V^{-1}(xx^\top-V))=x^\top V^{-1}x-r$.
It is nonpositive at the maximum, giving leverage at most $r$ on
every active arm.
\item Draw a public list of $m=\lceil8rL_0\rceil$ independent arms
$x_j\sim\pi$. Set $W=m^{-1}\sum_j x_jx_j^\top$ and repeat with
fresh coins until $W\succeq V/2$. The whitened vectors
$y_j=V^{-1/2}x_j$ satisfy $\E y_jy_j^\top=I_r$ and
$\|y_jy_j^\top\|\le r$. The matrix Chernoff lower-tail
inequality at half the mean bounds rejection by
$r\exp(-m/(8r))<1/2$. The sampling loop terminates almost surely and
uses public randomness only.
\item Each person draws a fresh uniform, hidden list index $J$, plays
$x_J$ and adds the reward to bin $J$. Release $Y_j=S_j+Z_j$ with
independent Laplace noises of scale $b=b_*(m,1;\varepsilon,\delta)$
from Lemma~\ref{lem:local-noise}. Repeated arms have separate list positions.
Publish the new active set by retaining the arms within $2h_r(n)$ of
the largest estimated mean, where
\begin{align*}
 w_j(x)&=x^\top W^{-1}x_j,\qquad
 \widehat\mu_x=n^{-1}\sum_j w_j(x)Y_j,\\
 h_r(n)&=2\sqrt{rL_0/n}+4rL_0/n
       +\frac{4b}{n}\big(\sqrt{2mrL_0}+2rL_0\big).
\end{align*}
An unfinished epoch plays a prefix with its original list and makes
no release.
\end{enumerate}
Conditionally on the public list, a reward row induces the arbitrary
bounded bin values $(r_t(x_j))_j$, including coincident entries for
repeated arms. Projecting the other users' indices to their actions
and applying Lemma~\ref{lem:local-noise} proves privacy of the batch.
The interaction proof in Appendix~\ref{app:privacy} gives $(\varepsilon,\delta)$-JDP.

For the utility calculation, conditional on the list,
$\E[w_J(x)r_t(x_J)]=x^\top W^{-1}W\theta=\mu_x$ on the active
span. Further,
\[
 m^{-1}\sum_j w_j(x)^2=x^\top W^{-1}x\le2r,\qquad
 |w_j(x)|\le
 \sqrt{(x^\top W^{-1}x)(x_j^\top W^{-1}x_j)}\le2r .
\]
These bound the variance of each score contribution by $2r$ and the
centered absolute value by $3r$. Bernstein's inequality (its
martingale version for conditional means) gives the first two terms
of $h_r(n)$ as an error bound except with probability $2e^{-L_0}$.
For the noise, write $w=(w_j(x))_j$. When
$|t|\le1/(2b\|w\|_\infty)$ the log moment generating function of
$\sum_j w_jZ_j$ is
$-\sum_j\log(1-b^2t^2w_j^2)\le2b^2t^2\|w\|_2^2$.
Taking $t=\min(\sqrt{L_0}/(2b\|w\|_2),1/(2b\|w\|_\infty))$ in
each tail bounds the absolute noise by
$4b(\|w\|_2\sqrt{L_0}+\|w\|_\infty L_0)$ except with probability
$2e^{-L_0}$. Zero weights give zero error. This yields the last term
of $h_r(n)$. A union bound over at most $KT$ arm-epoch pairs loses
at most $4KT e^{-L_0}$.

If all errors are at most $h_r(n)$, an active optimal arm survives
and every survivor has gap at most $4h_r(n)$. For
$\varepsilon\le1$, $b\le1+16\sqrt{p_\delta}/(\sqrt m\,\varepsilon)$.
Since $8rL_0\le m\le9rL_0$, substitution gives
\[
 h_r(n)\le C\left(\sqrt{rL_0/n}+rL_0/n+
             \frac{\sqrt{rL_0p_\delta}}{\varepsilon n}\right).
\]
For $\varepsilon>1$ the alternative $b\le1/\varepsilon<1$ bounds
the noise contribution by $CrL_0/n$. In the next epoch of length at
most $2n$, each gap is also at most one. Using
$\min(1,rL_0/n)\le\sqrt{rL_0/n}$ bounds its regret on the good
event by $C(\sqrt{dnL_0}+\sqrt{dL_0p_\delta}/\varepsilon)$.
Rank-zero epochs with an optimal arm incur zero regret. The first
round costs at most one, the square-root terms form a geometric sum
bounded by $C\sqrt{dTL_0}$, and there are at most $1+\log_2 T$ epochs.
The failure contribution is at most $4KT^2e^{-L_0}<1$. This proves
Theorem~\ref{thm:linear} since $L_0=O(\log(KT))$ and $d=0$ gives zero regret.

\section{Further Comparisons with Related Work}\label{app:related}
This appendix supplements Section~\ref{sec:related}. \citet{azize2024concentrated} prove pure View DP equivalent to pure Table DP and derive finite-armed and linear bandit minimax lower bounds under interactive zCDP. \citet[Lemma~1]{basu2020privacy} state this equivalence earlier. \citet{chen2026bobw} give one pure global-DP algorithm with regret bounds for stochastic losses with a unique best arm and for oblivious adversaries.

\paragraph{From one reward change to rows and traces.} The bounds of \citet{sajed2019} (with their $\beta=1/T$) and \citet{azize2022} quoted in Section~\ref{sec:related} are stated for i.i.d.\ draws per arm and one reward change. For i.i.d.\ draws per arm they give pure DP for one reward change and expected pseudo-regret $O(\sqrt{KT\log T}+K\log(T)/\eps)$, also bounded by $T$. On a fixed arm sequence a row change affects at most one observed reward. Summing over arm sequences gives pure trace privacy with no final arm by \citet[Proposition~1(a)]{azize2024concentrated}, restated in \citet[Proposition~4 of arXiv:2505.05613v1]{azize2025}. The same implication applies to Definition~1 of \citet{hanna2022} on a finite arm set. Rounding each observed $r$ independently to $\mathrm{Bernoulli}(r)$ simulates i.i.d.\ rewards per arm with unchanged means. For fixed coins at most one row changes. Lemma~4.2 of \citet{sajed2019} is stated in the ICML paper, and its proof is deferred to the full version (arXiv:1905.09383). With the Hoeffding radius of that proof, all maximizers survive on the accuracy event.

\paragraph{Other bounds under trace privacy.} \citet[Theorem 2]{azize2022} prove the lower bound $\max\{\sqrt{T(K-1)}/27,\,(K-1)/(131\eps)\}$ for $\delta=0$ and Gaussian rewards with unbounded means; our proof of Theorem~\ref{thm:trace} is for bounded rewards. \citet{shariff2018} give a fixed-gap lower bound. An upper bound is $O(\log T\allowbreak\sum_{a:\Delta_a>0}1/\min\{\Delta_a,\eps\})$ \citep{sajed2019,azize2022}. \citet[Theorem~3.5]{tossou2016} state a regret bound with an additive constant for privacy. Their Definition~2.1 compares the laws of one arm at a time, given the past; their Theorem~3.4 adds an $(\eps',\delta')$ guarantee for the whole run, by composition. \citet{thakurta2013} study private adversarial bandits. \citet[Definition~3]{wang2024optimal} consider $(\eps,\delta)$ global privacy of the whole action sequence. For each event $S$ of action sequences, their inequality averages over the instance's rewards and allows randomized reward revisions whose expected number is at most one for each sequence in $S$. For learners satisfying this guarantee and incurring regret at most $c_0T^\alpha$ on every instance for constants $c_0>0$ and $\alpha<1$, their Theorem~4 and Remark~5 state that for all sufficiently large $T$ some two-armed instance has regret $\Omega(\eps^{-1}\log\frac{(e^\eps-1)T+\delta T}{(e^\eps-1)+\delta T})$. Their Remark~6 says that the same analysis gives a factor $N$ for $N$ arms. Their Theorem~18 states an upper bound under that definition whose privacy term, on a fixed instance, stays bounded as $T$ grows when $\delta>0$ is fixed. Theorem~\ref{thm:trace} gives a minimax lower bound for rewards in $[0,1]$, $K\ge2$ arms, every $T\ge K$, $0<\eps\le1$, $0\le\delta\le1/(100T)$ and every $(\eps,\delta)$ trace-DP learner in the sense of Definition~\ref{def:jdp}, where one row changes.

\paragraph{Joint privacy with contexts and policies.} For generalized linear contexts see \citet{sarmasarkar2026}. \citet{chenrakhlin2025} lower-bound sample size under DP on policies $\pi_{1:T+1}$, and \citet{lu2026rlsvi} protect others' RLSVI actions under reward changes. In federated bandits with a central server, \citet{huang2023} obtain lower bounds by fingerprinting. Like our Section~\ref{sec:lower}, other lower bounds use the full reward row, by coupling in contextual bandits \citep[Proposition 4.3]{hehezhang2022} or by fingerprinting in federated bandits \citep[Appendix E]{huang2023}. \citet{azize2024open} ask for matching regret bounds with adversarial linear contexts and JDP on later actions. JDP on $a_{-t}$ has an additive cost for i.i.d.\ contexts \citep{chen2025beyond} and adversarial ones \citep{zhou2026weighted,saha2026adversarial}. For i.i.d.\ context--loss pairs and a finite realizable loss class $F$, \citet[Corollary~8]{attias2026} state regret $\widetilde O(\sqrt{KT\log(|F|/\beta)}(1+\eps^{-1/2}))$ with probability at least $1-\beta$ ($0<\beta\le1/2$) and pure DP of predictors and policy maps for one changed user. They use the exponential mechanism for regression and note pure JDP via a billboard.

\paragraph{Concurrent preprints.} \citet{dewasurendra2026dimension} states rates for linear bandits with one fixed public menu under joint privacy and attributes the improvement for positive slack to averaging over a hidden design draw (Appendix~\ref{app:linear}). \citet{dewasurendra2026views} states that for $2\le K\le T$ stochastic arms and $(\eps,\delta)=(0,0)$, minimax regret under joint privacy is $\Theta(\sqrt{KT})$ on fixed scalar reward streams and $\Theta(T)$ on reward tables. It also states rates for full release under the scalar test for $0\le\eps\le1$ and $0\le\delta\le(2T)^{-6}$. Definition~\ref{def:jdp} uses rows, which is the table form. For full release and $\delta=0$ the two tests agree, so there the bound of Theorem~\ref{thm:trace} also follows, up to its constant, from the rate in Theorem~3 of the preprint, which contains a further logarithm. For $\delta>0$ Theorem~\ref{thm:trace} is for tables, and the rate under the scalar test can be smaller.

\paragraph{Linear bandits under trace privacy.} For linear bandits under pure trace privacy, \citet[Eq.~(20)]{hanna2022} report $O(d\sqrt{T\log T}+d^2\log^2 T/\eps)$ regret. In \citet{hanna2022}, Theorem~1 hides $d$. Before substituting the net size, their Eq.~(16) has an additive $O((d^2+d\log(KT))\log T/\eps)$ term.

\paragraph{Identification.} \citet[Definition~7]{azize2026} study fixed-confidence identification of the unique best arm with the actions, stopping time and recommendation protected. Their Remark~8 mentions protecting only the recommendation and gives no separate rate in $K,\alpha,\eps$ for that variant. \citet{jourdan2025} state bounds on expected stopping time for fixed-confidence Bernoulli best-arm identification under pure DP for one observation change, with all pulls, stopping time and recommendation visible. Applied to $\hat a$, their product bound (Appendix~D.1) implies the $\log K/(\eps\alpha)$ term of Theorem~\ref{thm:bai} for $\delta=0$. \citet{chen2024bai} state fixed-budget error bounds for linear best-arm identification under DP for one changed reward entry, with all pulls and the recommendation visible. For $d=K$ and equal gaps $\alpha$ their upper bound has exponent of order $T/([K/\alpha^2+K/(\eps\alpha)]\log K)$ for large $T$.

\paragraph{Amplification.} Subsampling amplifies privacy by using a person's data only with probability $q$ \citep{balle2018}. Random allocation, also called balls and bins \citep{chua2024,feldman2025,vandijk2026}, assigns samples at random to batches or submodels in private optimization \citep{dong2025}.

\paragraph{The shuffle model.} In the shuffle model \citep{tenenbaum2021}, the shuffler hides the order of reports. Our learner sends each action only to its recipient. \citet{tenenbaum2021} give the same arm to a batch and shuffle its reports. Their regret is $O(\sum_{a:\Delta_a>0}\log T/\Delta_a+K\sqrt{\log(1/\delta)}\log T/\eps)$. For linear contexts, \citet{garcelon2022} report $\widetilde O(T^{2/3}/\eps^{1/3})$ under Corollary~9's JDP and LDP budgets. \citet{chowdhury2022shuffle} give shuffle regret $\widetilde O(T^{3/5})$ for distinct users and $\widetilde O(T^{2/3})$ with at most one visit per user per batch. Hiding exploration among exploitation is also a tool in incentivized exploration, where the aim is that people follow recommendations \citep{mansour2015}.

\paragraph{Tabular reinforcement learning.} Tabular regret upper bounds have additive terms proportional to $1/\eps$ with polylogarithmic dependence on $T$ \citep{chowdhury2021,qiao2023}. For example, the $\widetilde O(S^2AH^3/\eps)$ term of \citet[Corollary 1]{chowdhury2021} specializes to $\widetilde O(S^2K/\eps)$ for one step and $K$ arms, or $\widetilde O(K/\eps)$ at one state.

\section{The Dependence on $\delta$}\label{app:delta}
For very small $\delta>0$ the two bounds of Theorem~\ref{thm:main} can differ by a power of $K$: the upper bound contains $\sqrt L$ or $\Phi_K$, and the lower bound has $V=\sqrt K$. This appendix closes the gap up to logarithms of $K$ and $T$, also for private contexts. As before, $\ell=\log(32KT^3)$. Put
\[
 V_\delta=\sqrt{K\min\{K,\log(16/\delta)\}}\quad(0<\delta<1),\qquad V_0=K .
\]
\begin{theorem}[dependence on $\delta$]\label{thm:main-delta}
There are universal $c,C>0$ such that for all $T\ge K\ge2$, $0<\eps\le1$ and $0\le\delta\le1/(100T)$,
\[
 c\,\ell^{-1/6}\,\Phi_{V_\delta}(T)\ \le\ R_{K,T}(\eps,\delta)\ \le\ C\ell^2\,\Phi_{V_\delta}(T).
\]
For $\delta\le1/(16K^2T^2)$ the lower bound holds without the factor $\ell^{-1/6}$.
\end{theorem}
Up to logarithms of $K$ and $T$, the theorem gives $\Phi_{\sqrt K}$ if $\delta>0$ and $\log(1/\delta)=O(\log(KT))$, and $\Phi_K$ if $\delta\le e^{-K}$.

\paragraph{Related arguments.} For one-way marginals, \citet[Theorem~1.1 of arXiv:\allowbreak1501.06095v1]{steinke2017between} interpolate between approximate and pure DP in this way: with $d$ columns and for fixed $\eps$ and accuracy, their lower bound on the sample size is of order $\sqrt{d\log(1/\delta)}$ in their range of $\delta$. They combine copies of each row, group privacy and the fingerprinting argument of \citet{bun2014}. Their Appendix~A correlates the output with independent signs and compares two data sets by group privacy, as we do below. \citet[footnote~6 of arXiv:1704.03024v1]{steinke2017} mention the same reduction. Copies of a random row are not independent of it, so the copied table is not a stochastic instance, and a regret guarantee for stochastic bandits need not hold for it. We therefore change a random set of rows instead, as in the packing argument of Appendix~\ref{app:lower}. Averaged over this set, the changed table is again a stochastic instance. \citet[Theorem~1.2 of arXiv:\allowbreak1905.00812v1]{huang2018packing} use Theorem~1.1 of \citet{steinke2017between} as a black box: under $(\eps,\delta)$-JDP, for fixed $\eps$ and accuracy and for $\delta$ in the range of that theorem, approximately solving packing problems with $m$ resources requires a supply of each resource at least of order $\sqrt{m\log(1/\delta)}$. For linear bandits with a public menu and $0<\delta\le\eps\le1$, a preprint that appeared before we found Theorem~\ref{thm:main-delta} \citep[Theorem~7]{dewasurendra2026dimension} states a rate with the privacy term $d\sqrt{\min\{d,1+\log(1/\delta)\}}/\eps$, up to powers of $\log(2T)$.

\paragraph{Upper bound.} In Appendix~\ref{app:upper} set $P=1$, with $V_m=m$ for $\delta=0$ and $V_m=\min\{m,\sqrt{m\log(16/\delta)}\}$ for $\delta>0$. A vector batch with $m$ active arms uses the pure calibration of Lemma~\ref{lem:vector} if $V_m=m$, and otherwise the calibration $b_*(m,q;\eps,\delta)$ of Lemma~\ref{lem:local-noise}. Since $\log(1+x)\ge x/(1+x)$ and $\tau\ge\eps/3$, the pure scale satisfies $b\le1+q/\tau\le1+3q/\eps$. The other scale satisfies $b_*\le1+16q\sqrt{\log(16/\delta)}/(\sqrt m\,\eps)$. Hence in both cases
\[
 b\le1+\frac{16\,qV_m}{m\eps},\qquad
 \frac{mb\ell}{B}\le\frac{m\ell}B+\frac{16\ell V_m}{n_{\mathrm{vec}}\,\eps}\le\frac{u^2}{C_0}+\frac{16u}{C_0}\le\frac u8 ,
\]
because $q=B/n_{\mathrm{vec}}$, $B\ge C_0m\ell/u^2$, $n_{\mathrm{vec}}\ge C_0\ell V_m/(\eps u)$ and $C_0=2^{14}$. These two estimates replace the ones for $b$ and $mb\ell/B$ in the proof of Lemma~\ref{lem:accuracy}. The rest of that proof and of the accounting is unchanged, with $1\le V_m\le V_K=V_\delta$, and gives $R_{K,T}(\eps,\delta)\le C\ell^2\Phi_{V_\delta}(T)$. The choice between two learners at the end of the accounting is not needed.

\paragraph{Lower bound: statement.} Let $\Lambda=\min\{K,\max\{1,\log\frac1{KT\delta}\}\}$ for $\delta>0$ and $\Lambda=K$ for $\delta=0$. We show $R\ge c\,\Phi_{\sqrt{K\Lambda}}(T)$ for the worst-case regret $R$ of every $(\eps,\delta)$-JDP learner. This implies the lower bounds of the theorem. For $\delta=0$ we have $V_0=\sqrt{K\Lambda}=K$. Let $\delta>0$. The function $\Phi_V$ is nondecreasing in $V$, and $\Phi_{xV}\le x^{1/3}\Phi_V$ for $x\ge1$. If $\delta\le1/(16K^2T^2)$, then $\log(16/\delta)\le2\log\frac1{KT\delta}$, so $V_\delta^2\le2K\Lambda$ and $\Phi_{V_\delta}\le2^{1/6}\Phi_{\sqrt{K\Lambda}}$. Otherwise $\log(16/\delta)<2\log(16KT)\le2\ell$ and $\Lambda\ge1$, so $V_\delta^2\le2\ell K\Lambda$ and $\Phi_{V_\delta}\le(2\ell)^{1/6}\Phi_{\sqrt{K\Lambda}}$.

\paragraph{Parameters.} Let $M=K-1$, and let $\Lambda'=\min\{M,\max\{1,\log\frac1{MT\delta}\}\}$ for $\delta>0$ and $\Lambda'=M$ for $\delta=0$. Since $K\le2M$ and $\Lambda\le2\Lambda'$, it suffices to prove the bound with $\sqrt{M\Lambda'}$ in place of $\sqrt{K\Lambda}$. The fingerprinting bound of Appendix~\ref{app:lower} gives it with $\sqrt M$ for every $\delta\le1/(100T)$, which is enough if $\Lambda'=1$. It is also enough if $M<4096$, since then $\Phi_{\sqrt{M\Lambda'}}\le(\Lambda')^{1/6}\Phi_{\sqrt M}\le4\Phi_{\sqrt M}$. So let $M\ge4096$ and $\Lambda'>1$. Then $MT\delta\le e^{-\Lambda'}$. Keep $c_0=2^{-12}$ and the formulas for $h$ and $k$ in \eqref{eq:lower-scales}, but with
\[
 D=c_0\min\Bigl\{1,\frac{\sqrt{M\Lambda'}}{\eps T}\Bigr\}.
\]
Put
\[
 r=\Bigl\lceil\frac{\sqrt{M/\Lambda'}}{64}\Bigr\rceil,\qquad p=\frac Dr .
\]
Since $D\le c_0$ and $M\le T$, the argument of Appendix~\ref{app:lower} for $k>T/2$ and the comparison \eqref{eq:upper-endpoint} still apply. Suppose $k\le T/2$ and $R<c_0Th$. For $\nu\in[\frac12-D,\frac12]^M$ consider independent Bernoulli arms with means $\nu_1,\dots,\nu_M$ and an anchor with mean $\frac12$. Put $G_j=\min(N_j/k,1)$ and $F_j(\nu)=\E_\nu G_j$.

\paragraph{Two coupled tables.} Let $e_i=\frac12-D+ip$ for $0\le i\le r$, so $e_0=\frac12-D$ and $e_r=\frac12$. Independently for each arm $j\le M$, let $\mu_j$ be $e_0$ or $e_r$ with probability $\frac14$ each, and each midpoint $e_i-\frac p2$, $1\le i\le r$, with probability $\frac1{2r}$. Let $B_1,\dots,B_M$ be independent fair signs, independent of $\mu$. Put $\nu_j=\mu_j+B_j\frac p2$ if $\mu_j$ is a midpoint and $\nu_j=\mu_j$ otherwise, so $\nu_j\in\{e_0,\dots,e_r\}$. Put each round into a set $I$ with probability $p$, independently of the other rounds, of $(\mu,B)$ and of the learner's coins. We compare a \emph{reference} table and an \emph{alternative} table. The two tables have identical entries in all rows outside $I$, and in all rows for the anchor and the arms with $\mu_j\in\{e_0,e_r\}$. These arms have independent Bernoulli entries, with mean $\frac12$ for the anchor and $\mu_j$ for the others. An arm with $\mu_j=e_i-\frac p2$ has independent $\mathrm{Ber}(e_{i-1}/(1-p))$ entries outside $I$. In a row of $I$ its entry is an independent fair bit in the reference table and $(1+B_j)/2$ in the alternative table. Averaged over $I$, its entries have mean $e_{i-1}+\frac p2=\mu_j$ in the reference table and $e_{i-1}+p\,\frac{1+B_j}2=\nu_j$ in the alternative table. Given $\mu$ and $B$, and averaged over $I$, the rows of the alternative table are independent and identically distributed with means $\nu$. The learner sees one entry per row, so on this table its actions have the law of the bandit instance with means $\nu$.

\paragraph{The signs correlate with the counts.} The pair $(\mu_j,B_j)$ is independent of $\nu_{-j}$, so conditioning on $\nu_{-j}$ does not change its law. If $\mu_j\in\{e_0,e_r\}$, then $B_j$ is independent of the run. At the midpoints the differences telescope. On the alternative table,
\[
 \E[B_jG_j\mid\nu_{-j}]=\sum_{i=1}^r\frac1{2r}\cdot\frac{F_j(e_i,\nu_{-j})-F_j(e_{i-1},\nu_{-j})}2
 =\frac{F_j(\frac12,\nu_{-j})-F_j(\frac12-D,\nu_{-j})}{4r}.
\]
By \eqref{eq:upper-endpoint}, $F_j(\frac12,\nu_{-j})\ge\frac23$. Given $\nu_{-j}$ we have $\nu_j=\frac12-D$ with probability at least $\frac14$, and each pull of such an arm costs $D$. As before, $\sum_j\E F_j(\frac12-D,\nu_{-j})\le4R/(Dk)<M/8$. So $\E\sum_jB_jG_j\ge\frac1{4r}(\frac23-\frac18)M\ge\frac M{8r}$.

Now count only the pulls outside $I$. Let $G_j^{-I}=\min(N_j^{-I}/k,1)$, where $N_j^{-I}$ is the number of pulls of $j$ outside $I$. Among the first $\min(N_j,k)$ pulls of $j$, at least $k(G_j-G_j^{-I})\ge0$ lie in $I$. Given $\mu$ and $B$, whether round $t$ is one of the first $k$ pulls of $j$ is independent of whether $t\in I$. So $\E(G_j-G_j^{-I})\le p$. For $Y=\sum_jB_jG_j^{-I}$ we get, on the alternative table,
\begin{equation}\label{eq:delta-lower-Y}
 \E Y\ \ge\ \frac M{8r}-pM\ \ge\ \Bigl(\frac18-c_0\Bigr)\frac Mr .
\end{equation}

\paragraph{Privacy makes the correlation small.} Let $\Prob_0$ refer to the reference table. This table, $I$, $\mu$ and the learner's coins are jointly independent of $B$. Given them, $Y$ on the reference table is a sum of independent centered terms $B_jG_j^{-I}$ with $G_j^{-I}\in[0,1]$. By Hoeffding's inequality, $\Prob_0(Y>u\mid I)\le e^{-u^2/(2M)}$ for $u\ge0$ and every value of $I$. Now fix both tables, $I$, $\mu$ and $B$, so that only the learner's coins are random. Then $Y>u$ is an event about $a_{-I}$, and the two tables differ only in the rows of $I$. Change these $g=|I|$ rows one at a time. At each step $a_{-I}$ is a part of the output that is protected for the changed row. So if the event has probability $Q$ on the reference table, its probability on the alternative table is at most $e^{g\eps}Q+\delta\sum_{i=0}^{g-1}e^{i\eps}\le e^{g\eps}(Q+T\delta)$. Average this inequality given $I$ over the tables, $\mu$ and $B$. The average of $Q$ is $\Prob_0(Y>u\mid I)$. Then average over $I$. Since $|I|\sim\mathrm{Bin}(T,p)$ and $e^\eps-1\le2\eps$, we have $\E e^{\eps|I|}=(1+p(e^\eps-1))^T\le e^{2\eps Tp}$ (cf.\ \citealp{karwa2017}). On the alternative table
\[
 \Prob(Y>u)\le e^A\bigl(e^{-u^2/(2M)}+T\delta\bigr),\qquad A=2\eps Tp=\frac{2\eps TD}r\le\frac{2c_0\sqrt{M\Lambda'}}r .
\]
From $r\ge\sqrt{M/\Lambda'}/64$ we get $A\le128c_0\Lambda'=\Lambda'/32$. From $r\le1+\sqrt{M/\Lambda'}/64\le2\sqrt{M/\Lambda'}$ we get $A\le4c_0M/r^2=M/(1024r^2)$. Also $M\ge1024r^2$: for $r=1$ because $M\ge4096$, and for $r\ge2$ because $r\le\sqrt{M/\Lambda'}/32$.

Let $u_0=M/(16r)$. Since $Y\le u_0+(Y-u_0)_+$, $Y\le M$ and $\int_{u_0}^\infty e^{-u^2/(2M)}du\le\frac M{u_0}e^{-u_0^2/(2M)}$,
\begin{align*}
 \E Y&\le u_0+\int_{u_0}^M\Prob(Y>u)\,du
 \le\frac M{16r}+16r\,e^{A-M/(512r^2)}+MT\delta\,e^A\\
 &\le\frac M{16r}+16r\,e^{-1}+1\le\frac M{16r}+7r .
\end{align*}
Here $A-M/(512r^2)\le-M/(1024r^2)\le-1$ and $MT\delta e^A\le e^{-\Lambda'+\Lambda'/32}\le1$. With \eqref{eq:delta-lower-Y} this gives $(\frac1{16}-c_0)M\le7r^2$. But $M\ge1024r^2$ gives $(\frac1{16}-c_0)M\ge63.75\,r^2$, a contradiction. So $R\ge c_0Th$, and
\[
 Th=(MDT^2)^{1/3}=c_0^{1/3}\min\bigl\{M^{1/3}T^{2/3},(M\sqrt{M\Lambda'}\,T/\eps)^{1/3}\bigr\}.
\]
Since $M\ge K/2$ and $K\Lambda\le4M\Lambda'$, taking the maximum with the two elementary terms of Appendix~\ref{app:lower} gives $R\ge c\,\Phi_{\sqrt{K\Lambda}}(T)$. \hfill\BlackBox

\paragraph{Private contexts.} In the range of Theorem~\ref{thm:contexts}, the minimax regret with $S$ private contexts satisfies
\[
 c\,S\ell^{-1/6}\,\Phi_{V_\delta}(T/S)\ \le\ R^{(S)}\ \le\ C\,S\ell^2\,\Phi_{V_\delta}(T/S).
\]
For the lower bound, Appendix~\ref{app:contexts} shows that $R^{(S)}\ge S\,R_{K,n}(\eps,\delta)$ with $n=\lfloor T/S\rfloor\ge K$ and $\delta\le1/(100n)$. Apply Theorem~\ref{thm:main-delta} with horizon $n$ in place of Theorem~\ref{thm:main}. Its logarithm $\log(32Kn^3)$ is at most $\ell$ because $n\le T$. Use $\Phi_V(n)\ge\frac12\Phi_V(T/S)$ as in Appendix~\ref{app:contexts}. For the upper bound, take $P=1$ and $V_m=\min\{m,\sqrt{m\log(64/\delta)}\}$ in the learner of Appendix~\ref{app:contexts}, with $\gamma=\delta/4$ as there. The vector release uses the pure calibration if $V_m=m$, and $b_*(m,q_n;e,\gamma)$ otherwise. Each comparison of a block with the null still costs at most $(e,\gamma)$, so the privacy proof does not change. The regret proof uses $V_m$ only through $V_m\le V_K$ and $b\le1+16q_nPV_m/(me)$, and both hold here. This gives $R^{(S)}\le CS\ell^2\Phi_{V_K}(T/S)$, and $V_K^2\le\frac32V_\delta^2$ because $\log(64/\delta)\le\frac32\log(16/\delta)$.

\end{document}